\documentclass[11pt,a4paper]{article}
\usepackage[top=22mm,bottom=23mm,left=23mm,right=23mm,headheight=15pt]{geometry}
\usepackage{fix-cm}
\usepackage[no-math]{fontspec}
\usepackage[table]{xcolor}
\usepackage{graphicx,booktabs,longtable,array,caption,float,fancyhdr,needspace,tabularx,flafter,placeins}
\usepackage{xurl}
\usepackage{hyperref}
\hypersetup{unicode=true,colorlinks=true,linkcolor=blue!45!black,urlcolor=blue!60!black}
\usepackage{microtype,amsmath,amssymb}
\usepackage{titlesec}
\usepackage{tikz}
\usepackage[skins]{tcolorbox}
\definecolor{ink}{HTML}{173C4C}
\definecolor{heroBg}{HTML}{F2F5F7}
\definecolor{heroBorder}{HTML}{DCE4E8}
\definecolor{heroRule}{HTML}{C2CFD6}
\definecolor{heroAccent}{HTML}{087E76}
\titleformat{\section}{\large\bfseries\color{ink}}{\thesection}{0.7em}{}
\titleformat{\subsection}{\normalsize\bfseries}{\thesubsection}{0.65em}{}
\titleformat{\subsubsection}{\small\bfseries\color{ink!82!black}}{\thesubsubsection}{0.55em}{}
\titlespacing*{\section}{0pt}{13pt plus 2pt}{6pt}
\titlespacing*{\subsection}{0pt}{9pt plus 1.5pt}{4.5pt}
\titlespacing*{\subsubsection}{0pt}{7pt plus 1pt}{3.5pt}

\makeatletter\renewcommand{\@dotsep}{2.2}\renewcommand{\l@section}[2]{\ifnum \c@tocdepth >\z@ \addpenalty\@secpenalty \addvspace{4.4pt \@plus0.6pt}\setlength\@tempdima{1.65em}\begingroup \parindent \z@ \rightskip \@pnumwidth \parfillskip -\@pnumwidth \leavevmode \bfseries\color{ink}\advance\leftskip\@tempdima \hskip -\leftskip #1\nobreak\hfil \nobreak\hb@xt@\@pnumwidth{\hss #2}\par\endgroup\fi}\renewcommand{\l@subsection}{\@dottedtocline{2}{1.65em}{2.35em}}\renewcommand{\l@subsubsection}[2]{{\fontsize{8.55pt}{10.5pt}\selectfont\color{black!74}\@dottedtocline{3}{3.70em}{3.05em}{#1}{#2}}}\makeatother
\def\FortuneProject{OpenMotion}\def\FortuneSubtitle{Open Infrastructure for Building and Benchmarking Legged Controllers}\def\FortuneSubtitleZh{}\def\FortuneLogoFile{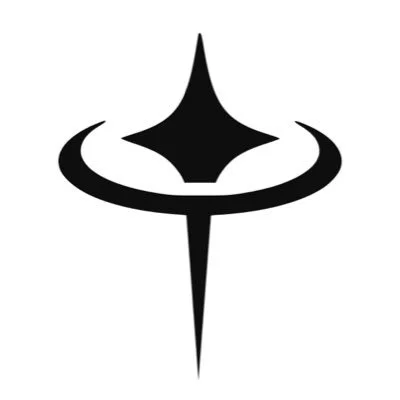}\def\FortuneFlowTitle{1}
\def\FortuneEnglish{1}
\input{fortune-paper.sty}

\definecolor{orcidGreen}{HTML}{A6CE39}
\newcommand{\OMEnvelope}{\tikz[baseline=0pt,x=1pt,y=1pt]{%
 \draw[draw=black!88,line width=.52pt,line join=round] (0,0) rectangle (7.3,4.9) (0.2,4.65) -- (3.65,2) -- (7.1,4.65);}}
\newcommand{\OMOrcid}{\tikz[baseline=-3.1pt,x=1pt,y=1pt]{%
 \fill[orcidGreen] (0,0) circle (4.7);
 \fill[white] (-2.95,-2.25) rectangle (-2.25,1.12);
 \fill[white] (-2.60,2.06) circle (.45);
 \draw[white,line width=.69pt] (-1.13,-2.00) -- (-1.13,2.14) -- (.48,2.14) .. controls (3.76,2.14) and (3.76,-2.00) .. (.48,-2.00) -- cycle;}}
\title{OpenMotion: Open Infrastructure for Building and Benchmarking Legged Controllers}
\author{Philip Niu, Xiaofeng Han, Sylvie Pan, Yang Wang}

\AtBeginDocument{\hypersetup{pdftitle={OpenMotion: Open Infrastructure for Building and Benchmarking Legged Controllers},pdfauthor={Philip Niu, Xiaofeng Han, Sylvie Pan, Yang Wang}}}
\begin{document}
\vspace*{-9pt}\begin{tcolorbox}[enhanced,colback=heroBg,colframe=heroBorder,boxrule=0.45pt,arc=4.0mm,left=10pt,right=10pt,top=9pt,bottom=7.5pt,boxsep=0pt,before skip=0pt,after skip=0pt]\setlength{\parskip}{0pt}\linespread{1.02}\selectfont{\raggedright\fontsize{16.2pt}{19.8pt}\selectfont\bfseries\color{ink} OpenMotion: Open Infrastructure for Building and Benchmarking Legged Controllers\par}\vspace{4.5pt}{\raggedright\fontsize{11.4pt}{14pt}\selectfont\color{black!94} \mbox{Philip Niu\textsuperscript{\normalfont\scriptsize 1}},\hspace{.43em}\mbox{Xiaofeng Han\textsuperscript{\normalfont\scriptsize 1}},\hspace{.43em}\mbox{Sylvie Pan\textsuperscript{\normalfont\scriptsize 1}},\hspace{.43em}\mbox{Yang Wang\textsuperscript{\normalfont\scriptsize 1}\kern1.5pt\href{mailto:wangglenwang@gmail.com}{\XeTeXLinkBox{\raisebox{.45ex}{\OMEnvelope}}}\kern3.2pt\href{https://orcid.org/0009-0004-0130-8338}{\XeTeXLinkBox{\raisebox{.1ex}{\OMOrcid}}}}\par}\vspace{2.2pt}{\raggedright\fontsize{8.6pt}{10.4pt}\selectfont\color{black!58} December 25, 2026\par}\vspace{4.5pt}\begin{tcolorbox}[enhanced,colback=white,colframe=heroBorder,boxrule=0.35pt,arc=2.0mm,left=2pt,right=2pt,top=2pt,bottom=2pt,boxsep=0pt,nobeforeafter]\centering\includegraphics[trim=0 0 0 0,clip,width=\linewidth,height=0.300\textheight,keepaspectratio]{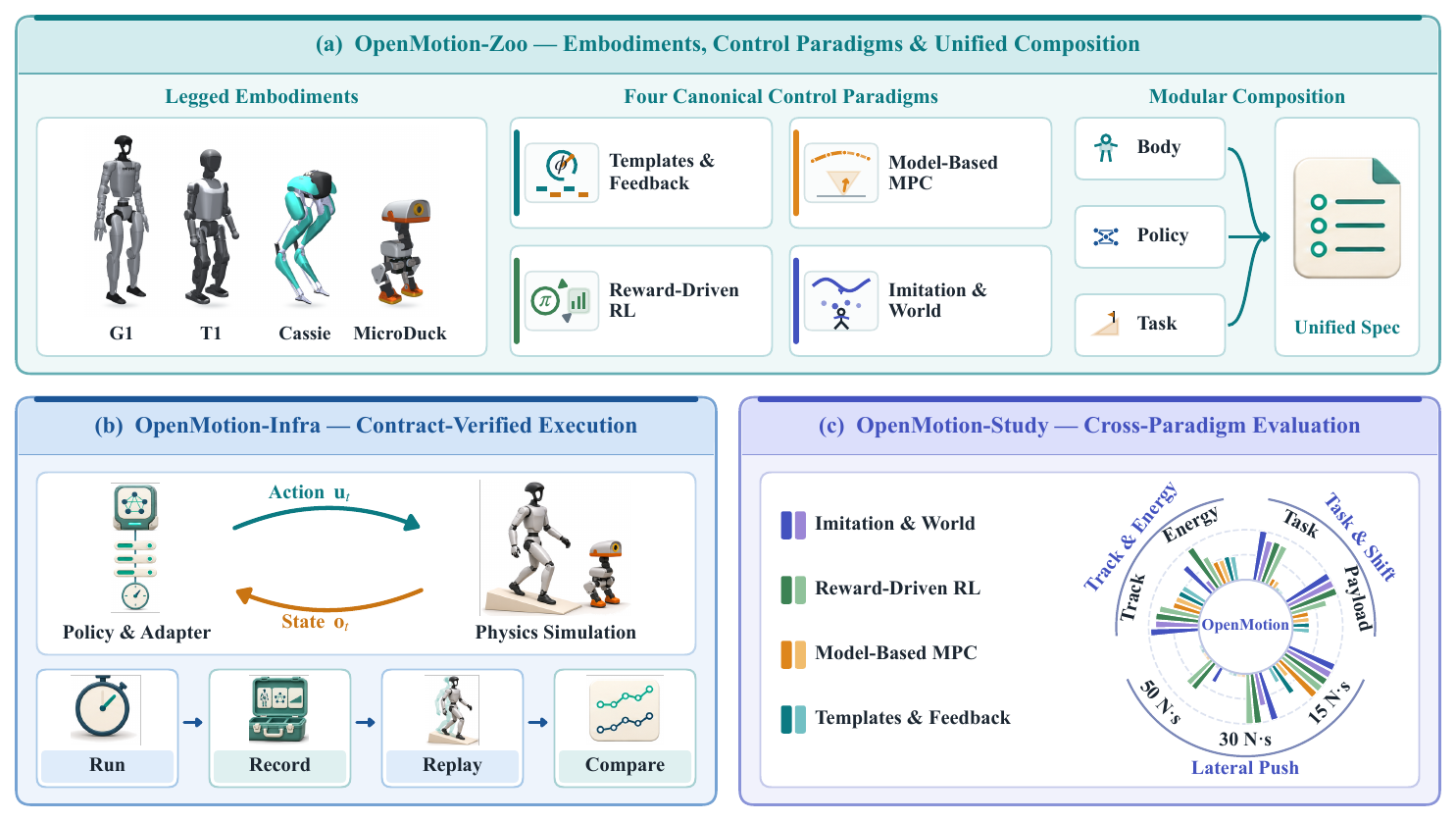}\end{tcolorbox}\vspace{2.5pt}{\captionsetup{hypcap=false,font={footnotesize},labelfont={bf,color=ink},labelsep=colon,aboveskip=1pt,belowskip=0pt,justification=raggedright,singlelinecheck=false}\linespread{1.02}\selectfont\phantomsection\captionof{figure}{Overview of OpenMotion's 3 modules. (a) \textbf{OpenMotion-Zoo} organizes embodiments, 4 control families and shared specs. (b) \textbf{OpenMotion-Infra} checks physical contracts for replayable runs. (c) \textbf{OpenMotion-Study} compares tasks, tracking, pushes and energy, with radial scores summarizing distinct metrics on one scale.}\label{overview}}\vspace{4pt}\noindent\begin{tikzpicture}\draw[dash pattern=on 2pt off 2pt,color=heroRule,line width=0.45pt] (0,0) -- (\dimexpr\linewidth-0.6pt\relax,0);\end{tikzpicture}\par\vspace{3pt}{\linespread{1.04}\fontsize{7.85pt}{10.2pt}\selectfont\raggedright \textbf{\color{black!88}Catalog: }{\color{ink}34 robot platforms  ·  55 methods and components  ·  226 references} \\ \textbf{\color{black!88}Benchmark: }{\color{ink}8 bipeds  ·  15 configurations  ·  6 tasks  ·  4,500 simulated trials} \\ \textbf{\color{black!88}Software: }{\color{ink}OpenMotion 0.4.11  ·  Python and MuJoCo  ·  Apache-2.0 for the core library} \\ \textbf{\color{black!88}Code: }{\color{heroAccent}\url{https://github.com/Philip-Niu/OpenMotion}} \\ \textbf{\color{black!88}Project Page: }{\color{heroAccent}\url{https://fortuneailab.com/blog/openmotion/}}\par}\end{tcolorbox}
\vspace{6pt}{\centering\fontsize{10.5pt}{12.5pt}\selectfont\bfseries\color{ink} Abstract\par}\vspace{3.5pt}{\setlength{\parskip}{0pt}\color{black!86}\linespread{1.0}\fontsize{10.0pt}{12.55pt}\selectfont Choosing a controller for a legged robot requires knowing how it performs on the intended task. Comparing controllers is difficult when each study uses a different robot model, command interface or definition of success. We present OpenMotion, an open framework for building, reusing and evaluating legged controllers under common test conditions. For analytical feedback, model-based optimization, reinforcement learning and motion imitation, OpenMotion specifies what each controller observes and how its outputs drive the robot. These specifications let researchers exchange compatible controllers on the same robot, repeat trials from matched initial states and compare the resulting trajectories. We used OpenMotion to evaluate walking policies in 4,500 simulation trials across 6 tasks on 8 bipeds. On Unitree G1, two policies shared the same steering rule, yet the policy with the higher overall completion rate completed fewer trials on rough terrain. To identify training choices suited to different tasks, we varied the training budget and sensing for velocity control and the prediction horizon for whole-body tracking on G1. On a walking sequence, extending the policy horizon reduced the root mean square error in joint angles by 74.5\%. From these comparisons we derived reference training configurations for velocity control and motion tracking. We reused the tracking configuration to train a separate policy for each of 6 motions, including turns, crouches and jogging, and G1 completed all test trials on each motion. These findings support selecting controllers by task and reusing training settings across motions.\par}
\par\vfill\noindent\begin{minipage}[b]{\linewidth}\raggedright\setlength{\parskip}{0pt}\fontsize{9pt}{11.3pt}\selectfont\rule{.28\linewidth}{.4pt}\par\vspace{2pt}\textsuperscript{1} Fortune AI\par Corresponding author: Yang Wang, \href{mailto:wangglenwang@gmail.com}{\textcolor{black}{wangglenwang@gmail.com}}.\par\end{minipage}\par
\clearpage\begingroup\titleformat{name=\section,numberless}{\Large\bfseries\color{ink}\filcenter}{}{0pt}{}\titlespacing*{name=\section,numberless}{0pt}{2pt}{10pt}\linespread{1.0}\fontsize{9.20pt}{11.40pt}\selectfont\setlength{\parskip}{0.45pt}\tableofcontents\par\endgroup\clearpage
\Needspace{5\baselineskip}\section{Introduction}
Consider a bipedal robot commanded to walk down a straight corridor for 20 s. In 50 level-ground simulation trials under open-loop velocity commands, Booster T1 remained upright for the full 20 s yet crossed the corridor boundary every time. To measure the contribution of steering, we repeated the 50 trials from the same initial states and used heading error and lateral drift to adjust the commanded yaw rate. With this steering correction, the same walking policy completed all 50 trials. Scoring only the time spent upright would have assigned identical scores to both configurations.

We could measure the effect of steering because a separate feedback loop corrected the path while the walking policy maintained balance. Balance itself can arise from several mechanisms, from passive interactions between the legs and the ground \protect\hyperlink{ref56}{[56]} to active control of support transitions using simplified models \protect\hyperlink{ref59}{[59]}. Model-based optimization uses the dynamics of the robot to plan contact forces online \protect\hyperlink{ref68}{[68]}. Robots can also learn how to respond to disturbances \protect\hyperlink{ref8}{[8]} or track whole-body motions with the aid of motion priors \protect\hyperlink{ref13}{[13]} or learned dynamics models \protect\hyperlink{ref11}{[11]}. When several mechanisms contribute to the same behavior, a controlled comparison varies one component while holding the rest of the loop and the test conditions fixed.

Simulators such as MuJoCo \protect\hyperlink{ref1}{[1]} help researchers reproduce these test conditions. Building on shared simulators, suites including HumanoidBench \protect\hyperlink{ref2}{[2]}, LocoMuJoCo \protect\hyperlink{ref4}{[4]} and MuJoCo Playground \protect\hyperlink{ref3}{[3]} standardize tasks, motion clips and training pipelines. Modular stacks including StarVLA \protect\hyperlink{ref5}{[5]}, OpenWAM \protect\hyperlink{ref6}{[6]} \protect\hyperlink{ref9}{[9]} and XPolicyLab \protect\hyperlink{ref10}{[10]} extend this standardization to reusable software components through explicit interfaces. For legged robots, an interface must preserve the physical meaning and timing of each command. Even an action vector of the expected dimension can address the wrong joints, apply an unintended torque scale or arrive one control period late. Any of these mismatches can change the gait and distort the comparison.

\textbf{OpenMotion} checks for these mismatches before a trial and records the behavior of the assembled controller during execution (\hyperref[overview]{Figure 1}). \textbf{OpenMotion-Zoo} catalogs 34 robot platforms alongside 55 control methods and components, specifying the states, models, motion references and actuator modes each controller expects. \textbf{OpenMotion-Infra} checks these requirements against the robot model and records the commands, state transitions and termination events needed to replay a trial and check a repeated run. \textbf{OpenMotion-Study} uses these records to compare task outcomes, quantify physical costs and identify where the trajectories diverge.

We first extended the corridor comparison to 6 tasks covering level ground, ramps, stairs, rough terrain, stopping and restarting, and recovery from lateral pushes. Across 300 held-out trials per configuration, adding corridor guidance raised total completions from 0 to 245 for Booster T1 and from 212 to 216 for the AGILE learned walking controller \protect\hyperlink{ref105}{[105]} on Unitree G1. We then held the robot model fixed on Unitree G1 and examined 4 control families on their respective tasks, measuring computation time, mechanical work and recovery from disturbances. For learned controllers on G1, we varied the training budget, observations and prediction horizon to derive 2 reference configurations for velocity control and whole-body tracking. Reusing a configuration on another robot starts with identifying which observations, control rates and actuators the method requires.

\Needspace{5\baselineskip}\section{OpenMotion-Zoo: Control principles and robot platforms}
\begin{figure}[p]\centering\includegraphics[width=\linewidth,height=0.88\textheight,keepaspectratio]{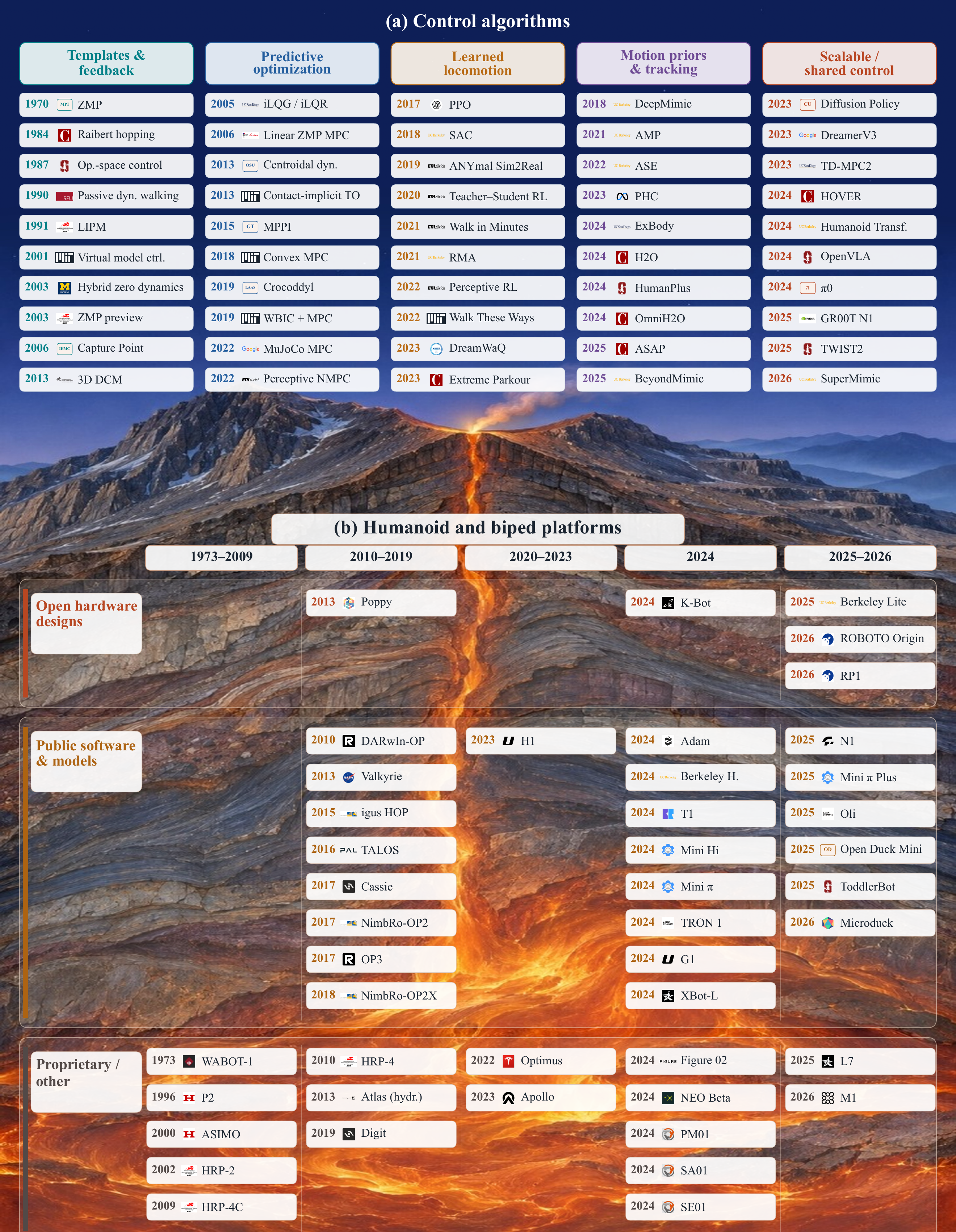}\caption{The development of legged control and robot platforms. The upper half groups methods by year and research direction. The lower half arranges platforms by period and by the resources available for reuse.}\label{algorithm_evolution}\end{figure}

Designing shared infrastructure for heterogeneous controllers starts by identifying the physical assumptions each method makes and the hardware platforms it targets. \textbf{OpenMotion-Zoo} connects the historical progression of legged control (\hyperref[algorithm_evolution]{Figure 2}) to 4 control families (\hyperref[families]{Table 1}) and a structured catalog of 34 platforms and 55 methods (\hyperref[zoo_ecosystem_wall]{Figure 4} and Appendices A and B).

\hyperref[algorithm_evolution]{Figure 2} aligns robot platforms with control algorithms across 5 chronological bands and 3 openness tiers (closed hardware, open simulation models and open-source hardware). In \hyperref[algorithm_evolution]{Figure 2}'s lower half, early full-scale systems proved bipedal walking and contact stabilization, from WABOT-1 (1973), Honda P2 and ASIMO \protect\hyperlink{ref91}{[91]} \protect\hyperlink{ref92}{[92]} \protect\hyperlink{ref208}{[208]} to HRP-2 \protect\hyperlink{ref209}{[209]}, HRP \protect\hyperlink{ref93}{[93]}, Atlas \protect\hyperlink{ref94}{[94]}, TALOS \protect\hyperlink{ref95}{[95]} and Valkyrie \protect\hyperlink{ref210}{[210]}. University access then broadened through open research bipeds such as DARwIn-OP \protect\hyperlink{ref211}{[211]}, Poppy \protect\hyperlink{ref212}{[212]} and NimbRo-OP2 \protect\hyperlink{ref213}{[213]}, alongside the commercial closed-chain Cassie with an open MuJoCo simulator \protect\hyperlink{ref216}{[216]}. Between 2023 and 2026, torque-controlled humanoids expanded rapidly across Unitree H1 and G1 \protect\hyperlink{ref96}{[96]} \protect\hyperlink{ref217}{[217]}, Booster T1 \protect\hyperlink{ref97}{[97]} \protect\hyperlink{ref218}{[218]}, Fourier N1 \protect\hyperlink{ref219}{[219]}, Apollo \protect\hyperlink{ref226}{[226]}, LimX TRON 1 \protect\hyperlink{ref224}{[224]} and PND Adam \protect\hyperlink{ref225}{[225]}. Over the same period, open-source and desktop bipeds proliferated, spanning ToddlerBot \protect\hyperlink{ref98}{[98]}, Berkeley Humanoid \protect\hyperlink{ref214}{[214]}, Berkeley Humanoid Lite \protect\hyperlink{ref215}{[215]}, K-Bot \protect\hyperlink{ref222}{[222]}, RoboParty RP1 \protect\hyperlink{ref223}{[223]}, Open Duck Mini \protect\hyperlink{ref220}{[220]} and MicroDuck \protect\hyperlink{ref221}{[221]}.

Above that hardware foundation, the upper half of \hyperref[algorithm_evolution]{Figure 2} traces landmark methods along 5 historical routes: templates and feedback, predictive optimization, learned locomotion, motion priors and tracking, and scalable skill sharing. \hyperref[families]{Table 1} condenses these 5 historical routes into 4 control families according to how feedback actions are generated. Both motion tracking and scalable skill sharing fall under the fourth family (demonstration and priors, covering motion imitation and world models), and deployed stacks often combine multiple families. Section 2.1 examines the state variables and control laws inside each family, and Section 2.2 analyzes cross-family composition (\hyperref[algorithm_composition]{Figure 3}) alongside actuator dynamics.

\begin{table}[tb]\centering\caption{Four control families and their reusable components. A pipeline may combine several rows, while perception, adaptation and cross-body transfer are recorded as additional capabilities.}\label{families}\small\setlength{\tabcolsep}{2.0mm}\renewcommand{\arraystretch}{1.18}\begin{tabular}{>{\raggedright\arraybackslash}p{41.04mm}>{\raggedright\arraybackslash}p{51.68mm}>{\raggedright\arraybackslash}p{59.28mm}}\toprule {\footnotesize\textbf{Family}} & {\footnotesize\textbf{Computational role}} & {\footnotesize\textbf{Reusable research object}} \\ \midrule
Templates and feedback & State and gait structure \ensuremath{\rightarrow} references or feedback actions & Phase, support assumptions and feedback parameters \\
Models and optimization & State, constraints and model \ensuremath{\rightarrow} trajectories, forces or torques & Dynamics, constraints, cost and solver configuration \\
Reward-driven learning & Rewards and interactions \ensuremath{\rightarrow} policy parameters and actions & Observations, rewards, training configuration and checkpoint \\
Demonstration and priors & Motion references or distributions \ensuremath{\rightarrow} imitation or style-conditioned behavior & Motion references, priors, retargeting and tracking objectives \\
\bottomrule\end{tabular}\end{table}
\Needspace{7\baselineskip}\subsection{Four canonical control paradigms}
\Needspace{4\baselineskip}\subsubsection{Templates and analytical feedback}
Early legged controllers managed high-dimensional bipedal balance by replacing the full articulated body with a simplified physical template. Passive dynamic walkers showed that limb geometry and ground contact alone can sustain an energy-efficient limit cycle \protect\hyperlink{ref56}{[56]} \protect\hyperlink{ref106}{[106]}. Spring-loaded inverted pendulum (SLIP) models, central pattern generators (CPGs) and Raibert's decoupled hopping laws then captured rhythmic running and aerial balance with only a few feedback gains \protect\hyperlink{ref72}{[72]} \protect\hyperlink{ref73}{[73]} \protect\hyperlink{ref89}{[89]}. To extend this template principle to articulated humanoids, classical balance theory restricts the 3D center of mass (CoM) $\mathbf{c} = (x, y, z)$ to a constant height $z = z_c$ with negligible angular momentum rate. This restriction yields the Linear Inverted Pendulum Model (LIPM) \protect\hyperlink{ref58}{[58]} (extended to momentum regulation in \protect\hyperlink{ref110}{[110]}) and couples CoM acceleration to the Zero-Moment Point (ZMP) $\mathbf{p} = (p_x, p_y)$ inside support polygon $\mathcal{S}_{\mathrm{support}}(t)$ \protect\hyperlink{ref57}{[57]}:

\[\ddot{x} = \omega_0^2 \bigl(x - p_x\bigr), \qquad \ddot{y} = \omega_0^2 \bigl(y - p_y\bigr), \qquad \omega_0 = \sqrt{\frac{g}{z_c}}, \qquad \mathbf{p} \in \mathcal{S}_{\mathrm{support}}(t).\]
Although the LIPM dynamics are linear, the positive eigenvalue $+\omega_0$ creates an unstable mode whose uncorrected component grows exponentially. Factoring this second-order system into stable and unstable first-order modes isolates the Divergent Component of Motion (DCM), also called the extrapolated CoM or Capture Point \protect\hyperlink{ref60}{[60]} \protect\hyperlink{ref61}{[61]} \protect\hyperlink{ref90}{[90]} \protect\hyperlink{ref107}{[107]}. This modal split defines finite-step balance bounds and explains why delayed foot placement amplifies perturbations at rate $\exp(\omega_0 t)$ \protect\hyperlink{ref108}{[108]} \protect\hyperlink{ref109}{[109]}:

\[\boldsymbol{\xi} = \mathbf{c}_{xy} + \frac{1}{\omega_0}\dot{\mathbf{c}}_{xy}, \qquad \dot{\mathbf{c}}_{xy} = -\omega_0\bigl(\mathbf{c}_{xy} - \boldsymbol{\xi}\bigr), \qquad \dot{\boldsymbol{\xi}} = \omega_0\bigl(\boldsymbol{\xi} - \mathbf{p}\bigr).\]
Exposing this unstable mode led to 2 complementary analytical strategies for closing the walking loop. Finite-horizon ZMP preview control \protect\hyperlink{ref59}{[59]} regulates CoM jerk $u_k$ over a preview window $N_L$ (complemented by analytical real-time pattern generation \protect\hyperlink{ref111}{[111]}) so future footsteps lean the torso before support transfer. Hybrid Zero Dynamics (HZD) \protect\hyperlink{ref62}{[62]} \protect\hyperlink{ref63}{[63]} \protect\hyperlink{ref115}{[115]} lifts the constant height restriction by enforcing virtual constraints $\mathbf{h}(\mathbf{q})$ invariant across heel-strike maps $\Delta$ along a monotonic phase $s(\mathbf{q})$:

\[u_k = -G_I \sum_{i=0}^{k} e_i^{\mathrm{zmp}} - G_x \mathbf{x}_k - \sum_{j=1}^{N_L} G_p(j)\,p_{k+j}^{\mathrm{ref}}, \qquad \mathbf{h}(\mathbf{q}) = \mathbf{q}_a - \mathbf{h}_d\bigl(s(\mathbf{q})\bigr) = \mathbf{0}, \quad \Delta(\mathcal{Z} \cap \mathcal{S}) \subset \mathcal{Z}.\]
Extending these 2 analytical routes, HZD scaled to compliant walking on the planar biped MABEL \protect\hyperlink{ref116}{[116]} and direct collocation gait optimization \protect\hyperlink{ref117}{[117]} \protect\hyperlink{ref118}{[118]}, while Bezier templates supply structured priors to learned policies \protect\hyperlink{ref51}{[51]}. To realize these references and task forces at the joints, virtual model control \protect\hyperlink{ref64}{[64]} and operational-space control (OSC) \protect\hyperlink{ref65}{[65]} \protect\hyperlink{ref119}{[119]} separate outer task goals from joint torque execution. Force-controlled push recovery \protect\hyperlink{ref112}{[112]} \protect\hyperlink{ref113}{[113]}, passivity balancing \protect\hyperlink{ref114}{[114]}, compliant interaction \protect\hyperlink{ref120}{[120]} and control barrier functions \protect\hyperlink{ref121}{[121]} then add disturbance rejection and safety, grounded in standard rigid-body conventions \protect\hyperlink{ref122}{[122]} \protect\hyperlink{ref123}{[123]} \protect\hyperlink{ref124}{[124]}.

Template assumptions also govern energy demand: passive walkers exploit ballistic leg swings for low cost \protect\hyperlink{ref106}{[106]}, whereas constant-height ZMP tracking often requires crouched postures and higher knee torques. Across both kinematics and energy cost, reusing any template controller requires preserving its coordinate frames, nominal CoM height, phase reset and actuator conventions. When joint limits, friction cones and multi-contact transitions must be coordinated simultaneously online, fixed analytical templates reach their boundary and motivate model-based optimization.

\Needspace{4\baselineskip}\subsubsection{Model-based optimization}
To coordinate those simultaneous constraints online, model predictive control (MPC) formulates locomotion as receding-horizon optimization over future states, contact forces and joint commands. This shift began within the ZMP family when Wieber recast walking pattern generation as linear MPC subject to support-polygon inequalities \protect\hyperlink{ref102}{[102]}. Intrinsically Stable MPC (IS-MPC) then embedded a formal stability constraint tying finite prediction horizons to bounded CoM trajectories \protect\hyperlink{ref103}{[103]}. Removing constant height assumptions and handling arbitrary multi-contact motion requires modeling the full floating-base rigid-body dynamics \protect\hyperlink{ref122}{[122]}. These equations couple generalized coordinates $\mathbf{q}$, velocities $\mathbf{v}$, mass matrix $\mathbf{M}(\mathbf{q})$, bias $\mathbf{h}(\mathbf{q}, \mathbf{v})$, selection matrix $\mathbf{S}$, torques $\boldsymbol{\tau}$ and contact wrenches $\boldsymbol{\lambda}_k$:

\[\mathbf{M}(\mathbf{q})\,\dot{\mathbf{v}} + \mathbf{h}(\mathbf{q},\mathbf{v}) = \mathbf{S}^{\top}\boldsymbol{\tau} + \sum_{k \in \mathcal{C}(t)} \mathbf{J}_{c,k}^{\top}(\mathbf{q})\,\boldsymbol{\lambda}_k.\]
Optimizing these full-order equations with nonlinear contact friction over a 1 s horizon is computationally demanding at real-time control rates. Centroidal MPC \protect\hyperlink{ref66}{[66]} \protect\hyperlink{ref99}{[99]} \protect\hyperlink{ref125}{[125]} \protect\hyperlink{ref127}{[127]} eases that burden by projecting the 6 unactuated base rows into 6D centroidal momentum $\mathbf{h}_G = \mathbf{A}_G(\mathbf{q})\mathbf{v}$ under linearized friction cones ($\mu$) and unilateral normal forces ($f_{k,z} \ge 0$):

\[\dot{\mathbf{h}}_G = \begin{bmatrix} \sum_k \mathbf{f}_k + m\mathbf{g} \\ \sum_k (\mathbf{r}_k - \mathbf{c}) \times \mathbf{f}_k + \boldsymbol{\eta}_k \end{bmatrix}, \qquad |f_{k,x}| \le \mu f_{k,z}, \quad |f_{k,y}| \le \mu f_{k,z}, \quad f_{k,z} \ge 0.\]
Receding-horizon solvers discretize this $N$-step optimal control problem using iterative linear-quadratic-Gaussian (iLQG) and differential dynamic programming (DDP) \protect\hyperlink{ref32}{[32]} \protect\hyperlink{ref69}{[69]} \protect\hyperlink{ref75}{[75]} \protect\hyperlink{ref76}{[76]}, contact-implicit optimization \protect\hyperlink{ref70}{[70]} \protect\hyperlink{ref71}{[71]} \protect\hyperlink{ref126}{[126]} or Gauss–Newton sequential quadratic programming (SQP) in Optimal Control for Switched Systems (OCS2) \protect\hyperlink{ref14}{[14]} \protect\hyperlink{ref33}{[33]} \protect\hyperlink{ref100}{[100]}. Because Riccati-based trajectory updates scale cubically as $O(N(n_x^3 + n_u^3))$ in state dimension $n_x$ and input dimension $n_u$, practical systems split slower planning from high-rate torque tracking. A standard architecture couples a slower nonlinear model predictive controller (NMPC) to a high-rate whole-body control (WBC) quadratic program (QP) \protect\hyperlink{ref45}{[45]} \protect\hyperlink{ref67}{[67]} \protect\hyperlink{ref68}{[68]} \protect\hyperlink{ref139}{[139]} tracking task accelerations under dynamics, contact and torque limits:

\[\begin{aligned} \min_{\dot{\mathbf{v}},\,\boldsymbol{\lambda},\,\boldsymbol{\tau},\,\mathbf{w}} &\; \sum_{i} \omega_i \bigl\|\mathbf{A}_i \mathbf{z} - \mathbf{b}_i\bigr\|_2^2 + \|\mathbf{w}\|_{\mathbf{Q}_w}^2 \\ \text{s.t.} &\; \mathbf{M}\dot{\mathbf{v}} + \mathbf{h} = \mathbf{S}^{\top}\boldsymbol{\tau} + \mathbf{J}_c^{\top}\boldsymbol{\lambda},\quad \mathbf{J}_c \dot{\mathbf{v}} + \dot{\mathbf{J}}_c \mathbf{v} = \mathbf{w},\quad \boldsymbol{\tau}_{\min} \le \boldsymbol{\tau} \le \boldsymbol{\tau}_{\max}. \end{aligned}\]
This hierarchical planner and WBC design powered quadrupeds using convex MPC with impulse control \protect\hyperlink{ref45}{[45]} \protect\hyperlink{ref68}{[68]} \protect\hyperlink{ref131}{[131]} \protect\hyperlink{ref132}{[132]}, whole-body NMPC \protect\hyperlink{ref133}{[133]} \protect\hyperlink{ref134}{[134]} and perceptive rough-terrain NMPC \protect\hyperlink{ref47}{[47]}. On humanoids and bipeds, the same paradigm drove online humanoid optimization \protect\hyperlink{ref135}{[135]}, Atlas multi-contact control \protect\hyperlink{ref128}{[128]}, DARPA Robotics Challenge systems \protect\hyperlink{ref129}{[129]}, stair-climbing HRP-4 \protect\hyperlink{ref130}{[130]}, Cassie \protect\hyperlink{ref136}{[136]} and warm-started TALOS MPC \protect\hyperlink{ref137}{[137]}. Real-time execution relies on rigid-body derivatives in Pinocchio \protect\hyperlink{ref138}{[138]}, Task Space Inverse Dynamics (TSID) \protect\hyperlink{ref77}{[77]} and QP solvers such as qpOASES \protect\hyperlink{ref140}{[140]} and OSQP \protect\hyperlink{ref141}{[141]} (synthesized in \protect\hyperlink{ref142}{[142]}). When contact gradients turn discontinuous, derivative-free sampling via the cross-entropy method (CEM) \protect\hyperlink{ref74}{[74]}, model-predictive path integral control (MPPI) \protect\hyperlink{ref44}{[44]} \protect\hyperlink{ref48}{[48]} and MuJoCo predictive sampling \protect\hyperlink{ref15}{[15]} \protect\hyperlink{ref50}{[50]} offers an alternative.

Model-based optimization nevertheless exhibits 2 structural sensitivities that directly shape our infrastructure and the Unitree G1 experiments in Section 4. Online solve latency grows steeply with degrees of freedom (DoF), while active-set QP solvers fail abruptly whenever an uncalibrated geometric bound such as a narrower foot sole empties the feasible set. Shifting that expensive trajectory search offline while retaining smooth recovery under contact uncertainty leads to reward-driven reinforcement learning.

\Needspace{4\baselineskip}\subsubsection{Reward-driven learning}
Reward-driven reinforcement learning (RL) shifts trajectory search into massively parallel offline simulation \protect\hyperlink{ref8}{[8]} \protect\hyperlink{ref16}{[16]} \protect\hyperlink{ref17}{[17]} \protect\hyperlink{ref18}{[18]} \protect\hyperlink{ref80}{[80]} and distills the feedback law into a neural policy $\pi_\theta$ running in sub-millisecond CPU time. Replay-based off-policy actor–critic algorithms including Soft Actor-Critic (SAC) \protect\hyperlink{ref43}{[43]}, Deep Deterministic Policy Gradient (DDPG) \protect\hyperlink{ref145}{[145]} and Twin Delayed Deep Deterministic Policy Gradient (TD3) \protect\hyperlink{ref146}{[146]} emphasize sample efficiency. In GPU-parallel legged training, clipped Proximal Policy Optimization (PPO) \protect\hyperlink{ref42}{[42]} (building on trust-region policy optimization \protect\hyperlink{ref143}{[143]}) with Generalized Advantage Estimation (GAE) \protect\hyperlink{ref144}{[144]} (discount $\gamma$, decay $\lambda_{\mathrm{gae}}$) dominates for wall-clock stability across thousands of environments \protect\hyperlink{ref3}{[3]} \protect\hyperlink{ref80}{[80]}:

\[\begin{aligned} \mathcal{L}^{\mathrm{CLIP}}(\theta) &= \mathbb{E}_t\!\left[\min\!\bigl(r_t(\theta)\hat{A}_t,\; \mathrm{clip}(r_t(\theta), 1-\epsilon, 1+\epsilon)\hat{A}_t\bigr) + c_H \mathcal{H}\!\bigl(\pi_\theta(\cdot \mid o_t)\bigr)\right], \\ \hat{A}_t &= \sum_{l=0}^{T-t-1} (\gamma \lambda_{\mathrm{gae}})^l \delta_{t+l}, \qquad r_t(\theta) = \frac{\pi_\theta(a_t \mid o_t)}{\pi_{\theta_{\mathrm{old}}}(a_t \mid o_t)}. \end{aligned}\]
Because deployed robots cannot directly measure ground friction, payload mass or noiseless base velocity, RL pipelines combine domain randomization \protect\hyperlink{ref148}{[148]} \protect\hyperlink{ref149}{[149]} \protect\hyperlink{ref150}{[150]} with asymmetric actor–critic training \protect\hyperlink{ref147}{[147]} or Rapid Motor Adaptation (RMA) \protect\hyperlink{ref19}{[19]}. During training, a privileged critic or teacher encoder $E_\psi$ reads exact simulator states $\mathbf{x}_t^{\mathrm{priv}}$ and compresses them into a latent vector $\mathbf{e}_t$ to guide policy updates. At deployment, a student adapter $\Phi_\phi$ infers that latent vector $\hat{\mathbf{e}}_t$ solely from proprioceptive history $\mathbf{o}_{t-k:t}$, as extended by implicit terrain estimation in DreamWaQ \protect\hyperlink{ref39}{[39]} and concurrent state estimators \protect\hyperlink{ref159}{[159]}:

\[\mathbf{e}_t = E_{\psi}\bigl(\mathbf{x}_t^{\mathrm{priv}}\bigr), \qquad \hat{\mathbf{e}}_t = \Phi_{\phi}\bigl(\mathbf{o}_{t-k:t}\bigr), \qquad \min_{\phi}\; \mathbb{E}_{\xi \sim p(\Xi)}\!\left[\bigl\|\hat{\mathbf{e}}_t - \mathrm{sg}(\mathbf{e}_t)\bigr\|_2^2\right].\]
Across randomized physical parameters $\xi$ covering mass, friction, actuator strength, latency and terrain height, the reward function directly shapes the learned gait. Typical velocity objectives balance linear and angular velocity tracking plus swing clearance ($r_{\mathrm{air}}$) against torque magnitude, action rate jitter and positive mechanical joint power:

\[\begin{aligned} r_t &= w_v \exp\!\left(-\frac{\|\mathbf{v}_{xy,t} - \mathbf{v}_{xy,t}^*\|_2^2}{\sigma_v^2}\right) + w_\omega \exp\!\left(-\frac{(\omega_{z,t} - \omega_{z,t}^*)^2}{\sigma_\omega^2}\right) + r_{\mathrm{air}} \\ &\quad - w_\tau \|\boldsymbol{\tau}_t\|_2^2 - w_{\Delta a} \|\mathbf{a}_t - \mathbf{a}_{t-1}\|_2^2 - w_p \sum_{i} \max(\tau_{i,t}\dot{q}_{i,t},\, 0). \end{aligned}\]
These ingredients scaled field RL across quadruped agility with learned actuator models \protect\hyperlink{ref153}{[153]}, proprioceptive rough terrain \protect\hyperlink{ref154}{[154]} and perceptive mountain hiking \protect\hyperlink{ref155}{[155]}. On bipeds, parallel progress delivered feedback walking on Cassie \protect\hyperlink{ref151}{[151]} \protect\hyperlink{ref152}{[152]}, periodic gait rewards \protect\hyperlink{ref156}{[156]}, blind stair climbing \protect\hyperlink{ref157}{[157]}, parameterized velocity control \protect\hyperlink{ref158}{[158]} and agile bipedal soccer \protect\hyperlink{ref165}{[165]}. Subsequent work added smoothness constraints \protect\hyperlink{ref49}{[49]}, adversarial style terms \protect\hyperlink{ref160}{[160]}, egocentric visual locomotion, parkour and local navigation \protect\hyperlink{ref34}{[34]} \protect\hyperlink{ref35}{[35]} \protect\hyperlink{ref161}{[161]} \protect\hyperlink{ref162}{[162]} \protect\hyperlink{ref164}{[164]}, behavior-conditioned gaits \protect\hyperlink{ref36}{[36]} and unified loco-manipulation \protect\hyperlink{ref163}{[163]}. Recent frameworks and studies also advance humanoid transfer \protect\hyperlink{ref38}{[38]} \protect\hyperlink{ref53}{[53]}, transformer and next-token policies \protect\hyperlink{ref166}{[166]} \protect\hyperlink{ref167}{[167]} \protect\hyperlink{ref168}{[168]} and systematic locomotion reward comparisons \protect\hyperlink{ref169}{[169]}. Bridging learning and model-based control, residual learning with differentiable physics \protect\hyperlink{ref52}{[52]}, MPC-Net \protect\hyperlink{ref46}{[46]}, physical world models \protect\hyperlink{ref170}{[170]}, hybrid internal models \protect\hyperlink{ref171}{[171]} and denoising encoders \protect\hyperlink{ref172}{[172]} show how dynamics supervision improves adaptation.

Within reward-driven RL, compiling penalty weights $(w_\tau, w_{\Delta a}, w_p)$, observation history, normalization and simulator dynamics into fixed network parameters directly governs the energy and drift trade-offs measured in Section 4. When the objective broadens from tracking scalar velocity commands to coordinating natural whole-body motions, manual reward tuning becomes brittle and motivates motion imitation with learned world models.

\Needspace{4\baselineskip}\subsubsection{Motion imitation and world models}
To coordinate an entire humanoid body without tuning dozens of scalar rewards, imitation controllers draw motion structure directly from human motion capture (mocap) datasets \protect\hyperlink{ref173}{[173]} \protect\hyperlink{ref174}{[174]}. These pipelines proceed in 2 coupled stages. Constrained kinematic retargeting first maps human keypoints onto the robot skeleton while honoring joint limits and foot contacts \protect\hyperlink{ref40}{[40]}. Closed-loop physics tracking then trains a policy to reproduce those references via explicit phase-conditioned rewards as in DeepMimic \protect\hyperlink{ref12}{[12]} or learned style discriminators as in Adversarial Motion Priors (AMP) \protect\hyperlink{ref13}{[13]}:

\[\begin{aligned} r_t^{\mathrm{track}} &= w_q e^{-\alpha_q \|\mathbf{q}_t \ominus \mathbf{q}_t^{\mathrm{ref}}\|^2} + w_{\dot q} e^{-\alpha_{\dot q} \|\dot{\mathbf{q}}_t - \dot{\mathbf{q}}_t^{\mathrm{ref}}\|^2} + w_e e^{-\alpha_e \|\mathbf{p}_{e,t} - \mathbf{p}_{e,t}^{\mathrm{ref}}\|^2}, \\ r_t^{\mathrm{style}} &= \max\!\bigl(0,\; 1 - 0.25\,(D_\omega(s_t, s_{t+1}) - 1)^2\bigr). \end{aligned}\]
These 2 objectives advanced humanoid control along 3 lines, starting with latent skill spaces via Adversarial Skill Embeddings \protect\hyperlink{ref20}{[20]}, conditional variational autoencoders (VAEs) \protect\hyperlink{ref177}{[177]}, ControlVAE \protect\hyperlink{ref178}{[178]}, Conditional Adversarial Latent Models (CALM) \protect\hyperlink{ref179}{[179]} and motion representations \protect\hyperlink{ref41}{[41]}. A second line pursued long-horizon tracking and recovery through Perpetual Humanoid Control (PHC) \protect\hyperlink{ref21}{[21]}, residual force control \protect\hyperlink{ref175}{[175]}, supervised tracking \protect\hyperlink{ref176}{[176]}, BeyondMimic \protect\hyperlink{ref22}{[22]}, MaskedMimic \protect\hyperlink{ref37}{[37]} and HOVER \protect\hyperlink{ref23}{[23]}. Related controllers broadened this tracking capability to fall recovery \protect\hyperlink{ref185}{[185]}, adaptive motion optimization \protect\hyperlink{ref187}{[187]}, quasi-static balance \protect\hyperlink{ref188}{[188]}, dynamic martial arts \protect\hyperlink{ref190}{[190]} and mixture-of-experts trackers \protect\hyperlink{ref191}{[191]}. A third line linked human pose streams to whole-body teleoperation in H2O \protect\hyperlink{ref24}{[24]}, OmniH2O \protect\hyperlink{ref25}{[25]}, ExBody \protect\hyperlink{ref180}{[180]}, HumanPlus \protect\hyperlink{ref181}{[181]}, ExBody2 \protect\hyperlink{ref182}{[182]}, Mobile-TeleVision \protect\hyperlink{ref183}{[183]}, HOMIE \protect\hyperlink{ref184}{[184]}, TWIST \protect\hyperlink{ref186}{[186]}, TWIST2 \protect\hyperlink{ref55}{[55]} and CLONE \protect\hyperlink{ref189}{[189]}. Extending this third line, SONIC \protect\hyperlink{ref26}{[26]}, MimicAll \protect\hyperlink{ref27}{[27]}, METATRON \protect\hyperlink{ref28}{[28]}, adversarial locomotion imitation \protect\hyperlink{ref54}{[54]} and force-adaptive loco-manipulation \protect\hyperlink{ref29}{[29]} broaden whole-body policies across embodiments, interaction forces and language or vision-language-action (VLA) interfaces. Across these imitation pipelines, sequence action models like Decision Transformer \protect\hyperlink{ref86}{[86]} and Diffusion Policy \protect\hyperlink{ref87}{[87]} plus suites like MimicKit \protect\hyperlink{ref78}{[78]} and ProtoMotions \protect\hyperlink{ref79}{[79]} show that reference timing, skeleton conventions and sequence horizons must be archived with policy weights.

Because model-free imitation consumes millions of simulator transitions per clip, recent motion trackers adapt learned differentiable world-model foundations \protect\hyperlink{ref30}{[30]} \protect\hyperlink{ref31}{[31]} to whole-body control. Systems such as SuperMimic \protect\hyperlink{ref11}{[11]} and morphology-conditioned MorphMimic \protect\hyperlink{ref81}{[81]} fit a differentiable neural dynamics model $f_\eta$ over a multi-step dynamics horizon $H_{\mathrm{wm}}$. They then optimize the tracking policy $\pi_\theta$ by backpropagating analytical gradients through imagined rollouts of policy horizon $H$:

\[\begin{aligned} \mathcal{L}_{\mathrm{wm}}(\eta) = \frac{1}{H_{\mathrm{wm}}} \sum_{k=1}^{H_{\mathrm{wm}}} \Bigl(&\lambda_p \|\hat{\mathbf{p}}_{t+k} - \mathbf{p}_{t+k}\|^2 + \lambda_R \|\log(\hat{\mathbf{R}}_{t+k}^{\top}\mathbf{R}_{t+k})\|^2 \\ &+ \lambda_q \|\hat{\mathbf{q}}_{t+k} - \mathbf{q}_{t+k}\|^2 + \lambda_{\dot q} \|\hat{\dot{\mathbf{q}}}_{t+k} - \dot{\mathbf{q}}_{t+k}\|^2\Bigr), \end{aligned}\]
\[J_{\mathrm{actor}}(\theta) = \mathbb{E}_{s_0 \sim \mathcal{D}}\!\left[\sum_{h=0}^{H-1} \gamma^h r(\hat{s}_h, a_h) + \gamma^H V_{\zeta}(\hat{s}_H)\right], \qquad \hat{s}_{h+1} = f_{\eta}(\hat{s}_h, a_h), \quad a_h \sim \pi_\theta(\cdot \mid \hat{s}_h).\]
A longer policy horizon $H$ lets each action shape rewards later in the gait cycle, while a longer dynamics horizon $H_{\mathrm{wm}}$ asks the world model to predict across more contact transitions. Section 4.3.2 isolates both horizons quantitatively, while Section 2.2 next examines how deployed systems compose all 4 families into layered pipelines constrained by physical actuators.

\Needspace{7\baselineskip}\subsection{Cross-family composition and actuation gaps}
\Needspace{4\baselineskip}\subsubsection{Cross-family composition}
\begin{figure}[tb]\centering\includegraphics[width=\linewidth,height=0.53\textheight,keepaspectratio]{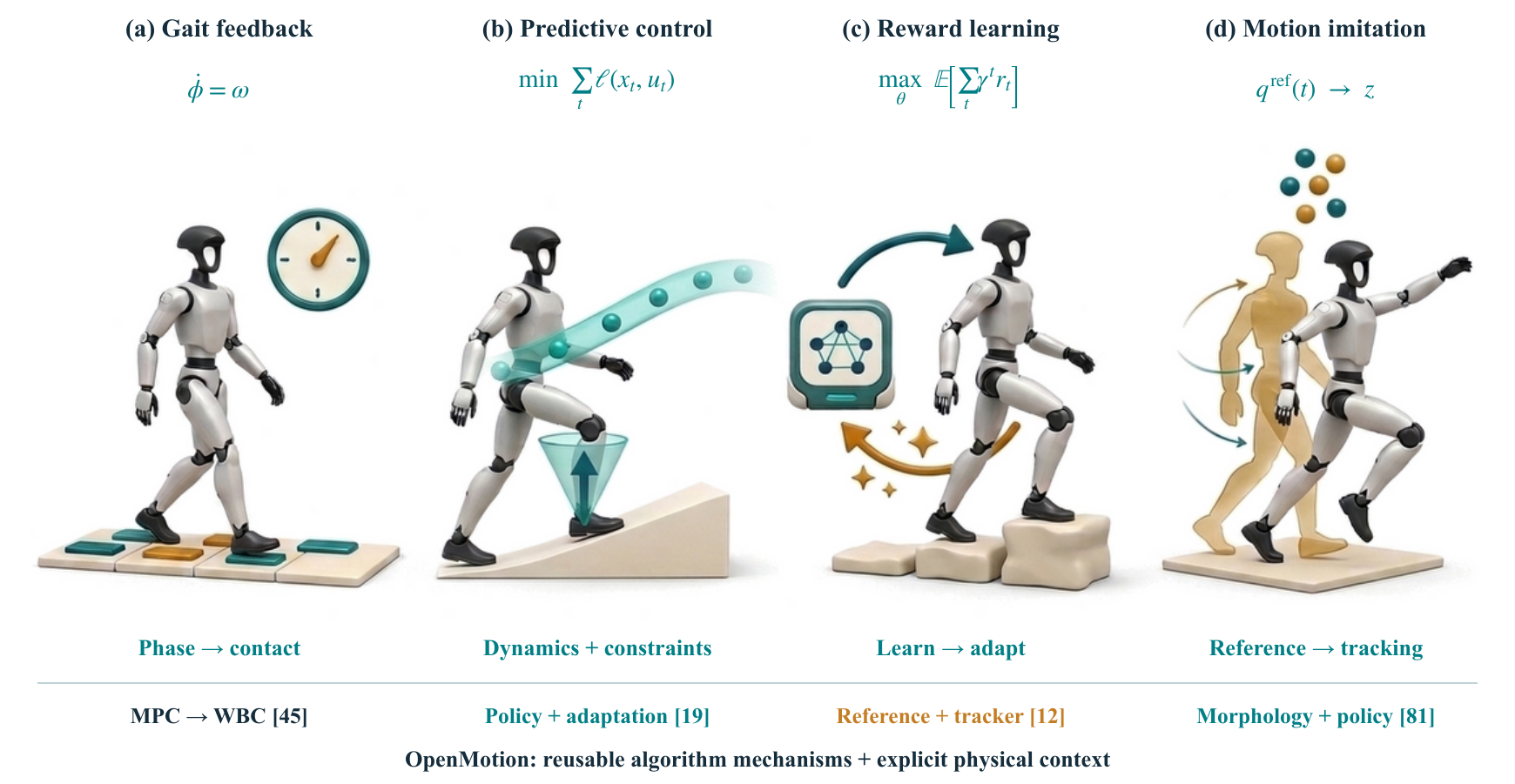}\caption{Complementary mechanisms of motion control. Gait feedback organizes support and phase, predictive control plans under dynamics and constraints, learned feedback adapts actions from experience, and motion imitation supplies reference structure. These mechanisms combine in MPC with whole-body execution \protect\hyperlink{ref45}{[45]}, online adaptation \protect\hyperlink{ref19}{[19]}, reference tracking \protect\hyperlink{ref12}{[12]} and morphology-conditioned sharing \protect\hyperlink{ref81}{[81]}. The robot scenes illustrate concepts.}\label{algorithm_composition}\end{figure}

In deployed robots, the 4 families of Section 2.1 rarely run in isolation, because practitioners compose their complementary strengths into layered architectures (\hyperref[algorithm_composition]{Figure 3}). A predictive contact planner can supply reference forces to a whole-body controller \protect\hyperlink{ref45}{[45]}, while an online adapter can feed latent dynamics estimates into a learned walking policy \protect\hyperlink{ref19}{[19]}. Similarly, reference motions can condition a tracking policy \protect\hyperlink{ref12}{[12]} or a shared world model \protect\hyperlink{ref81}{[81]}, and an MPC solver can supervise offline policy learning as in MPC-Net \protect\hyperlink{ref46}{[46]}.

When distinct control families share one loop, interface conventions become scientific variables that directly govern physical behavior. Environment APIs and benchmarks including Gym \protect\hyperlink{ref82}{[82]}, Gymnasium \protect\hyperlink{ref195}{[195]}, dm\_control \protect\hyperlink{ref193}{[193]} \protect\hyperlink{ref194}{[194]} and multi-task suites \protect\hyperlink{ref83}{[83]} \protect\hyperlink{ref84}{[84]} \protect\hyperlink{ref85}{[85]}, alongside fast physics engines \protect\hyperlink{ref192}{[192]} \protect\hyperlink{ref196}{[196]} \protect\hyperlink{ref197}{[197]} and geometric motion composition \protect\hyperlink{ref198}{[198]}, popularized array step loops. Yet identical numerical targets produce completely different motions when interpreted as absolute joint positions versus offsets from a nominal stance. Beyond action semantics, reproducible comparison also depends on statistical rigor and provenance, as single-seed RL evaluations are notoriously fragile \protect\hyperlink{ref7}{[7]} \protect\hyperlink{ref199}{[199]} \protect\hyperlink{ref200}{[200]}. Cross-embodiment VLA models including RT-2 \protect\hyperlink{ref201}{[201]}, Open X-Embodiment \protect\hyperlink{ref202}{[202]}, Octo \protect\hyperlink{ref203}{[203]}, OpenVLA \protect\hyperlink{ref204}{[204]}, $\pi_0$ \protect\hyperlink{ref205}{[205]} and GR00T N1 \protect\hyperlink{ref206}{[206]}, alongside humanoid syntheses \protect\hyperlink{ref207}{[207]}, likewise need auditable contracts linking metrics to seeds, provenance \protect\hyperlink{ref40}{[40]} \protect\hyperlink{ref41}{[41]} and settings.

\Needspace{4\baselineskip}\subsubsection{Actuation topologies and reality gaps}
Closed-loop controller behavior also depends on the electromechanical hardware forming the lower half of \hyperref[algorithm_evolution]{Figure 2}. Across the 34 platforms in Appendix A (\hyperref[catalog_34_robots_table]{Table 10}), 5 actuation topologies dominate, beginning with quasi-direct-drive (QDD) motors at low gear ratios ($N = 6$–12, such as Unitree G1, Go2 and Berkeley Humanoid). The remaining 4 topologies cover high-ratio harmonic drives ($N = 50$–160, HRP series and TALOS), series elastic actuators (SEA), hydraulic cylinders (early Atlas) and closed-chain linkages or leaf springs (Agility Cassie and Digit). Each topology modifies rigid-body dynamics through reflected rotor inertia scaling with $N_i^2$, motor torque–speed voltage limits and hardware transport delay $\tau_d$:

\[\begin{aligned} \mathbf{M}_{\mathrm{eff}}(\mathbf{q}) &= \mathbf{M}(\mathbf{q}) + \mathrm{diag}\!\bigl(N_i^2 J_{m,i}\bigr), \qquad \mathbf{u}_{\mathrm{hw}}(t) = \mathbf{u}_{\mathrm{ctrl}}(t - \tau_d), \\ |\tau_i(t)| &\le \min\!\Bigl(\tau_{i,\max},\; \frac{k_{t,i}}{R_i}\bigl(V_{\mathrm{bus}} - k_{e,i} N_i |\dot{q}_i(t)|\bigr)\Bigr). \end{aligned}\]
These 3 relations show directly why actuation topology governs which control laws transfer reliably across hardware. Because QDD actuators keep $N_i^2 J_{m,i}$ small, impact energy dissipates passively with transparent current torque control, supporting agile RL and convex MPC without ankle force sensors. High-ratio harmonic drives offer greater static holding torque for stiff ZMP tracking, while their large reflected inertia requires active admittance damping on unexpected step drops. Closed-chain linkages enforce loop constraints $\boldsymbol{\phi}_{\mathrm{loop}}(\mathbf{q}) = \mathbf{0}$ that move motor mass toward the pelvis, explaining why Agility Digit has $n_v = 107$ velocity coordinates in \hyperref[catalog_34_robots_table]{Table 10} despite far fewer motors.

Mapping physical plants into simulation exposes 4 fidelity gaps, starting with actuator errors from unmodeled back-electromotive force (back-EMF) voltage sag, armature inertia and rotor damping. The remaining 3 gaps stem from round-trip transport delays (10–30 ms on field humanoids), compliant rubber soles versus rigid contacts, and inertial measurement unit (IMU) drift compounded by foot slip. To prevent controllers from masking that fourth estimation gap with simulator ground truth, OpenMotion prohibits oracle root-position feedback in authentic deployments and logs observation privileges in every experiment bundle.

\Needspace{5\baselineskip}\subsection{Comparison with shared infrastructures}
These algorithmic and hardware invariants define 5 capabilities that shared infrastructure must standardize: multi-body schemas, heterogeneous control loops, body-scaled tasks, multi-axis metrics and exact replay. Existing ecosystems cover distinct subsets of these needs, from RL and imitation benchmarks \protect\hyperlink{ref2}{[2]} \protect\hyperlink{ref3}{[3]} \protect\hyperlink{ref4}{[4]} \protect\hyperlink{ref88}{[88]} to modular policy interfaces \protect\hyperlink{ref5}{[5]} \protect\hyperlink{ref6}{[6]} \protect\hyperlink{ref9}{[9]} \protect\hyperlink{ref10}{[10]} that leave legged task scaling and model-based solvers separate.

\hyperref[system_comparison]{Table 2} compares 10 representative frameworks and benchmarks against OpenMotion across 8 infrastructure capabilities. Prior suites specialize in online optimization (OCS2 \protect\hyperlink{ref14}{[14]}), single-paradigm RL or imitation (legged\_gym \protect\hyperlink{ref8}{[8]}, Isaac Lab \protect\hyperlink{ref80}{[80]}, Playground \protect\hyperlink{ref3}{[3]}, mjlab \protect\hyperlink{ref18}{[18]}, TWIST2 \protect\hyperlink{ref55}{[55]} and SuperMimic \protect\hyperlink{ref11}{[11]}), or general policy interfaces without body-scaled tasks (XPolicyLab \protect\hyperlink{ref10}{[10]}). OpenMotion brings all 8 capabilities into one runtime so every substituted body, controller or task retains the exact physical conditions under which it was measured (formalized in Section 3.3).

\begin{table}[tb]\centering\caption{Comparison of representative legged motion-control frameworks and benchmarks across 8 infrastructure capabilities (\textcolor{green!55!black}{\ensuremath{\checkmark}} native support, \textcolor{orange!78!black}{\ensuremath{\triangle}} partial or limited support, \textcolor{red!70!black}{\ensuremath{\times}} not supported). OpenMotion unifies multi-body catalogs, cross-paradigm execution across all 4 control families, dimensionless tasks, multi-dimensional evaluation, deterministic replay and ablation-backed reference recipes.}\label{system_comparison}\small\setlength{\tabcolsep}{0.85mm}\renewcommand{\arraystretch}{1.22}\begin{tabular}{>{\raggedright\arraybackslash}p{42.112mm}>{\centering\arraybackslash}p{11.77mm}>{\centering\arraybackslash}p{13.994mm}>{\centering\arraybackslash}p{13.601mm}>{\centering\arraybackslash}p{13.601mm}>{\centering\arraybackslash}p{12.817mm}>{\centering\arraybackslash}p{13.601mm}>{\centering\arraybackslash}p{13.601mm}>{\centering\arraybackslash}p{13.601mm}}\toprule {\footnotesize\textbf{Framework / Benchmark}} & {\footnotesize\textbf{Multi-Body}} & {\footnotesize\textbf{Cross-Paradigm}} & {\footnotesize\textbf{Model / MPC}} & {\footnotesize\textbf{RL \& Imitation}} & {\footnotesize\textbf{H-Scaled Tasks}} & {\footnotesize\textbf{Multi-Dim. Eval}} & {\footnotesize\textbf{Exact Replay}} & {\footnotesize\textbf{Verified Recipes}} \\ \midrule
OCS2/WB-MPC \protect\hyperlink{ref14}{[14]}\protect\hyperlink{ref101}{[101]} & \textcolor{orange!78!black}{\ensuremath{\triangle}} & \textcolor{red!70!black}{\ensuremath{\times}} & \textcolor{green!55!black}{\ensuremath{\checkmark}} & \textcolor{red!70!black}{\ensuremath{\times}} & \textcolor{red!70!black}{\ensuremath{\times}} & \textcolor{orange!78!black}{\ensuremath{\triangle}} & \textcolor{red!70!black}{\ensuremath{\times}} & \textcolor{orange!78!black}{\ensuremath{\triangle}} \\
legged\_gym \protect\hyperlink{ref8}{[8]} & \textcolor{orange!78!black}{\ensuremath{\triangle}} & \textcolor{red!70!black}{\ensuremath{\times}} & \textcolor{red!70!black}{\ensuremath{\times}} & \textcolor{green!55!black}{\ensuremath{\checkmark}} & \textcolor{red!70!black}{\ensuremath{\times}} & \textcolor{orange!78!black}{\ensuremath{\triangle}} & \textcolor{red!70!black}{\ensuremath{\times}} & \textcolor{orange!78!black}{\ensuremath{\triangle}} \\
Isaac Lab \protect\hyperlink{ref80}{[80]} & \textcolor{green!55!black}{\ensuremath{\checkmark}} & \textcolor{orange!78!black}{\ensuremath{\triangle}} & \textcolor{orange!78!black}{\ensuremath{\triangle}} & \textcolor{green!55!black}{\ensuremath{\checkmark}} & \textcolor{red!70!black}{\ensuremath{\times}} & \textcolor{orange!78!black}{\ensuremath{\triangle}} & \textcolor{orange!78!black}{\ensuremath{\triangle}} & \textcolor{orange!78!black}{\ensuremath{\triangle}} \\
HumanoidBench \protect\hyperlink{ref2}{[2]} & \textcolor{orange!78!black}{\ensuremath{\triangle}} & \textcolor{red!70!black}{\ensuremath{\times}} & \textcolor{red!70!black}{\ensuremath{\times}} & \textcolor{green!55!black}{\ensuremath{\checkmark}} & \textcolor{red!70!black}{\ensuremath{\times}} & \textcolor{orange!78!black}{\ensuremath{\triangle}} & \textcolor{red!70!black}{\ensuremath{\times}} & \textcolor{red!70!black}{\ensuremath{\times}} \\
LocoMuJoCo \protect\hyperlink{ref4}{[4]} & \textcolor{green!55!black}{\ensuremath{\checkmark}} & \textcolor{orange!78!black}{\ensuremath{\triangle}} & \textcolor{red!70!black}{\ensuremath{\times}} & \textcolor{green!55!black}{\ensuremath{\checkmark}} & \textcolor{red!70!black}{\ensuremath{\times}} & \textcolor{orange!78!black}{\ensuremath{\triangle}} & \textcolor{orange!78!black}{\ensuremath{\triangle}} & \textcolor{orange!78!black}{\ensuremath{\triangle}} \\
MuJoCo Playground \protect\hyperlink{ref3}{[3]} & \textcolor{green!55!black}{\ensuremath{\checkmark}} & \textcolor{red!70!black}{\ensuremath{\times}} & \textcolor{red!70!black}{\ensuremath{\times}} & \textcolor{green!55!black}{\ensuremath{\checkmark}} & \textcolor{red!70!black}{\ensuremath{\times}} & \textcolor{orange!78!black}{\ensuremath{\triangle}} & \textcolor{orange!78!black}{\ensuremath{\triangle}} & \textcolor{green!55!black}{\ensuremath{\checkmark}} \\
mjlab \protect\hyperlink{ref18}{[18]} & \textcolor{green!55!black}{\ensuremath{\checkmark}} & \textcolor{red!70!black}{\ensuremath{\times}} & \textcolor{red!70!black}{\ensuremath{\times}} & \textcolor{green!55!black}{\ensuremath{\checkmark}} & \textcolor{red!70!black}{\ensuremath{\times}} & \textcolor{orange!78!black}{\ensuremath{\triangle}} & \textcolor{orange!78!black}{\ensuremath{\triangle}} & \textcolor{orange!78!black}{\ensuremath{\triangle}} \\
TWIST2 \protect\hyperlink{ref55}{[55]} & \textcolor{orange!78!black}{\ensuremath{\triangle}} & \textcolor{red!70!black}{\ensuremath{\times}} & \textcolor{red!70!black}{\ensuremath{\times}} & \textcolor{green!55!black}{\ensuremath{\checkmark}} & \textcolor{red!70!black}{\ensuremath{\times}} & \textcolor{orange!78!black}{\ensuremath{\triangle}} & \textcolor{orange!78!black}{\ensuremath{\triangle}} & \textcolor{green!55!black}{\ensuremath{\checkmark}} \\
SuperMimic \protect\hyperlink{ref11}{[11]} & \textcolor{orange!78!black}{\ensuremath{\triangle}} & \textcolor{orange!78!black}{\ensuremath{\triangle}} & \textcolor{red!70!black}{\ensuremath{\times}} & \textcolor{green!55!black}{\ensuremath{\checkmark}} & \textcolor{red!70!black}{\ensuremath{\times}} & \textcolor{orange!78!black}{\ensuremath{\triangle}} & \textcolor{orange!78!black}{\ensuremath{\triangle}} & \textcolor{green!55!black}{\ensuremath{\checkmark}} \\
XPolicyLab \protect\hyperlink{ref10}{[10]} & \textcolor{orange!78!black}{\ensuremath{\triangle}} & \textcolor{orange!78!black}{\ensuremath{\triangle}} & \textcolor{red!70!black}{\ensuremath{\times}} & \textcolor{green!55!black}{\ensuremath{\checkmark}} & \textcolor{red!70!black}{\ensuremath{\times}} & \textcolor{orange!78!black}{\ensuremath{\triangle}} & \textcolor{green!55!black}{\ensuremath{\checkmark}} & \textcolor{orange!78!black}{\ensuremath{\triangle}} \\
\midrule\rowcolor[HTML]{ECF4F4}\textbf{OpenMotion (this work)} & \textcolor{green!55!black}{\ensuremath{\checkmark}} & \textcolor{green!55!black}{\ensuremath{\checkmark}} & \textcolor{green!55!black}{\ensuremath{\checkmark}} & \textcolor{green!55!black}{\ensuremath{\checkmark}} & \textcolor{green!55!black}{\ensuremath{\checkmark}} & \textcolor{green!55!black}{\ensuremath{\checkmark}} & \textcolor{green!55!black}{\ensuremath{\checkmark}} & \textcolor{green!55!black}{\ensuremath{\checkmark}} \\
\bottomrule\end{tabular}\end{table}
\Needspace{5\baselineskip}\subsection{Unified resource registry and deployment catalog}
\begin{figure}[tb]\centering\includegraphics[width=\linewidth,height=0.44\textheight,keepaspectratio]{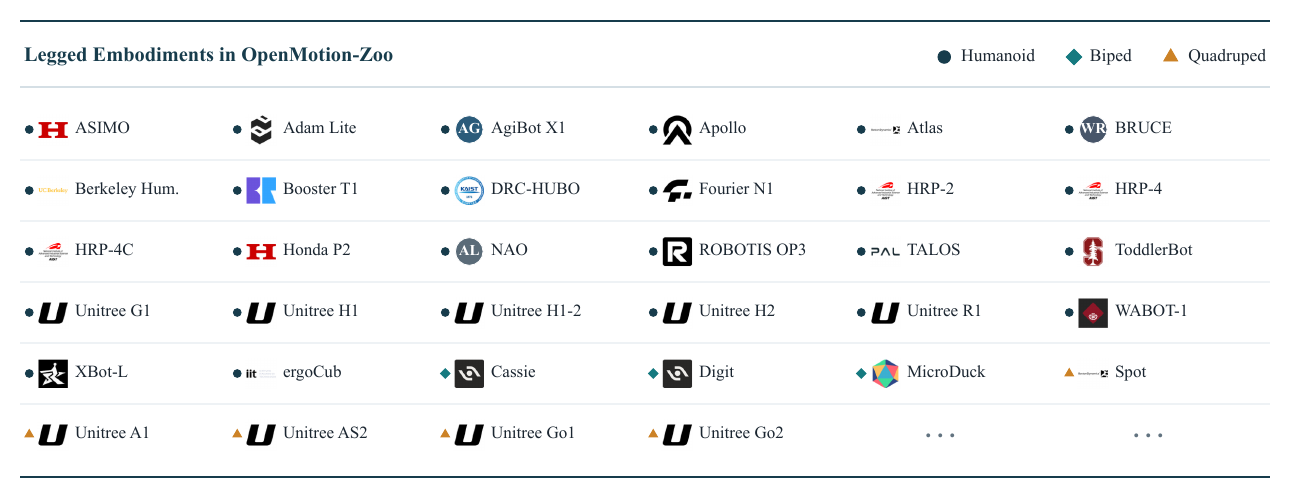}\caption{Catalog of 34 platforms in OpenMotion-Zoo. Circles mark 26 humanoids, diamonds mark 3 other bipeds and triangles mark 5 quadrupeds. \hyperref[catalog_34_robots_table]{Table 10} lists the models and their specifications.}\label{zoo_ecosystem_wall}\end{figure}

To operationalize these 8 capabilities, the OpenMotion-Zoo registry binds each control method to the robot models, observations and command schemas it requires. On the hardware side, \hyperref[zoo_ecosystem_wall]{Figure 4} indexes 34 legged platforms, comprising 26 humanoids, 3 other bipeds and 5 quadrupeds (Appendix A, \hyperref[catalog_34_robots_table]{Table 10}). For this study, we compiled 22 models in MuJoCo ranging from 0.74 to 94.00 kg, including 19 actuated robots and 3 passive models with $n_u = 0$. On the algorithm side, the catalog organizes 55 methods across \hyperref[families]{Table 1}'s 4 families, combining taxonomy specifications with 3 verified components and 7 external stacks executed in Section 4 (Appendix B, \hyperref[catalog_55_algorithms_table]{Table 11}).

Each catalog entry declares what a method assumes, while running it requires pairing that specification with a compatible robot model, controller implementation and trained weights when applicable. Section 3 describes how OpenMotion-Infra checks these requirements before simulation, and Section 4 applies those checks to analytical walkers, nonlinear MPC, velocity policies and motion trackers including SuperMimic \protect\hyperlink{ref11}{[11]}.

\Needspace{5\baselineskip}\section{OpenMotion-Infra: From controller specifications to comparable trials}
\begin{figure}[tb]\centering\includegraphics[width=\linewidth,height=0.41\textheight,keepaspectratio]{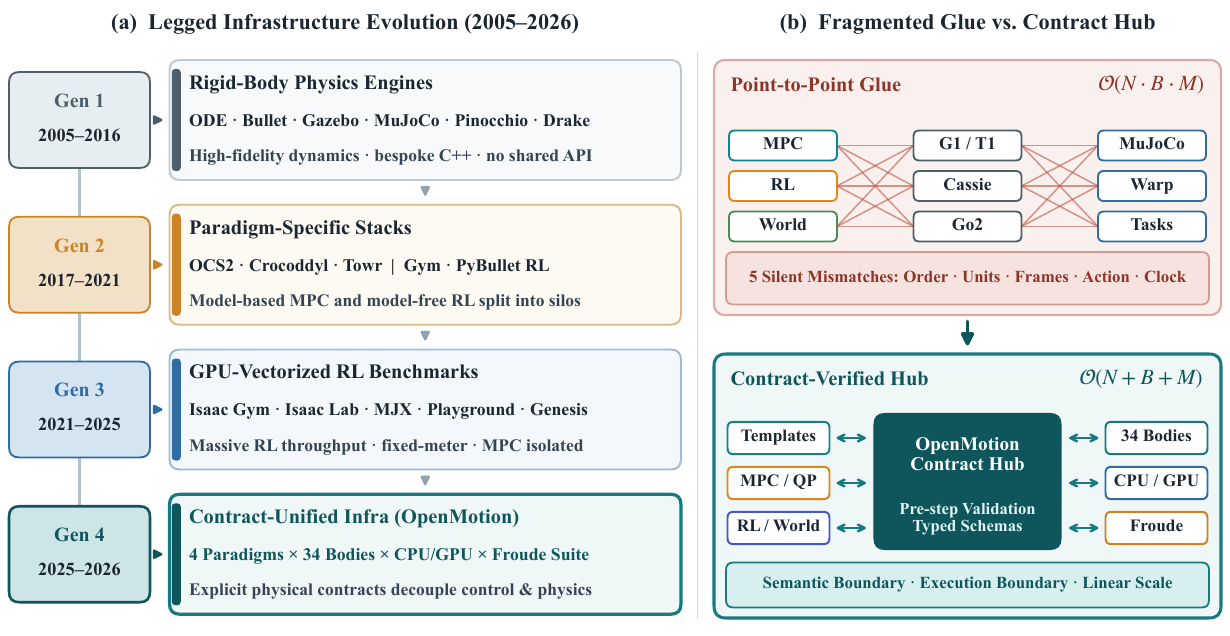}\caption{How controller integration changes with shared interfaces. The counts in (b) compare the number of adapters under pairwise and modular designs assuming compatible inputs and outputs. Each deployment still requires evaluation.}\label{infra_landscape_survey}\end{figure}

Section 2 showed that controllers across the 4 families assume distinct inertial models, joint orderings, observation histories and control clocks. Writing separate integration code for every combination of $N$ controllers, $B$ bodies and $M$ tasks would require $NBM$ bespoke couplings. A shared interface reduces that integration burden so each controller, body and task implements the shared contract only once across compatible combinations (\hyperref[infra_landscape_survey]{Figure 5}).

Building on the policy and environment split in XPolicyLab \protect\hyperlink{ref10}{[10]}, OpenMotion-Infra defines the data crossing this interface (\hyperref[fig1]{Figure 6}) and verifies the physical semantics of every field (Tables 3 and 4, \hyperref[infra_paradigm_interfaces]{Figure 7}). Trajectories executed across that verified interface then feed directly into one common evaluation protocol (\hyperref[terrains]{Table 5}, \hyperref[infra_froude_protocol]{Figure 8}).

\Needspace{7\baselineskip}\subsection{System architecture and contract boundaries}
\Needspace{4\baselineskip}\subsubsection{System overview and formal decoupling}
\begin{figure}[tb]\centering\includegraphics[width=\linewidth,height=0.44\textheight,keepaspectratio]{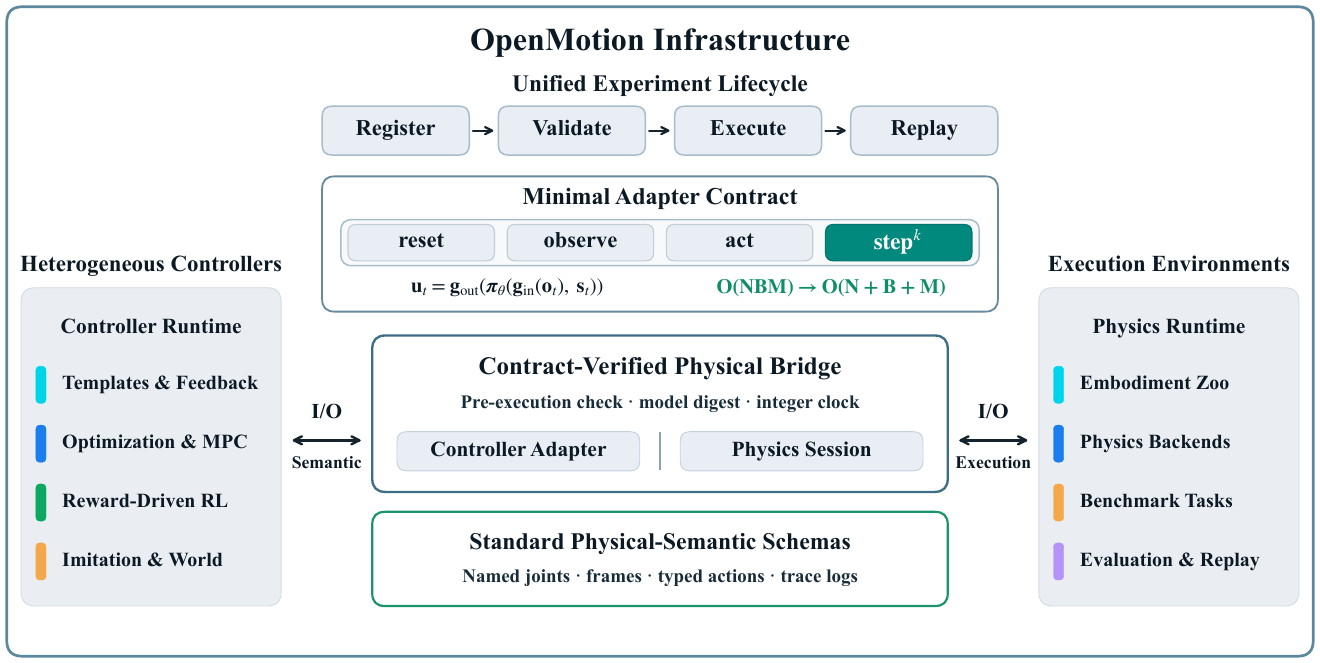}\caption{OpenMotion-Infra connects native controllers and physics backends, adapted from the policy–environment separation in \protect\hyperlink{ref10}{[10]}. The adapter prepares controller inputs and decodes actions while the runtime advances simulation and records states, contacts and task events.}\label{fig1}\end{figure}

To make this interface executable, 4 runtime components divide the loop: the physics backend advances robot dynamics while the session schedules control updates. Between them, the bridge checks exchanged physical quantities while the adapter handles native scaling and decoding for the controller. These components establish 2 boundaries in \hyperref[fig1]{Figure 6}: a \textbf{semantic boundary} fixing observation, action and trajectory schemas, and an \textbf{execution boundary} isolating inference from physics integration. Across those boundaries, a standardized observation $\mathbf{o}_t$ and optional internal controller state $\mathbf{s}_t$ (such as a recurrent state, phase clock, history window or warm-started QP duals) yield closed-loop commands in one unified form:

\[\mathbf{u}_t = g_{\mathrm{out}}\!\bigl(\pi_\theta\bigl(g_{\mathrm{in}}(\mathbf{o}_t),\,\mathbf{s}_t\bigr)\bigr),\qquad \mathbf{o}_t = \{\mathbf{q}_t,\,\dot{\mathbf{q}}_t,\,\mathbf{g}_{b,t},\,\mathbf{v}_{b,t},\,\boldsymbol{\omega}_{b,t},\,\mathbf{c}_t,\,\mathbf{m}_t\},\]
Here $\mathbf{q}_t$ and $\dot{\mathbf{q}}_t$ denote named joint positions and velocities, $\mathbf{g}_{b,t}$, $\mathbf{v}_{b,t}$ and $\boldsymbol{\omega}_{b,t}$ give body-frame gravity, linear velocity and angular velocity, $\mathbf{c}_t$ carries task commands and $\mathbf{m}_t$ stores metadata. Because OpenMotion fixes only the boundary maps $g_{\mathrm{in}}$ and $g_{\mathrm{out}}$ while leaving the internal law $\pi_\theta$ unconstrained, one loop runs analytical templates, MPC solvers, RL policies and world-model trackers without code forks.

\Needspace{4\baselineskip}\subsubsection{Minimal adapter contract and lifecycle}
Keeping new controllers easy to integrate requires a minimal lifecycle contract across the execution boundary. The first 3 of the adapter's 4 operations check compatibility at construction, reset internal state and clocks at the start of an episode, and read the declared observation fields. The fourth operation, \textbf{action emission}, returns a strongly typed, named joint command executed across $k_{\mathrm{sub}}$ integer physics sub-steps.

Around this adapter lifecycle, OpenMotion partitions infrastructure responsibilities across the 6 modular layers summarized in \hyperref[contracts]{Table 3}. The \textbf{body} layer declares the compiled physics model, named joints, nominal stance and actuator limits, the \textbf{controller} layer maps observations to typed commands, and the \textbf{task} layer defines terrain, commands, pushes and termination rules. Complementing them, the \textbf{training}, \textbf{experiment} and \textbf{discovery} layers manage policy export, closed-loop run records and versioned component inventories. This 6-layer split extends the episode isolation of XPolicyLab \protect\hyperlink{ref10}{[10]} to legged reset states, contact physics and multi-rate clocks so platform builders, algorithm authors and benchmark designers can contribute independently.

\Needspace{4\baselineskip}\subsubsection{Standardized observation, action and body schemas}
A subtle source of irreproducibility across locomotion codebases is mixing physical-unit conversion with policy-specific feature scaling. OpenMotion divides data ownership strictly at the semantic boundary: the session and bridge own compiled-model checks, quaternion attitude conversion, named-joint bijection and integer sub-stepping before observations reach any adapter. Each \textbf{adapter} then owns only controller-specific normalization, history stacking and native action decoding. Every controller–simulator handshake obeys 3 discrete-time physical relations governing integer clock ratio $k_{\mathrm{sub}}$, body attitude projection and 4 typed joint actuation modes (direct torque, proportional-derivative (PD) servo, velocity target and variable impedance):

\[\Delta t_{\mathrm{ctrl}} = k_{\mathrm{sub}}\,\Delta t_{\mathrm{phys}} \;\; (k_{\mathrm{sub}} \in \mathbb{Z}_{>0}), \qquad \mathbf{g}_b = \mathbf{R}_{wb}^{\top}(\mathbf{q}_{\mathrm{quat}})\,\begin{bmatrix}0 & 0 & -1\end{bmatrix}^{\top}, \qquad \mathbf{v}_{b} = \mathbf{R}_{wb}^{\top}\mathbf{v}_w.\]
\[\tau_i = \begin{cases} u_i & \text{(direct torque)} \\ k_{p,i}\bigl(q_{i,0} + \alpha_i u_i - q_i\bigr) - k_{d,i}\dot{q}_i & \text{(position PD servo)} \\ k_{v,i}\bigl(u_i - \dot{q}_i\bigr) & \text{(velocity target)} \\ k_{p,i}(u_i)\bigl(q_i^*(u_i) - q_i\bigr) - k_{d,i}(u_i)\dot{q}_i & \text{(variable impedance)} \end{cases}\]
Before the first physics step, the runtime binds controller indices $\pi_{\mathrm{ctrl}}$ to simulation indices $\pi_{\mathrm{sim}}$ by joint name and verifies a strict bijection. During execution, the run record logs commands, observations, physical states and termination events separately so changes in task conditions remain distinct from changes in policy behavior.

\begin{table}[tb]\centering\caption{Six infrastructure layers and their extension boundaries. A body, controller or task can be contributed through the corresponding contract and executed by the shared runner.}\label{contracts}\small\setlength{\tabcolsep}{2.0mm}\renewcommand{\arraystretch}{1.18}\begin{tabular}{>{\raggedright\arraybackslash}p{22.8mm}>{\raggedright\arraybackslash}p{71.44mm}>{\raggedright\arraybackslash}p{57.76mm}}\toprule {\footnotesize\textbf{Layer}} & {\footnotesize\textbf{Shared contract}} & {\footnotesize\textbf{Research use}} \\ \midrule
Body & Model, named joints, actuator semantics and reset policy & Reuse a physical embodiment \\
Controller & Observation dictionary to named joint commands & Replace feedback or optimization \\
Task & Scene, commands, disturbances and outcome rules & Share a motion challenge \\
Training & Body configuration, terrain family and policy export & Compare learning recipes \\
Experiment & Configuration, loaded resources, command records and terminal state & Reproduce a complete closed loop \\
Discovery & Versioned component and evidence inventories & Find compatible resources \\
\bottomrule\end{tabular}\end{table}
\Needspace{4\baselineskip}\subsubsection{Mechanism-to-contract synthesis}
\begin{figure}[tb]\centering\includegraphics[width=\linewidth,height=0.41\textheight,keepaspectratio]{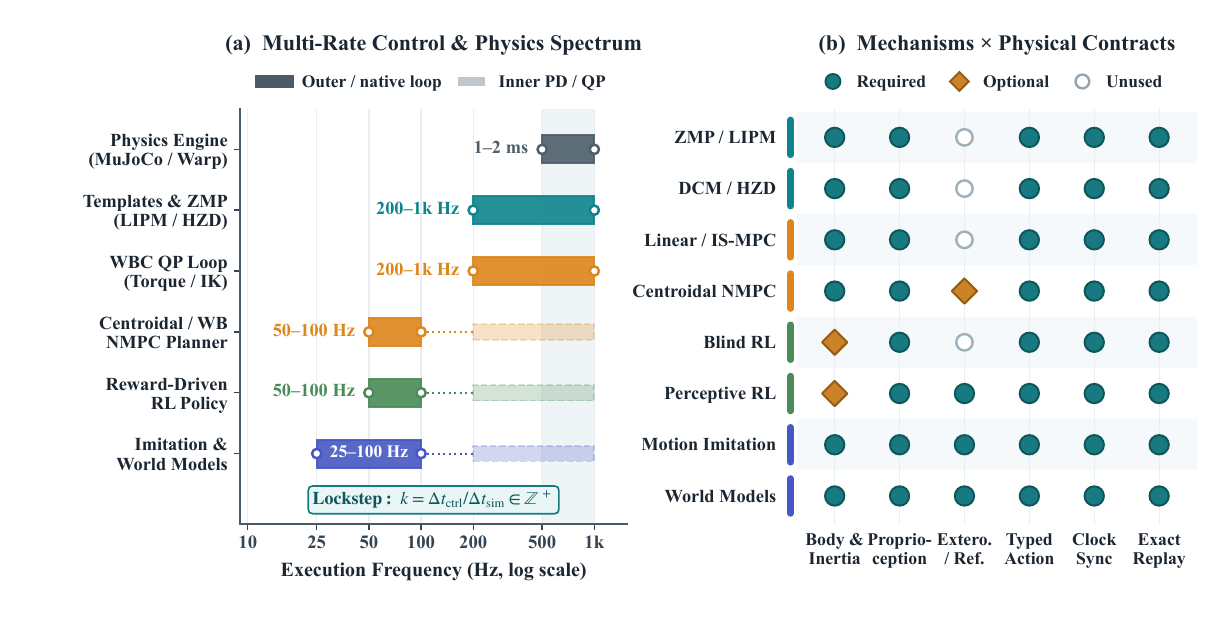}\caption{Control rates and information requirements. (a) Typical update frequencies for simulation, estimation and control. (b) Each row describes which physical quantities or reference signals the corresponding controller uses.}\label{infra_paradigm_interfaces}\end{figure}

Connecting these 6 layers to Section 2, we refine the 4 control families (\hyperref[families]{Table 1}) into 8 mechanisms and map each to its required observations, rates and checks (\hyperref[infra_paradigm_interfaces]{Figure 7} and \hyperref[survey_mechanism_contract_map]{Table 4}).

The frequency spans in \hyperref[infra_paradigm_interfaces]{Figure 7} explain why the contract records an explicit period for every loop, as whole-body solvers run at 200–1,000 Hz while planners and learned policies update at 25–100 Hz. \hyperref[survey_mechanism_contract_map]{Table 4} pairs those update rates with the exact body properties, state fields and consistency checks required at each tick.

\begin{table}[tb]\centering\caption{From control mechanisms to interface checks. Each row connects a method to the robot properties, observations and commands it assumes.}\label{survey_mechanism_contract_map}\scriptsize\setlength{\tabcolsep}{1.15mm}\renewcommand{\arraystretch}{1.17}\begin{tabular}{>{\raggedright\arraybackslash}p{27.565mm}>{\raggedright\arraybackslash}p{27.565mm}>{\raggedright\arraybackslash}p{21.939mm}>{\raggedright\arraybackslash}p{25.315mm}>{\raggedright\arraybackslash}p{25.315mm}>{\raggedright\arraybackslash}p{22.502mm}}\toprule {\scriptsize\textbf{Control mechanism}} & {\scriptsize\textbf{Core formulation}} & {\scriptsize\textbf{Body properties}} & {\scriptsize\textbf{Required observations}} & {\scriptsize\textbf{Command output \& rate}} & {\scriptsize\textbf{Consistency \& replay checks}} \\ \midrule
Passive \& ZMP / LIPM / foot-guided templates \protect\hyperlink{ref56}{[56]} \protect\hyperlink{ref57}{[57]} \protect\hyperlink{ref58}{[58]} \protect\hyperlink{ref59}{[59]} \protect\hyperlink{ref104}{[104]} \protect\hyperlink{ref106}{[106]} & Linear inverted pendulum \& preview LQR & Total mass, nominal CoM height, foot support polygon & CoM pose, torso attitude, foot contact state & Unactuated limit cycle or IK joint targets (200 Hz) & Gait-clock timing \& support-margin check \\
DCM / Capture Point \& HZD \protect\hyperlink{ref60}{[60]} \protect\hyperlink{ref61}{[61]} \protect\hyperlink{ref62}{[62]} \protect\hyperlink{ref63}{[63]} \protect\hyperlink{ref90}{[90]} \protect\hyperlink{ref108}{[108]} & Divergent motion mode \& virtual constraints & Natural pendulum frequency, closed-chain geometry & Floating-base pose, joint state, gait phase & Footstep targets or feedback-QP torques & Impact-event reset \& phase continuity check \\
Linear / IS-MPC \& DDP-ZMP \protect\hyperlink{ref69}{[69]} \protect\hyperlink{ref102}{[102]} \protect\hyperlink{ref103}{[103]} \protect\hyperlink{ref130}{[130]} & Quadratic ZMP tracking with stability constraint & Foot dimensions, joint velocity \& torque limits & Kinematic–inertial estimate (no simulator oracle) & Task-space QP to joint targets (200 Hz) & Integer physics substeps \& solver status record \\
Centroidal \& Whole-Body NMPC \protect\hyperlink{ref14}{[14]} \protect\hyperlink{ref32}{[32]} \protect\hyperlink{ref33}{[33]} \protect\hyperlink{ref47}{[47]} \protect\hyperlink{ref99}{[99]} \protect\hyperlink{ref101}{[101]} & Rigid-body dynamics with friction-cone bounds & Link inertias and foot contact frames & Full floating-base state \& contact schedule & Contact wrenches \& feedforward torques (60–80 Hz) & Solve-time budget \& compiled-model integrity \\
Hierarchical WBC \& OSC \protect\hyperlink{ref64}{[64]} \protect\hyperlink{ref65}{[65]} \protect\hyperlink{ref67}{[67]} \protect\hyperlink{ref114}{[114]} \protect\hyperlink{ref119}{[119]} \protect\hyperlink{ref128}{[128]} & Prioritized inverse-dynamics quadratic program & Actuated-joint map \& torque saturation bounds & Joint positions/velocities, base orientation & Direct joint torques (200–1,000 Hz) & Torque-limit \& finite-value safety guard \\
Sampling MPC / MPPI \& CEM \protect\hyperlink{ref15}{[15]} \protect\hyperlink{ref44}{[44]} \protect\hyperlink{ref48}{[48]} \protect\hyperlink{ref74}{[74]} & Cost-weighted parallel trajectory sampling & Deterministic physics scene for parallel rollouts & Full generalized robot positions \& velocities & Smoothed action trajectories (20–50 Hz) & Fixed random seed \& locked rollout horizon \\
Reward-Driven On-Policy RL \protect\hyperlink{ref3}{[3]} \protect\hyperlink{ref8}{[8]} \protect\hyperlink{ref18}{[18]} \protect\hyperlink{ref19}{[19]} \protect\hyperlink{ref34}{[34]} \protect\hyperlink{ref38}{[38]} \protect\hyperlink{ref42}{[42]} \protect\hyperlink{ref105}{[105]} & Clipped policy optimization over discounted return & Named joint order, default pose, PD stiffness/damping & Proprioceptive history, projected gravity, velocity command & Joint position offsets (50 Hz) & Exported-policy equivalence \& integer clock ratio \\
Imitation \& World Models \protect\hyperlink{ref11}{[11]} \protect\hyperlink{ref12}{[12]} \protect\hyperlink{ref13}{[13]} \protect\hyperlink{ref22}{[22]} \protect\hyperlink{ref30}{[30]} \protect\hyperlink{ref31}{[31]} \protect\hyperlink{ref55}{[55]} & Learned dynamics model \& imagined-horizon actor & Retargeted joint mapping \& root reference frame & Proprioception \& future reference motion window & Full-body joint position targets (50 Hz) & Reference-clip integrity \& initial-phase alignment \\
\bottomrule\end{tabular}\end{table}
\Needspace{7\baselineskip}\subsection{Execution, replay and extensions}
\Needspace{4\baselineskip}\subsubsection{Multi-backend execution and portable bundles}
Reproducing a closed-loop trial across machines or physics backends requires pinning the solver version alongside every input and state visited by the loop. Each completed run therefore exports a self-contained \textbf{experiment bundle} with 6 linked artifacts, starting with the run configuration, typed body schema and compiled physics model. The remaining 3 artifacts store tick-by-tick state and contact-wrench arrays, structured outcome metrics and a cryptographic digest covering controller revision, backend version, protocol identifier, privileges and seeds. Replaying saved states supports visual inspection of rendered motion, while re-executing the controller from the recorded initial state verifies that contacts, trajectories and outcomes agree across runs.

\Needspace{4\baselineskip}\subsubsection{Testing the controller interface}
Before any new body, controller or task enters a benchmark, OpenMotion runs 3 ordered verification gates of increasing cost \protect\hyperlink{ref10}{[10]}. Gate 1 runs \textbf{static registration checks} on descriptor schema keys, actuator declarations and Python entry points, and gate 2 executes \textbf{step-0 physical-semantic preflight} before the first physics step. Preflight hashes compiled geometry, inertias, limits, actuators and constraints independently of file names while verifying joint bijection, International System of Units (SI) consistency, frame polarity, action mode and integer clock ratios. Gate 3 completes \textbf{live rollout and replay checks} to confirm seed-paired closed-loop reproducibility across executions.

Testing gate 2 with 25 injected faults across 5 physical conventions confirmed that preflight rejected all 25 before simulation while accepting all 5 valid controls. Testing gate 3 across hosts, replaying 4 Windows bundles on Linux under MuJoCo 3.17.0 matched 96 of 112 arrays bit for bit, with a maximum difference of $5.70\times10^{-9}$ across all 112 arrays. To test whether switching physics backends alters dynamics even without foot contacts, we compared GPU-based MuJoCo Warp and Newton solvers against CPU MuJoCo over 500 integration steps (0.002 s each) on a two-link pendulum. Joint angle root-mean-square error (RMSE) reached $1.40\times10^{-6}$ rad for MuJoCo Warp, 0.00323 rad for Newton's Featherstone solver and 1.661 rad for Newton's semi-implicit solver. We therefore use CPU MuJoCo for the shared simulation protocol in Section 4 and identify results from native simulators separately.

\Needspace{4\baselineskip}\subsubsection{Plugin extension and workflow lifecycle}
Beyond checking pretrained controllers, controlled ablations also require training fresh policies under matched rewards and terrains. In the G1 training study, we used \textbf{mjlab} \protect\hyperlink{ref18}{[18]} for GPU simulation, specified the nominal pose and actuator gains from the robot description and evaluated the trained policies with the same task criteria. Following modular recipe workflows in embodied models \protect\hyperlink{ref6}{[6]} \protect\hyperlink{ref9}{[9]}, the framework also packages outer modifiers (including our height-scaled corridor guidance regulator) and versioned \textbf{reference configurations} pinning hyperparameters, revisions and failure limits.

To keep those configurations and modules extensible across laboratories, external packages register bodies, controllers and tasks through Python entry points so new robots reuse existing components whenever interfaces match. Whenever terrain geometry or scoring rules change, OpenMotion assigns a new protocol identifier while logging the seed schedule and parent manifest to keep comparisons traceable across revisions.

\Needspace{5\baselineskip}\subsection{Standardized evaluation and terrain protocol}
\begin{figure}[tb]\centering\includegraphics[width=\linewidth,height=0.4\textheight,keepaspectratio]{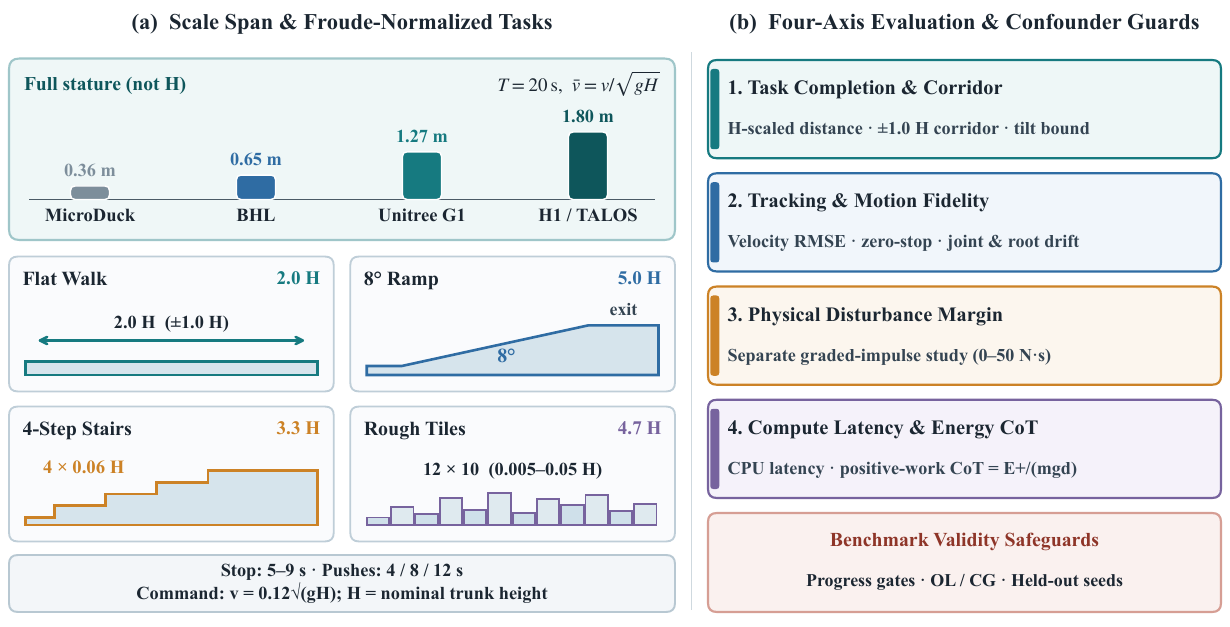}\caption{Scaling and evaluation. The robot silhouettes show overall stature. Command speed, travel distance and corridor width use nominal trunk height $H$. The graded impulse study measures disturbance response separately from the six tasks.}\label{infra_froude_protocol}\end{figure}

Even after a controller passes every interface gate, keeping a robot upright does not guarantee reaching a goal. OpenMotion-Infra therefore scores completion, tracking error, disturbance response and mechanical cost separately, scaling speed, distance and corridor width to each robot's size (\hyperref[infra_froude_protocol]{Figure 8}).

To prevent test overfitting, the 6-task locomotion benchmark separates development selection from held-out scoring. Command and execution settings are selected on 20 development seeds (81001–81020) and scored on 50 held-out seeds (91001–91050) per task, keeping all early falls and corridor exits in the pass-rate denominator.

\Needspace{4\baselineskip}\subsubsection{Terrain protocol and outcomes}
Let $H$ denote nominal trunk height above flat ground before reset noise, $g$ gravitational acceleration and $k$ the task distance in units of $H$. Applying one Froude-scaled rule sets target speed and travel distance consistently from compact bipeds to full-size humanoids (\hyperref[terrains]{Table 5}):

\[v_{\mathrm{cmd}}=0.12\sqrt{gH},\qquad d_{\mathrm{goal}}=kH.\]
Height scaling defines dimensionless speed $\bar v$ and dimensionless time $\tau$ for size-independent analysis, while our 6-task benchmark evaluates all robots over a common 20 s window and reports speeds in m/s:

\[\bar v=\frac{v}{\sqrt{gH}},\qquad \tau=t\sqrt{\frac{g}{H}}.\]
\begin{table}[tb]\centering\caption{Terrain geometry and minimum travel in the initial heading frame. The six-task benchmark uses a 20 s horizon and a corridor of half-width $H$.}\label{terrains}\small\setlength{\tabcolsep}{2.0mm}\renewcommand{\arraystretch}{1.18}\begin{tabular}{>{\raggedright\arraybackslash}p{27.36mm}>{\raggedright\arraybackslash}p{24.32mm}>{\raggedright\arraybackslash}p{100.32mm}}\toprule {\footnotesize\textbf{Terrain}} & {\footnotesize\textbf{Travel goal}} & {\footnotesize\textbf{What the task changes}} \\ \midrule
Flat & 2.0 H & Level support surface \\
Ramp & 5.0 H & 8\ensuremath{^{\circ}} incline over 4 H with an exit platform \\
Steps & 3.3 H & Four 0.06 H risers with 0.55 H treads \\
Rough & 4.7 H & 12 by 10 tiles with heights from 0.005 H to 0.05 H \\
\bottomrule\end{tabular}\end{table}
Beyond the 4 terrain tasks in \hyperref[terrains]{Table 5}, the benchmark adds 2 dynamic tests covering stop-and-restart control and lateral push recovery. Let $F$ denote surviving to time $T$ without a fall (trunk clearance below $0.45H$, tilt above $1.0$ rad or forbidden contact) and $G_j$ the task-specific gate for task $j$:

\[S_j=\mathbf{1}\!\left[F,\quad x(T)\geq kH,\quad \max_{u\leq T}|y(u)|\leq H,\quad \max_{u\leq T}\theta(u)\leq 0.8\,\mathrm{rad},\quad G_j\right].\]
Here $x$ and $y$ measure forward and lateral displacement in the initial heading frame, while $\theta$ measures trunk tilt. Corridor and tilt bounds apply at every step of the trial, so a robot that exits the lane fails even if it later returns to the centerline.

Each task gate $G_j$ enforces a distinct requirement: ramps, stairs and rough terrain check \hyperref[terrains]{Table 5}'s travel goals, while flat walking adds mean speed of at least $0.5v_{\mathrm{cmd}}$ and velocity RMSE at or below $0.35v_{\mathrm{cmd}}$. In stop-and-restart trials, a zero-speed command from 5 to 9 s requires mean absolute forward speed within $0.15v_{\mathrm{cmd}}$ during the stop window, followed by at least $1.5H$ of travel after restart. In lateral push recovery, 3 alternating 0.12 s impulses of $0.15\,m\,\mathrm{N\cdot s}$ (mass-normalized $\Delta v = 0.15$ m/s) arrive at 4, 8 and 12 s, checked over 2 s each. All 6 tasks enforce verified command delivery, and both dynamic tasks additionally require a final velocity error at or below $0.5v_{\mathrm{cmd}}$.

\Needspace{7\baselineskip}\subsection{Metrics and interpretation}
\Needspace{4\baselineskip}\subsubsection{Formal metric definitions}
Across these tasks, dimensionless speed $\bar v$ equals the square root of the Froude number, with $c_v = 0.12$ setting target speed and trunk height $H$ normalizing travel $\bar{x}_H$ and peak lateral excursion $y_{\max,H}$:

\[\bar v = \sqrt{\mathrm{Fr}} = \frac{v}{\sqrt{g H}}, \quad v^* = c_v \sqrt{g H}, \quad \bar{x}_H = \frac{x(T) - x(0)}{H}, \quad y_{\max,H} = \frac{\max_{t \in [0,T]} |y(t) - y(0)|}{H}.\]
Tracking accuracy covers planar speed error in velocity ablations, joint angle RMSE across actuated joints and 3D root position drift in whole-body imitation. For velocity benchmarks, we score forward speed error ($\mathrm{RMSE}_v$) and stopping time $t_{\mathrm{stop}}$, when $|v_x|$ enters band $\epsilon_{\mathrm{stop}}$ and stays there for $\Delta_{\mathrm{hold}}$:

\[\mathrm{RMSE}_v = \sqrt{\frac{1}{K}\sum_{k=1}^{K} \bigl(v_{x,k} - v_{x,k}^*\bigr)^2}, \qquad t_{\mathrm{stop}} = \inf\!\left\{t \ge t_{\mathrm{cmd},0} : |v_x(\tau)| \le \epsilon_{\mathrm{stop}} \;\;\forall\, \tau \in [t,\, t + \Delta_{\mathrm{hold}}]\right\}.\]
Integrating positive joint power yields positive mechanical work $E_+$, which determines mean specific mechanical power $\bar P/m$ and mechanical cost of transport (CoT) over distance $d$, independent of motor losses and energy recovery:

\[E_+ = \int_{0}^{T} \sum_{i=1}^{n_u} \max\!\bigl(\tau_i(t)\,\dot{q}_i(t),\; 0\bigr)\,\mathrm{d}t, \qquad \frac{\bar{P}}{m} = \frac{E_+}{m T}, \qquad \mathrm{CoT} = \frac{E_+}{m g \, d},\]
In the separate graded push study, each pulse delivers impulse $J_{\mathrm{lat}}=F_{\mathrm{push}}\Delta t_{\mathrm{push}}$, inducing a mass-dependent free-body velocity shift $\Delta v_{\mathrm{lat}}$, while every pass fraction $\hat p$ over $n$ trials carries a Wilson 95\% confidence interval:

\[\Delta v_{\mathrm{lat}} = \frac{J_{\mathrm{lat}}}{m}, \qquad \mathrm{CI}_{95}^{\mathrm{Wilson}}(\hat{p}, n) = \frac{\hat{p} + \frac{z^2}{2n} \pm z\sqrt{\frac{\hat{p}(1-\hat{p})}{n} + \frac{z^2}{4n^2}}}{1 + \frac{z^2}{n}} \quad (z = 1.96).\]
\Needspace{4\baselineskip}\subsubsection{Conditions for comparison}
Interpreting these metrics accurately depends on which experimental variables remain fixed across a comparison. Each adapter pins its integration step, actuator limits and fall criteria, while reported latency times the exact solver or policy call under test. In paired steering studies, policy weights and initial states stay identical while switching between open-loop commands (OL) and corridor guidance (CG), leaving each robot's internal balance feedback active in both modes.

All benchmark trials model rigid-body contact dynamics in simulation, while hardware factors such as battery voltage, thermal throttling and compliant outdoor ground require dedicated physical tests. Each configuration in the 6-task benchmark contributes 300 held-out trials with checks on command delivery during the episode. With these interfaces (Figures 5–7) and Froude-scaled protocols (\hyperref[infra_froude_protocol]{Figure 8}) established, Section 4 deploys OpenMotion-Infra to benchmark controllers across embodiments, paradigms and training choices.

\Needspace{5\baselineskip}\section{OpenMotion-Study: Benchmarks and training choices}
OpenMotion-Study evaluates 10 biped models (8 in the 6-task benchmark plus Agility Cassie and JVRC1 as native-simulator references) and 3 Unitree quadrupeds (Go2, Go1 and A1) in closed loop. Sections 4.1 and 4.2 compare cross-embodiment deployments on the 6 tasks and benchmark all 4 control families on Unitree G1 in completion, latency, mechanical work and push recovery. Sections 4.3 to 4.5 then isolate training choices on G1, test reuse across new motions and quadruped models, and synthesize a task-oriented guide for selecting controllers.

\Needspace{7\baselineskip}\subsection{Cross-embodiment and same-body benchmarks}
\Needspace{4\baselineskip}\subsubsection{Held-out six-task benchmark}
\begin{figure}[!htbp]\centering\includegraphics[width=\linewidth,height=0.31\textheight,keepaspectratio]{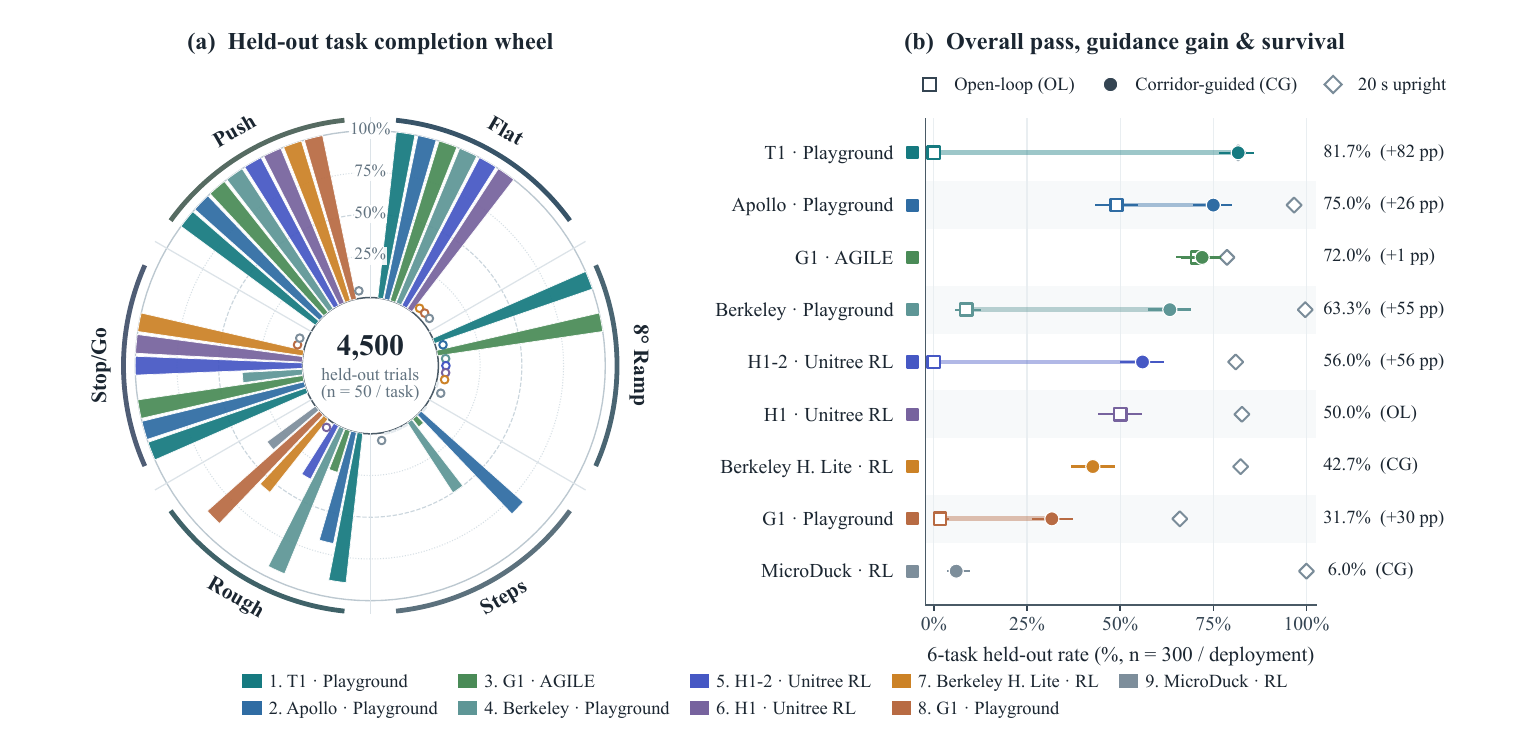}\caption{Task completion and upright survival. (a) Each sector compares the displayed policies on one task. Hollow markers denote zero passes with at least 90\% upright survival. (b) Squares and circles show completion with preset commands and corridor guidance, respectively. Diamonds mark survival to 20 s.}\label{circular_benchmark_wheel}\end{figure}

Our cross-embodiment benchmark evaluates 9 robot–policy pairs (labeled by robot and software stack) from MuJoCo Playground \protect\hyperlink{ref3}{[3]}, AGILE \protect\hyperlink{ref105}{[105]}, Unitree RL Gym and native platform releases (\hyperref[m1_heldout_test50_matrix]{Table 6}). In this cohort, 6 pairs support matched OL and CG runs, 1 appears in OL alone and 2 in CG alone, yielding 15 configurations across 8 bipeds. Running all 6 tasks across 50 held-out initial states per configuration produced 4,500 scored trials summarized in \hyperref[circular_benchmark_wheel]{Figure 9} and \hyperref[m1_heldout_test50_matrix]{Table 6}.

Comparing OL against CG at fixed policy weights exposed the largest shift on T1 Playground, which completed 0/300 trials under OL despite staying upright for 20 s in 196/300. On flat ground, adding CG cut T1's mean peak lateral excursion from $3.024H$ to $0.031H$ and lifted completion from 0/50 to 50/50. Across all 6 tasks, guided T1 reached 245/300 completions (81.7\%), with the remaining 55 failures concentrated on stairs (50) and rough terrain (5).

The same yaw guidance lifted Apollo from 147 to 225 completions and Unitree H1-2 from 0 to 168, while G1 AGILE, which already tracked headings accurately on flat ground, rose slightly from 212 to 216. Under the same guidance rule on G1, AGILE completed 216/300 trials overall and Playground completed 95/300, but on rough terrain Playground led by 45/50 to 13/50.

\Needspace{11\baselineskip}
\begingroup\scriptsize\setlength{\tabcolsep}{0.85mm}\renewcommand{\arraystretch}{1.15}\begin{longtable}{>{\raggedright\arraybackslash}p{28.783mm}>{\centering\arraybackslash}p{8.583mm}>{\raggedleft\arraybackslash}p{8.269mm}>{\raggedleft\arraybackslash}p{8.269mm}>{\raggedleft\arraybackslash}p{8.269mm}>{\raggedleft\arraybackslash}p{9.001mm}>{\raggedleft\arraybackslash}p{8.269mm}>{\raggedleft\arraybackslash}p{8.269mm}>{\raggedleft\arraybackslash}p{19.677mm}>{\centering\arraybackslash}p{17.374mm}>{\raggedleft\arraybackslash}p{10.885mm}>{\raggedleft\arraybackslash}p{7.955mm}}\caption{Six tasks on 8 bipeds. Each cell reports passes out of 50. Overall completion and its Wilson 95\% interval pool 300 trials per row. Upright denotes survival to 20 s. CoT is the mean mechanical cost of transport on flat ground. OL and CG refer to the command source.}\label{m1_heldout_test50_matrix}\\\toprule {\scriptsize\textbf{Deployment}} & {\scriptsize\textbf{Mode}} & {\scriptsize\textbf{Flat}} & {\scriptsize\textbf{Ramp}} & {\scriptsize\textbf{Step}} & {\scriptsize\textbf{Rough}} & {\scriptsize\textbf{Stop}} & {\scriptsize\textbf{Push}} & {\scriptsize\textbf{Overall}} & {\scriptsize\textbf{Wilson 95\%}} & {\scriptsize\textbf{Upright}} & {\scriptsize\textbf{CoT}} \\ \midrule\endfirsthead\toprule {\scriptsize\textbf{Deployment}} & {\scriptsize\textbf{Mode}} & {\scriptsize\textbf{Flat}} & {\scriptsize\textbf{Ramp}} & {\scriptsize\textbf{Step}} & {\scriptsize\textbf{Rough}} & {\scriptsize\textbf{Stop}} & {\scriptsize\textbf{Push}} & {\scriptsize\textbf{Overall}} & {\scriptsize\textbf{Wilson 95\%}} & {\scriptsize\textbf{Upright}} & {\scriptsize\textbf{CoT}} \\ \midrule\endhead\bottomrule\endfoot
\textbf{T1 · Playground} & CG & 50 & 50 & 0 & 45 & 50 & 50 & \textbf{245/300 (81.7\%)} & [76.9, 85.6] & 81.7\% & 0.66 \\
T1 · Playground & OL & 0 & 0 & 0 & 0 & 0 & 0 & 0/300 (0.0\%) & [0.0, 1.3] & 65.3\% & 0.66 \\
Apollo · Playground & CG & 50 & 0 & 41 & 34 & 50 & 50 & 225/300 (75.0\%) & [69.8, 79.6] & 96.7\% & 0.57 \\
Apollo · Playground & OL & 28 & 0 & 16 & 27 & 50 & 26 & 147/300 (49.0\%) & [43.4, 54.6] & 96.0\% & 0.57 \\
G1 · AGILE & CG & 50 & 50 & 3 & 13 & 50 & 50 & 216/300 (72.0\%) & [66.7, 76.8] & 78.7\% & 0.30 \\
G1 · AGILE & OL & 50 & 50 & 0 & 12 & 50 & 50 & 212/300 (70.7\%) & [65.3, 75.5] & 77.7\% & 0.30 \\
Berkeley · Playground & CG & 50 & 0 & 25 & 47 & 18 & 50 & 190/300 (63.3\%) & [57.7, 68.6] & 99.7\% & 1.43 \\
Berkeley · Playground & OL & 0 & 0 & 19 & 7 & 0 & 0 & 26/300 (8.7\%) & [6.0, 12.4] & 86.3\% & 1.44 \\
H1-2 · Unitree RL & CG & 50 & 0 & 0 & 18 & 50 & 50 & 168/300 (56.0\%) & [50.3, 61.5] & 81.0\% & 0.18 \\
H1-2 · Unitree RL & OL & 0 & 0 & 0 & 0 & 0 & 0 & 0/300 (0.0\%) & [0.0, 1.3] & 80.7\% & 0.18 \\
H1 · Unitree RL & OL & 50 & 0 & 0 & 0 & 50 & 50 & 150/300 (50.0\%) & [44.4, 55.6] & 82.7\% & 0.18 \\
BHL · Native RL & CG & 0 & 0 & 0 & 28 & 50 & 50 & 128/300 (42.7\%) & [37.2, 48.3] & 82.3\% & 0.44 \\
G1 · Playground & CG & 0 & 0 & 0 & 45 & 0 & 50 & 95/300 (31.7\%) & [26.7, 37.1] & 66.0\% & 0.51 \\
G1 · Playground & OL & 0 & 1 & 0 & 4 & 0 & 0 & 5/300 (1.7\%) & [0.7, 3.8] & 68.0\% & 0.52 \\
MicroDuck · RL & CG & 0 & 0 & 0 & 18 & 0 & 0 & 18/300 (6.0\%) & [3.8, 9.3] & 100.0\% & 0.61 \\
\end{longtable}\endgroup
A separate survival–completion split appeared on MicroDuck, which stayed upright in all 300 trials yet passed only 18, all on rough terrain where scoring checks travel and lane keeping without the flat speed-error gate. Stairs exposed a sharper limit across \hyperref[m1_heldout_test50_matrix]{Table 6}: 6 of 9 robot–policy pairs scored 0/50 in every mode. Only 3 deployments cleared any stair trials: G1 AGILE under CG (3/50), Berkeley Humanoid (25/50 CG, 19/50 OL) and Apollo (41/50 CG, 16/50 OL). To separate variation in robot morphology from differences among controllers, we next examine 4 control families on the same G1 model.

\Needspace{4\baselineskip}\subsubsection{Four control families on Unitree G1}
Holding the embodiment fixed to Unitree G1, \hyperref[same_body_g1_intersection]{Table 7} compares 13 configurations spanning analytical templates, model-based MPC, reward-driven RL and motion imitation. Because these families span stance holding, velocity tracking and clip imitation, we score each on its native task and probe disturbance response across 4 graded lateral impulses (0, 15, 30 and 50 N·s).

We ran 4 variants of the Baseline Walking Controller (BWC) on G1 at 200 Hz with a physics integration step of 0.001 s, using preview ZMP \protect\hyperlink{ref59}{[59]}, foot guidance \protect\hyperlink{ref104}{[104]}, IS-MPC \protect\hyperlink{ref103}{[103]} and DDP-ZMP \protect\hyperlink{ref69}{[69]}. All 4 variants held a bent-knee stance for 20 s in 3/3 trials with peak tilt of 0.017 rad and sub-0.05 ms solver latency. At the first foot lift (2.0 s), however, their QP turned infeasible under parameters tuned for the wider-soled reference humanoid JVRC1. The sole widths of 0.14 m on JVRC1 and 0.06 m on G1 motivate a separate test of how the support bounds affect feasibility.

Moving to nonlinear optimization, we compared OCS2 centroidal NMPC at 80 Hz against whole-body NMPC at 60 Hz \protect\hyperlink{ref14}{[14]} \protect\hyperlink{ref101}{[101]} across 5 paired flat-walking trials. On flat ground, whole-body NMPC lowered velocity RMSE from 0.162 to 0.146 m/s and peak torque from 351.6 to 165.2 N·m, while mechanical CoT climbed from 1.435 to 1.956. Under a 15 N·s lateral impulse, that peak-torque advantage reversed sharply: centroidal NMPC reached 322 N·m with 3/3 survival, whereas whole-body NMPC spiked to 1,279 N·m with only 1/3 survival. The 2 configurations differ in both model and update rate, so the comparison measures their combined effect on tracking and push recovery. In \hyperref[same_body_g1_intersection]{Table 7}'s other 2 families, deployed G1 policies (AGILE, Playground) reached 0.30–0.51 flat CoT with 2/3–3/3 survival at 50 N·s, while OpenMotion-Locomotion-Ref (Section 4.3.1) hit 92.5\% survival at 0.069 ms. Whole-body trackers (TWIST2 and SuperMimic, detailed in Sections 4.2 and 4.3.2) spanned 0.407–1.280 CoT with 0/3–1/3 survival at 50 N·s.

\begin{table}[tb]\centering\caption{Control configurations on Unitree G1. Outcomes refer to the task in each row. Push entries count survivors out of 3 at 0, 15, 30 and 50 N·s, in order. Timings cover the solver or policy call. A dash denotes an unreported measurement.}\label{same_body_g1_intersection}\scriptsize\setlength{\tabcolsep}{1.35mm}\renewcommand{\arraystretch}{1.16}\begin{tabular}{>{\raggedright\arraybackslash}p{24.273mm}>{\raggedright\arraybackslash}p{27.51mm}>{\raggedright\arraybackslash}p{23.194mm}>{\raggedright\arraybackslash}p{24.273mm}>{\centering\arraybackslash}p{14.025mm}>{\raggedleft\arraybackslash}p{15.643mm}>{\raggedleft\arraybackslash}p{16.182mm}}\toprule {\scriptsize\textbf{Control family}} & {\scriptsize\textbf{Method / controller}} & {\scriptsize\textbf{G1 closed-loop outcome}} & {\scriptsize\textbf{Accuracy / failure mode}} & {\scriptsize\textbf{Push (0–50 N·s)}} & {\scriptsize\textbf{Median latency}} & {\scriptsize\textbf{Power / CoT}} \\ \midrule
Templates \& Feedback & BWC Preview ZMP \protect\hyperlink{ref59}{[59]} & \textcolor{green!55!black}{\ensuremath{\checkmark}} Init + 20 s hold (3/3) & Gait transition ($t = 2.0$ s): QP infeasible & 3, 0, 0, 0 & 0.0465 ms & 0.012 W (hold) \\
Templates \& Feedback & BWC Foot-Guided Control \protect\hyperlink{ref104}{[104]} & \textcolor{green!55!black}{\ensuremath{\checkmark}} Init + 20 s hold (3/3) & Gait transition ($t = 2.0$ s): QP infeasible & 3, 0, 0, 0 & 0.0471 ms & 0.012 W (hold) \\
Model-Based MPC & BWC Intrinsically Stable MPC \protect\hyperlink{ref103}{[103]} & \textcolor{green!55!black}{\ensuremath{\checkmark}} Init + 20 s hold (3/3) & Gait transition ($t = 2.0$ s): QP infeasible & 3, 0, 0, 0 & 0.0462 ms & 0.012 W (hold) \\
Model-Based MPC & BWC DDP-ZMP \protect\hyperlink{ref69}{[69]} & \textcolor{green!55!black}{\ensuremath{\checkmark}} Init + 20 s hold (3/3) & Gait transition ($t = 2.0$ s): QP infeasible & 3, 0, 0, 0 & 0.0460 ms & 0.012 W (hold) \\
Model-Based MPC & OCS2 Centroidal NMPC \protect\hyperlink{ref14}{[14]} & Flat walk and stop test & 0.162 m/s (flat speed RMSE) & 3, 3, 0, 0 & 9.43 ms (80 Hz) & CoT 1.435 \\
Model-Based MPC & OCS2 Whole-Body NMPC \protect\hyperlink{ref101}{[101]} & Flat walk and stop test & 0.146 m/s (flat speed RMSE) & 3, 1, 0, 0 & — (60 Hz) & CoT 1.956 \\
Reward-Driven RL & G1 · AGILE (open-loop) \protect\hyperlink{ref105}{[105]} & \textcolor{green!55!black}{\ensuremath{\checkmark}} 212/300 (70.7\% held-out) & 0.052 m/s (flat speed RMSE) & 3, 3, 3, 2 & 1.545 ms (CPU) & CoT 0.30 (31.7 W) \\
Reward-Driven RL & G1 · AGILE (guided) \protect\hyperlink{ref105}{[105]} & \textcolor{green!55!black}{\ensuremath{\checkmark}} 216/300 (72.0\% held-out) & 0.052 m/s (flat RMSE) & 3, 3, 3, 2 & 1.545 ms (CPU) & CoT 0.30 (31.7 W) \\
Reward-Driven RL & G1 · Playground PPO (guided) \protect\hyperlink{ref3}{[3]} & \textcolor{green!55!black}{\ensuremath{\checkmark}} 95/300 (31.7\% held-out) & 0.145 m/s (overspeed drift) & 3, 3, 3, 3 & 0.209 ms (CPU) & CoT 0.51 (78.7 W) \\
Reward-Driven RL & OpenMotion-Locomotion-Ref \protect\hyperlink{ref18}{[18]} & \textcolor{green!55!black}{\ensuremath{\checkmark}} 92.5\% (37/40 flat+mixed) & 0.208 m/s (planar speed RMSE) & — & 0.069 ms (CPU) & — \\
Imitation \& World & TWIST2 (29-DoF zero-shot) \protect\hyperlink{ref55}{[55]} & \textcolor{green!55!black}{\ensuremath{\checkmark}} 25/30 (83.3\%, 10 clips) & 0.138 rad (joint RMSE) & 3, 3, 2, 0 & 0.129 ms (CPU) & CoT 1.280 \\
Imitation \& World & SuperMimic ($H = 8$) \protect\hyperlink{ref11}{[11]} & \textcolor{green!55!black}{\ensuremath{\checkmark}} 15/15 (flat ref) & 0.151 rad (joint RMSE) & 3, 2, 2, 1 & 1.247 ms (CPU) & CoT 0.654 \\
Imitation \& World & OpenMotion-SuperMimic-Ref & \textcolor{green!55!black}{\ensuremath{\checkmark}} 15/15 (flat ref) & 0.036 rad (joint RMSE) & 3, 3, 2, 1 & 0.660 ms (CPU) & CoT 0.407 \\
\bottomrule\end{tabular}\end{table}
\Needspace{5\baselineskip}\subsection{Computation, mechanical work and disturbance response}
\begin{figure}[!htbp]\centering\includegraphics[width=\linewidth,height=0.48\textheight,keepaspectratio]{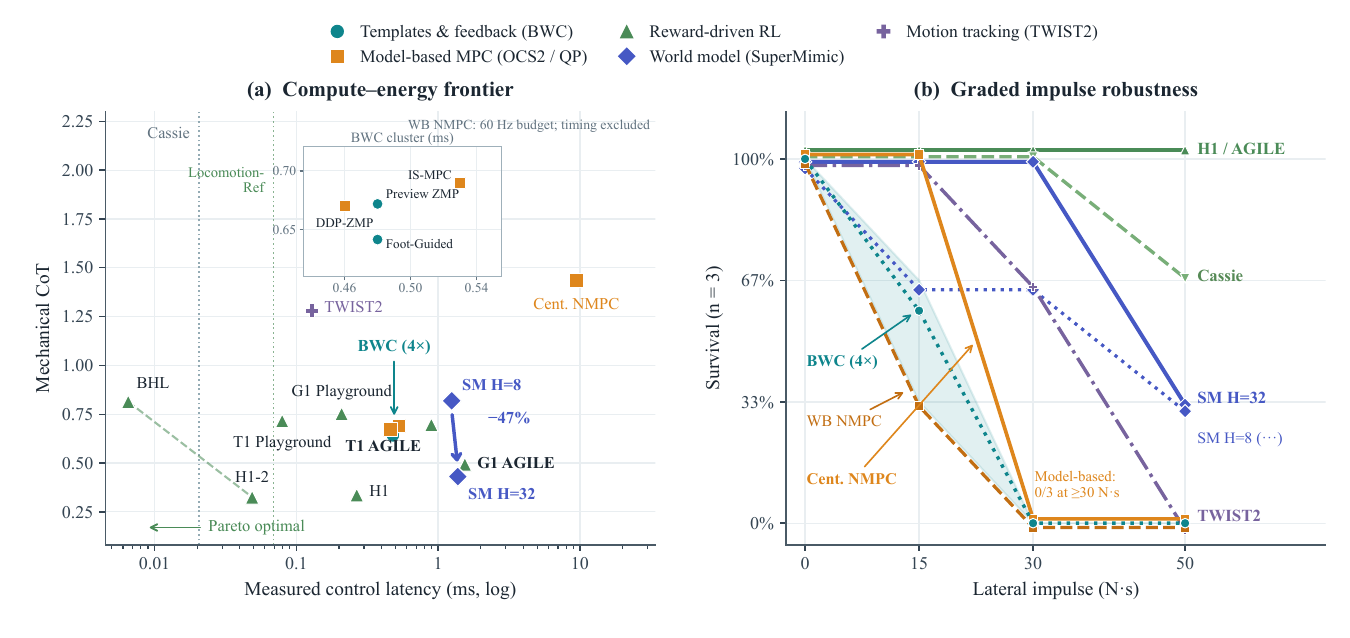}\caption{Computation, mechanical cost and disturbance response. (a) Each point pairs a measured controller time with mechanical CoT. Vertical lines mark timing measurements without a paired CoT. (b) Survival under lateral impulses, with 3 trials per level.}\label{multigen_tradeoffs}\end{figure}

To compare computation time, mechanical cost and push recovery across \hyperref[same_body_g1_intersection]{Table 7}'s families, \hyperref[multigen_tradeoffs]{Figure 10} adds 2 reference platforms with distinct execution profiles. Agility Cassie runs a closed chain with leaf springs in its native 2 kHz simulator, while JVRC1 provides full walking cycles measuring 0.46–0.53 ms latency and 0.641–0.690 flat CoT across all 4 BWC variants. In its native loop, Cassie completed 20/20 flat trials at 0.050 m/s velocity RMSE and survived 3/3, 3/3, 3/3 and 2/3 trials across the 4 impulse levels. On G1, neural policies ran in 0.069–1.545 ms per call compared with 9.43 ms for 80 Hz centroidal NMPC.

On the motion-imitation branch of \hyperref[multigen_tradeoffs]{Figure 10}, we tested the pretrained TWIST2 tracker \protect\hyperlink{ref55}{[55]} on G1 across 10 human clips at 3 phase offsets (8 s each) plus 12 graded push trials. In this setup, replay reproduced all 42 episodes with zero measured discrepancy, and the tracker completed 25/30 clips (83.3\%, Wilson 95\% interval 66.4–92.7\%) with a mean joint RMSE of 0.138 rad, a CoT of 1.280 and a CPU time of 0.129 ms per call. Under lateral impulses, TWIST2 survived 2/3 trials at 30 N·s and 0/3 at 50 N·s. Interpreting fixed impulses across robots requires body mass, as 15 N·s imparts 1.33 m/s to 11.3 kg Berkeley Humanoid Lite (BHL) versus 0.45 m/s to 33.34 kg G1.

Across Tables 6 and 7, pretrained checkpoints confound training budget, terrain exposure, sensing and prediction horizon, making it hard to tell which training lever drove a given accuracy or energy trade-off. Section 4.3 therefore trains fresh controllers from scratch on Unitree G1 to isolate those levers directly for both velocity control and whole-body motion tracking.

\Needspace{7\baselineskip}\subsection{Training velocity policies and motion trackers}
\Needspace{4\baselineskip}\subsubsection{Training budget, terrain and sensing}
\begin{figure}[!htbp]\centering\includegraphics[width=\linewidth,height=0.45\textheight,keepaspectratio]{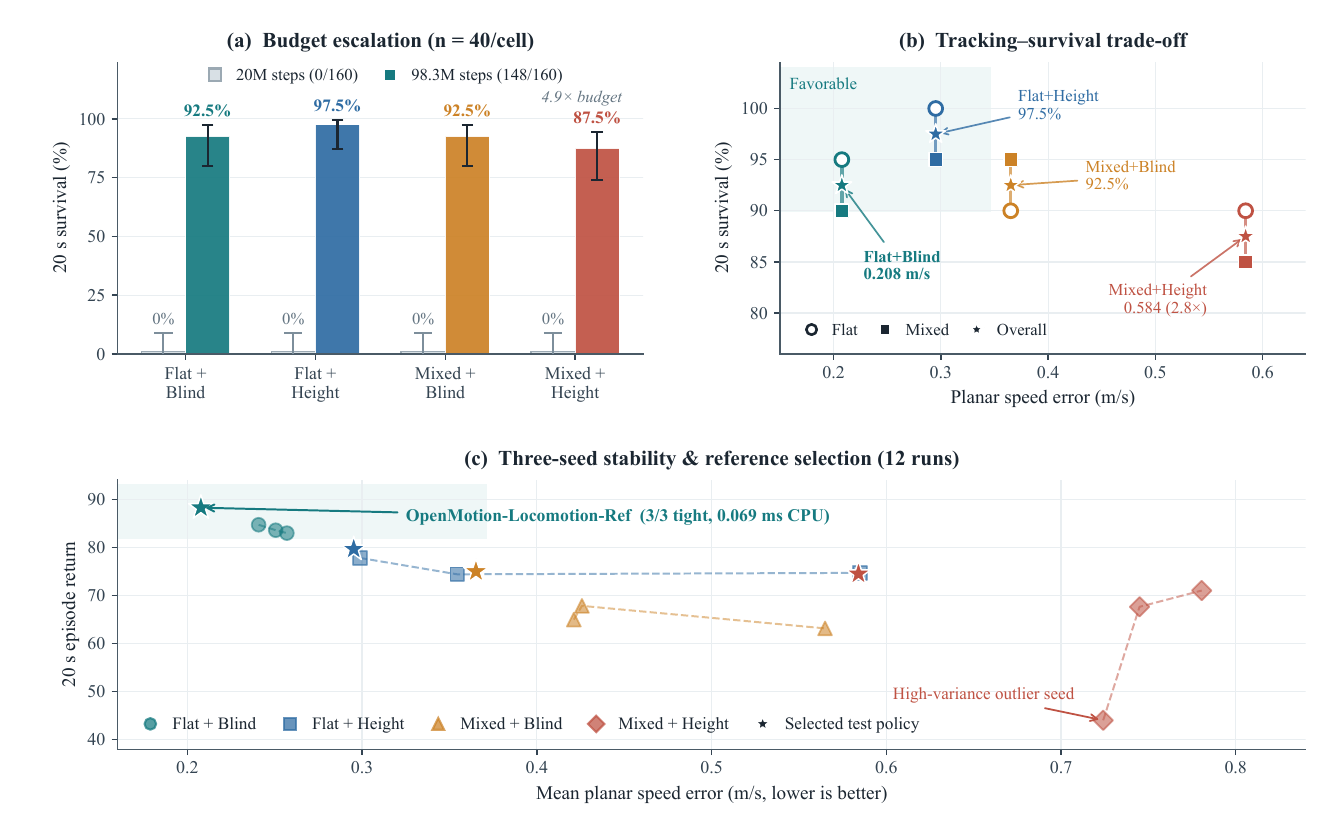}\caption{Velocity control on G1. (a) Survival across training budgets. (b) Speed error and survival for the selected policies. (c) Variation across training seeds at the larger budget. Survival is measured over 20 s, independently of the task criteria in \hyperref[m1_heldout_test50_matrix]{Table 6}.}\label{rl_recipe_study}\end{figure}

To isolate training factors for velocity control, we trained PPO policies for G1 from scratch in mjlab \protect\hyperlink{ref18}{[18]}. Our $2\times2\times2$ factorial design crossed training budget (20M or 98.3M transitions), terrain (flat or mixed) and sensing (proprioception alone or with terrain height maps) across 3 seeds per cell, totaling 24 runs (\hyperref[rl_recipe_study]{Figure 11}). We selected one policy per cell on validation seeds 4101–4105 and tested it on seeds 51001–51020 across both flat and mixed terrains, yielding 40 test episodes per cell and 160 per budget.

Training budget dominated survival: at 20M transitions no selected policy lasted 20 s across all 160 test trials, whereas 98.3M transitions raised survival to 148/160. At 98.3M transitions, flat proprioceptive training delivered the lowest planar speed error (0.208 m/s) with 37/40 survival, while adding terrain height maps lifted survival to 39/40 at a higher error of 0.295 m/s. For policies trained on mixed terrain at the same budget, adding height maps changed survival from 37/40 to 35/40 and increased speed error from 0.365 to 0.584 m/s. Because the flat proprioceptive setup paired the lowest speed error with 90\% validation survival across all 3 seeds, we designate it \textbf{OpenMotion-Locomotion-Ref} as a reproducible flat-trained baseline (Tables 7 and 8).

\Needspace{4\baselineskip}\subsubsection{Policy and dynamics horizons in motion tracking}
\begin{figure}[!htbp]\centering\includegraphics[width=\linewidth,height=0.42\textheight,keepaspectratio]{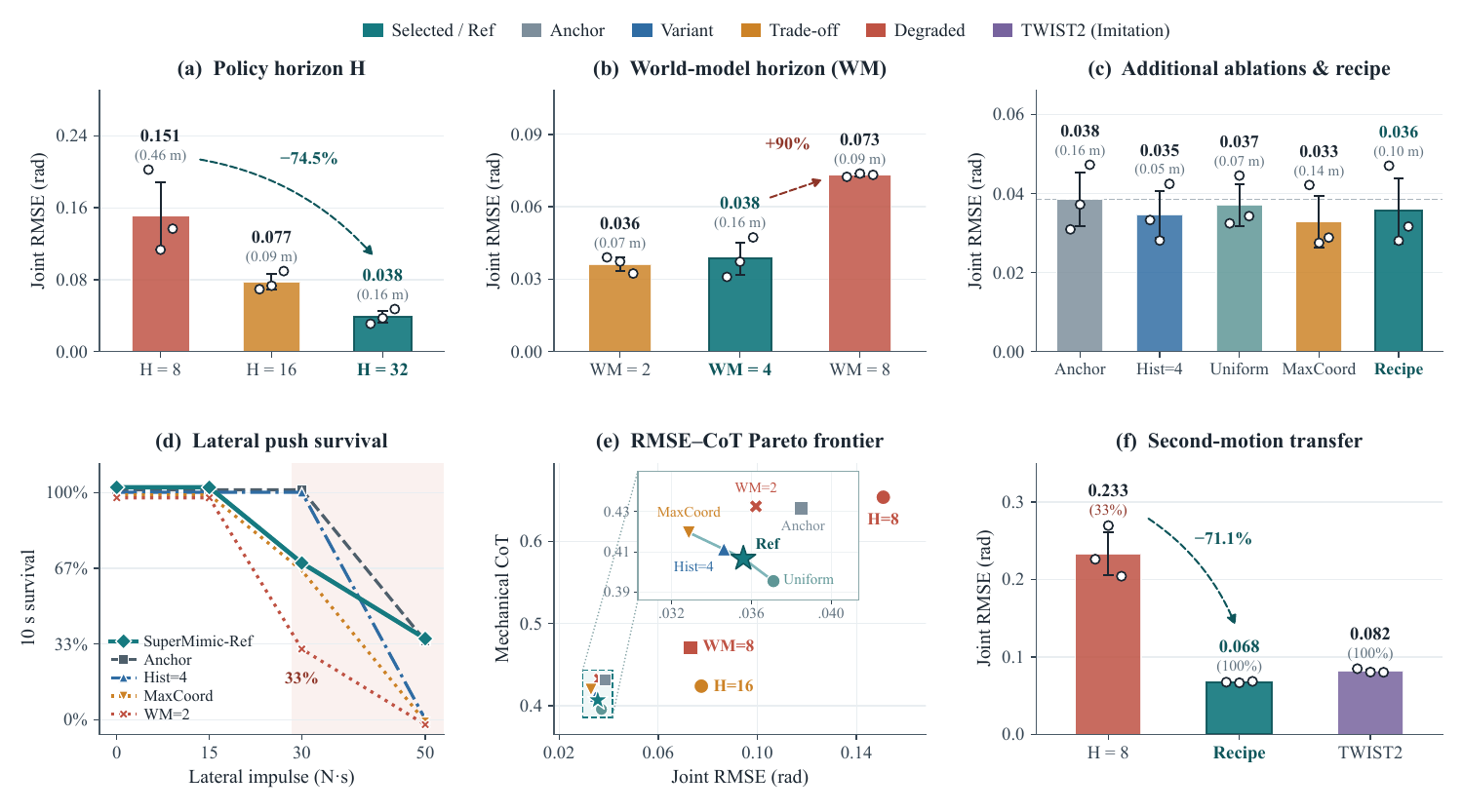}\caption{SuperMimic \protect\hyperlink{ref11}{[11]} on G1. (a–c) Joint error and root drift in parentheses for changes in policy horizon, model horizon and other training choices. (d–e) Push survival and mechanical cost. (f) Results for a second walk after training on that clip, alongside a pretrained tracker.}\label{supermimic_5axis_study}\end{figure}

For whole-body tracking, SuperMimic \protect\hyperlink{ref11}{[11]} uses a learned dynamics model to predict how a sequence of actions will follow a reference motion. Here the policy horizon $H$ counts discrete imagined control steps (distinct from trunk height in Section 3.3), while the dynamics horizon $H_{\mathrm{wm}}$ sets how many steps ahead the world model is supervised. To disentangle both horizons alongside observation history, clip sampling and state representation, we trained 8 configurations across 3 seeds each using 2.56M transitions on one G1 walking clip (\hyperref[supermimic_5axis_study]{Figure 12}).

Extending the policy horizon $H$ from 8 to 16 and 32 steps cut mean joint RMSE from 0.151 to 0.077 and 0.038 rad, a 74.5\% reduction from unrounded values. At $H = 32$, dynamics horizons of 2, 4 and 8 steps gave 0.036, 0.038 and 0.073 rad errors, with 4-step supervision matching 2-step accuracy closely while lifting 30 N·s survival from 1/3 to 3/3. Starting from the 1-step return-weighted anchor ($H = 32, H_{\mathrm{wm}} = 4$), adding a 4-step observation history cut mean root drift from 0.164 to 0.055 m, while uniform clip sampling achieved the lowest CoT (0.395). Cartesian state coordinates reached the lowest nominal joint RMSE (0.033 rad) yet suffered a 2.13-fold error rise under a 30\% payload increase, favoring generalized coordinates for robustness.

Combining $H = 32$, $H_{\mathrm{wm}} = 4$, 4-step history, uniform sampling and generalized coordinates defines \textbf{OpenMotion-SuperMimic-Ref}, passing 15/15 trials (3 fresh runs, 5 resets each) at 0.036 rad mean RMSE, 0.104 m mean drift and 27.0 W. Policies retrained with these exact settings on a second 13 s walking clip passed 15/15 trials at 0.068 rad, compared with 5/15 at 0.233 rad for the 8-step baseline. \hyperref[reference_configurations]{Table 8} summarizes all verified reference configurations from Sections 4.1 to 4.3, along with auxiliary domain-shift and stop-and-restart checks on released controllers, before we test broader reuse.

\begin{table}[tb]\centering\caption{Reference settings for locomotion and tracking. Each row identifies the controller, its operating conditions and the result that motivates its use.}\label{reference_configurations}\small\setlength{\tabcolsep}{2.0mm}\renewcommand{\arraystretch}{1.12}\begin{tabular}{>{\raggedright\arraybackslash}p{26.208mm}>{\raggedright\arraybackslash}p{20.736mm}>{\raggedright\arraybackslash}p{34.272mm}>{\raggedright\arraybackslash}p{31.68mm}>{\raggedright\arraybackslash}p{31.104mm}}\toprule {\footnotesize\textbf{Reference / Recipe}} & {\footnotesize\textbf{Paradigm / target}} & {\footnotesize\textbf{Verified Core Settings}} & {\footnotesize\textbf{Observed outcome}} & {\footnotesize\textbf{Operating limits}} \\ \midrule
OpenMotion-Locomotion-Ref & Reward-driven RL · G1 & Flat + blind PPO, 98.3M steps (4,096 envs \ensuremath{\times} 1,000 iters), 3 seeds & 92.5\% test survival (0.208 m/s error, 88.3 return, 0.069 ms CPU) & Prefer Flat + Height (97.5\%) if survival outweighs speed; blind stairs fail \\
Corridor Yaw Regulator & Reward-driven RL · Multi-body & Outer-loop yaw PD ($k_{\mathrm{yaw}} = 1.4$, $k_{\mathrm{lat}} = 0.65$, $|\omega_z| \le 0.6$ rad/s) & Completion gain (pp) on T1 +81.7, H1-2 +56.0, Berkeley +54.7, G1 PG +30.0, Apollo +26.0 & Minimal gain (+1.3 pp) on already straight policies (G1 AGILE); does not resolve blind steps \\
G1 AGILE History-5 & Reward-driven RL · G1 (29 DoF) & 50 Hz 5-step proprioceptive history + policy-predicted adaptive PD gains & 72.0\% held-out 6-task (70.7\% OL), 0.30 flat CoT (0.52 all-task median), 40/40 domain-shift pass & Higher CPU inference (1.545 ms); blind step traversal 3/50 \\
OCS2 Centroidal NMPC & Nonlinear MPC · G1 & 80 Hz SQP (9.43 ms median), 5 Hz command filter, 0 m/s startup & 3/3 at 15 N·s push (beats 60 Hz whole-body 1/3), 1/1 stop/go, 1.435 CoT & 0/3 at \ensuremath{\geq}30 N·s; real-time SQP degrades under heavy CPU contention \\
TWIST2 Released Tracker & Motion imitation · G1 (29 DoF) & 100 Hz policy / 50 Hz reference, 10-step history (1,432 dims), 1 ms step & 83.3\% (25/30) multi-clip, 24/24 domain shift, 0.129 ms CPU & Higher CoT (1.280) and 0/3 survival at 50 N·s lateral push \\
OpenMotion-SuperMimic-Ref & World model · G1 (29 DoF) & Policy horizon $H = 32$, dynamics horizon $H_{\mathrm{wm}} = 4$, 4-step history, uniform sampling, generalized coordinates (2.56M steps) & First walk 15/15 (0.036 rad, 27.0 W). Second walk after retraining 15/15 (0.068 rad). & Single-clip training; 30/50 N·s push seed spread (2/3, 1/3); 0.66 ms CPU \\
\bottomrule\end{tabular}\end{table}
\Needspace{7\baselineskip}\subsection{Reusing training settings and robot descriptions}
\Needspace{4\baselineskip}\subsubsection{New motion clips and quadruped models}
\begin{figure}[tb]\centering\includegraphics[width=\linewidth,height=0.34\textheight,keepaspectratio]{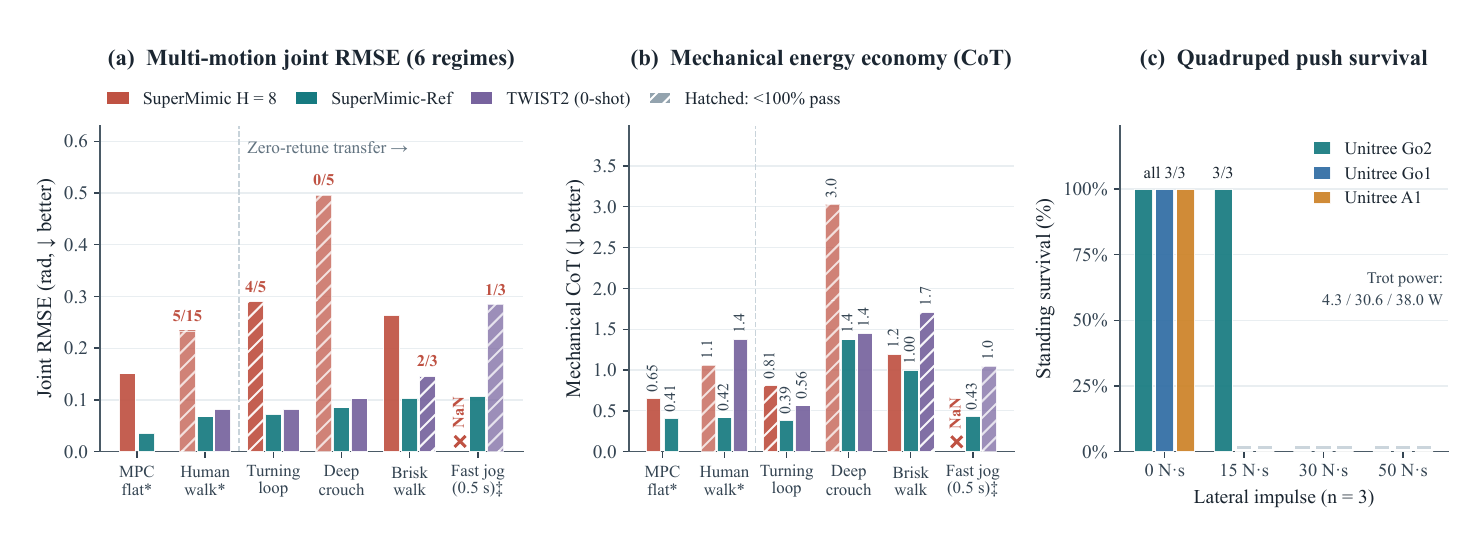}\caption{Two forms of reuse. (a–b) The training settings are fixed across clips and the policies are trained per motion. TWIST2 uses pretrained weights. (c) The quadruped tests share tasks and specify each model’s leg order and actuation separately.}\label{multimotion_quadruped}\end{figure}

To test whether \textbf{OpenMotion-SuperMimic-Ref} transfers beyond walking, we kept its hyperparameters fixed and trained separate policies on 4 additional clips, expanding the suite to 6 motions (\hyperref[multimotion_quadruped]{Figure 13}). The reference configuration completed 5/5 trials on each additional clip, with joint RMSE of 0.0725 rad for turning, 0.0848 rad for crouching, 0.1037 rad for brisk walking and 0.1071 rad for jogging. The 8-step baseline produced trained policies on turning, crouching and brisk walking yet diverged on jogging, even when jogging began from grounded stance at 0.5 s to avoid a mid-flight start. On that same jogging clip, pretrained TWIST2 \protect\hyperlink{ref55}{[55]} passed 1/3 trials without clip-specific training.

Alongside reusing training configurations across motions, we tested reusing identical standing and trotting tasks across 3 Unitree quadrupeds running their native platform controllers. Go2 lists legs from the front left and receives direct torques, whereas Go1 and A1 start from the front right and accept joint position offsets. Under one shared task specification, Go2, Go1 and A1 survived 3/3, 0/3 and 0/3 standing pushes at 15 N·s, while 10 s of trotting drew 4.29, 30.61 and 37.95 W of mean positive power. Sharing one task contract across heterogeneous quadruped stacks thus exposes wide deployment gaps without altering task code.

\Needspace{4\baselineskip}\subsubsection{Qualitative physics rollouts}
\begin{figure}[tb]\centering\includegraphics[width=\linewidth,height=0.465\textheight,keepaspectratio]{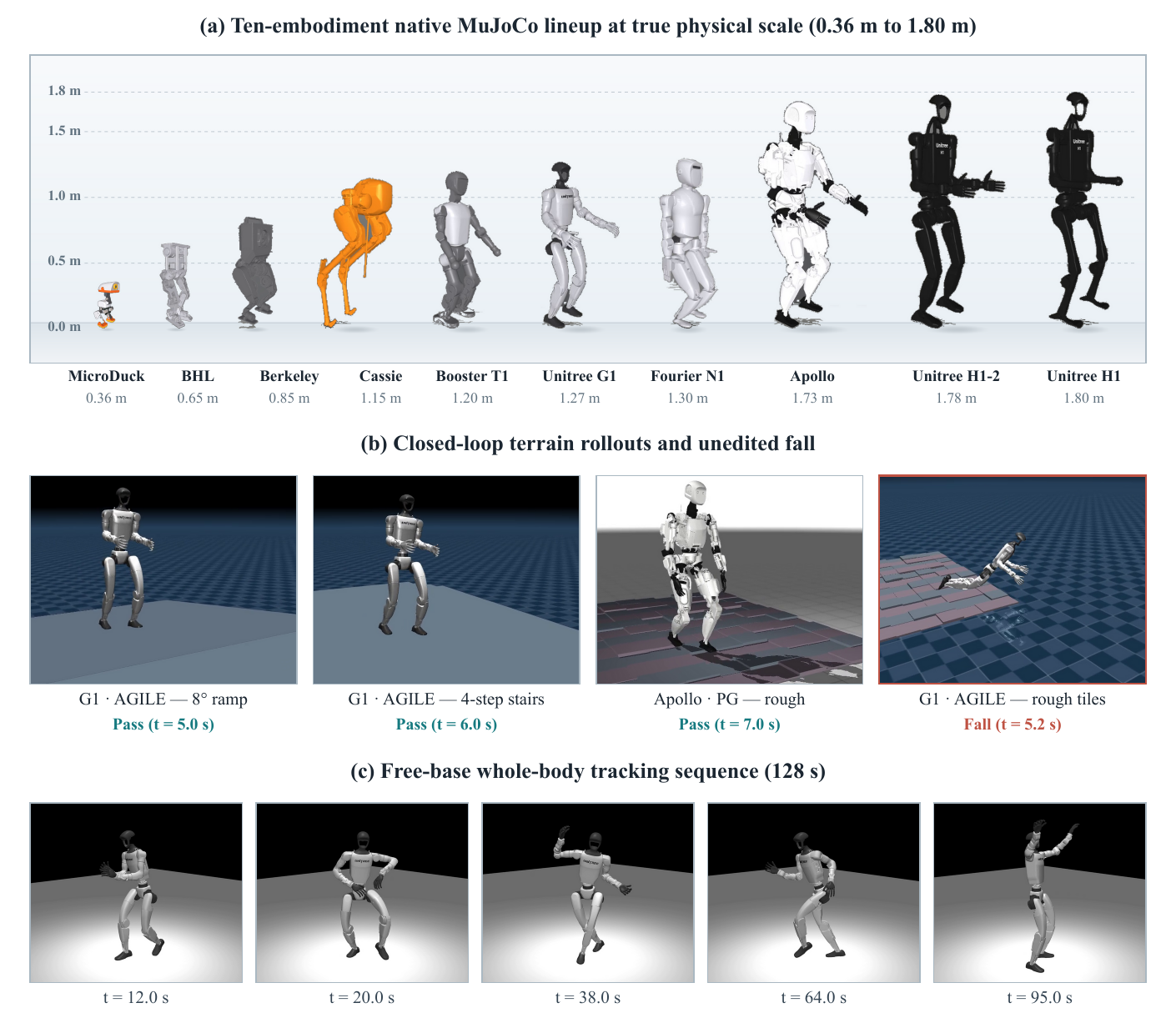}\caption{MuJoCo frames. (a) Robot stature from 0.36 to 1.80 m. (b) Ramp, stairs and rough terrain, including a fall outlined in coral. (c) Five poses sampled between 12 and 95 s of a continuous 128 s rollout.}\label{mujoco_rollout_filmstrip}\end{figure}

Across these reused deployments, replayable bundles also enable visual diagnosis in \hyperref[mujoco_rollout_filmstrip]{Figure 14}, pairing a 0.36 to 1.80 m stature lineup (with cataloged Fourier N1 for scale) against terrain and tracking rollouts. In panel (b), the coral-outlined G1 AGILE stair fall at 5.2 s links a scalar terrain failure directly to the approach step and loss of support. Panel (c) complements this failure diagnosis by showing sustained free-base whole-body tracking across a continuous 128 s rollout on Unitree G1.

\Needspace{7\baselineskip}\subsection{Choosing a controller for a task}
\Needspace{4\baselineskip}\subsubsection{Energy, speed and computation}
Synthesizing all closed-loop trials, Figures 15 and 16 map the joint trade-offs among mechanical cost, speed, computation time, tracking accuracy and lateral drift. Because each cohort retains its observed task and speed mix, we summarize medians, interquartile ranges (IQR), the cost–latency Pareto frontier $\mathcal P$ and an allometric fit of body mass $m$ against generalized velocity dimension $n_v$:

\[\mathrm{CoT} = \frac{P}{m g v}, \qquad \mathrm{IQR} = \bigl[Q_{25},\, Q_{75}\bigr], \qquad \mathcal{P} = \mathrm{Pareto}_{\min}\!\bigl\{(\tilde{\tau}_k,\, \widetilde{\mathrm{CoT}}_k)\bigr\}, \qquad m = \alpha\, n_v^{\beta}.\]
\begin{figure}[tb]\centering\includegraphics[width=\linewidth,height=0.44\textheight,keepaspectratio]{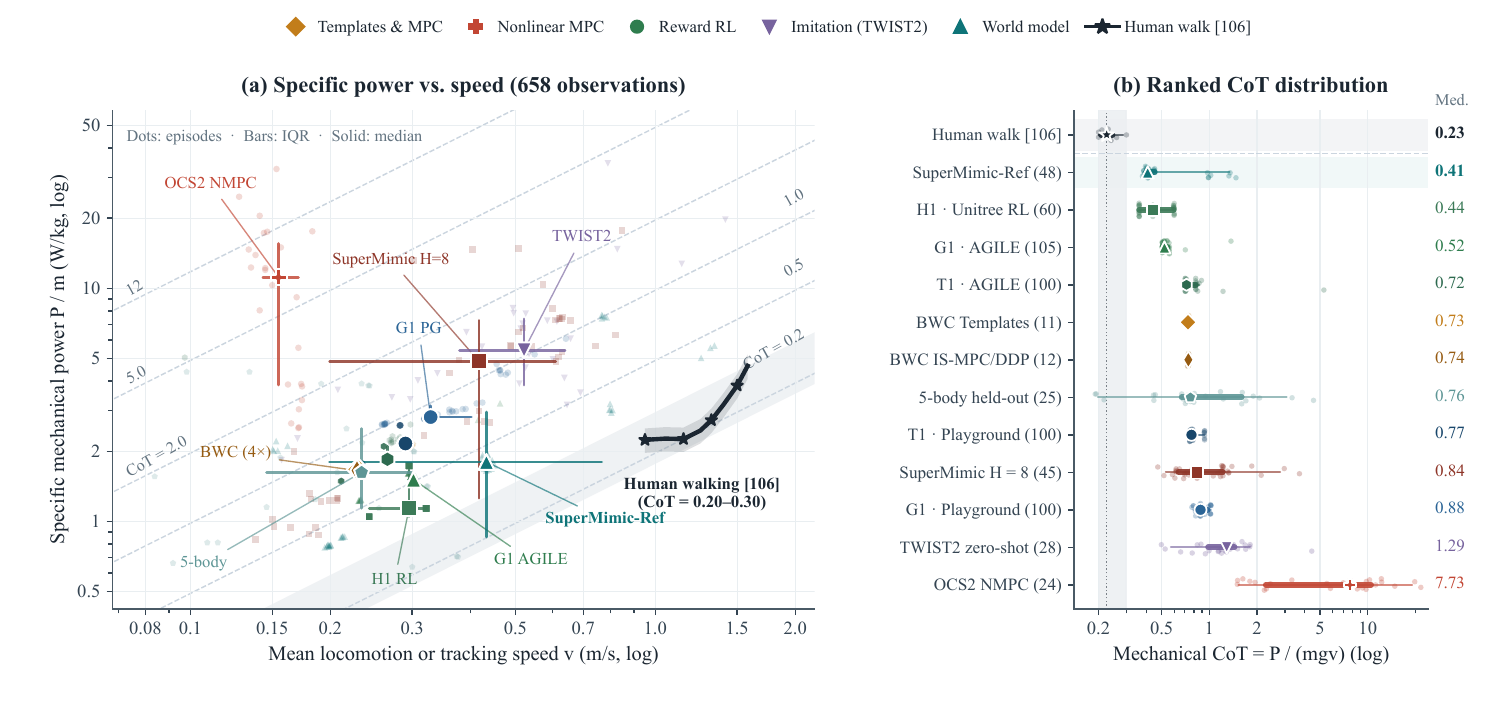}\caption{Mechanical work and speed across 658 observations. Points represent episodes, with medians and interquartile ranges by cohort. Dashed lines indicate equal CoT. The human walking band \protect\hyperlink{ref106}{[106]} provides context. Two TWIST2 falls above 92 W/kg lie outside panel (a).}\label{ashby_energy_speed}\end{figure}
Across 658 episode observations in \hyperref[ashby_energy_speed]{Figure 15}, mechanical CoT separates by controller family and task difficulty. G1 AGILE records a cross-task median CoT of 0.52 versus its flat-ground mean of 0.30 in \hyperref[m1_heldout_test50_matrix]{Table 6}, reflecting differences in both task mix and summary statistic. On JVRC1, sustained walking yields nearly identical median CoT for template (0.73) and predictive (0.74) BWC controllers, whereas on G1, OCS2 reaches 7.73 during push recovery where large torques accompany minimal travel. Pooled across tracking clips, \textbf{OpenMotion-SuperMimic-Ref} halves the median CoT to 0.41 compared with 0.84 for the 8-step baseline (versus 0.407 and 0.654 on the first walk in \hyperref[same_body_g1_intersection]{Table 7}).

\begin{figure}[!tbp]\centering\includegraphics[width=\linewidth,height=0.73\textheight,keepaspectratio]{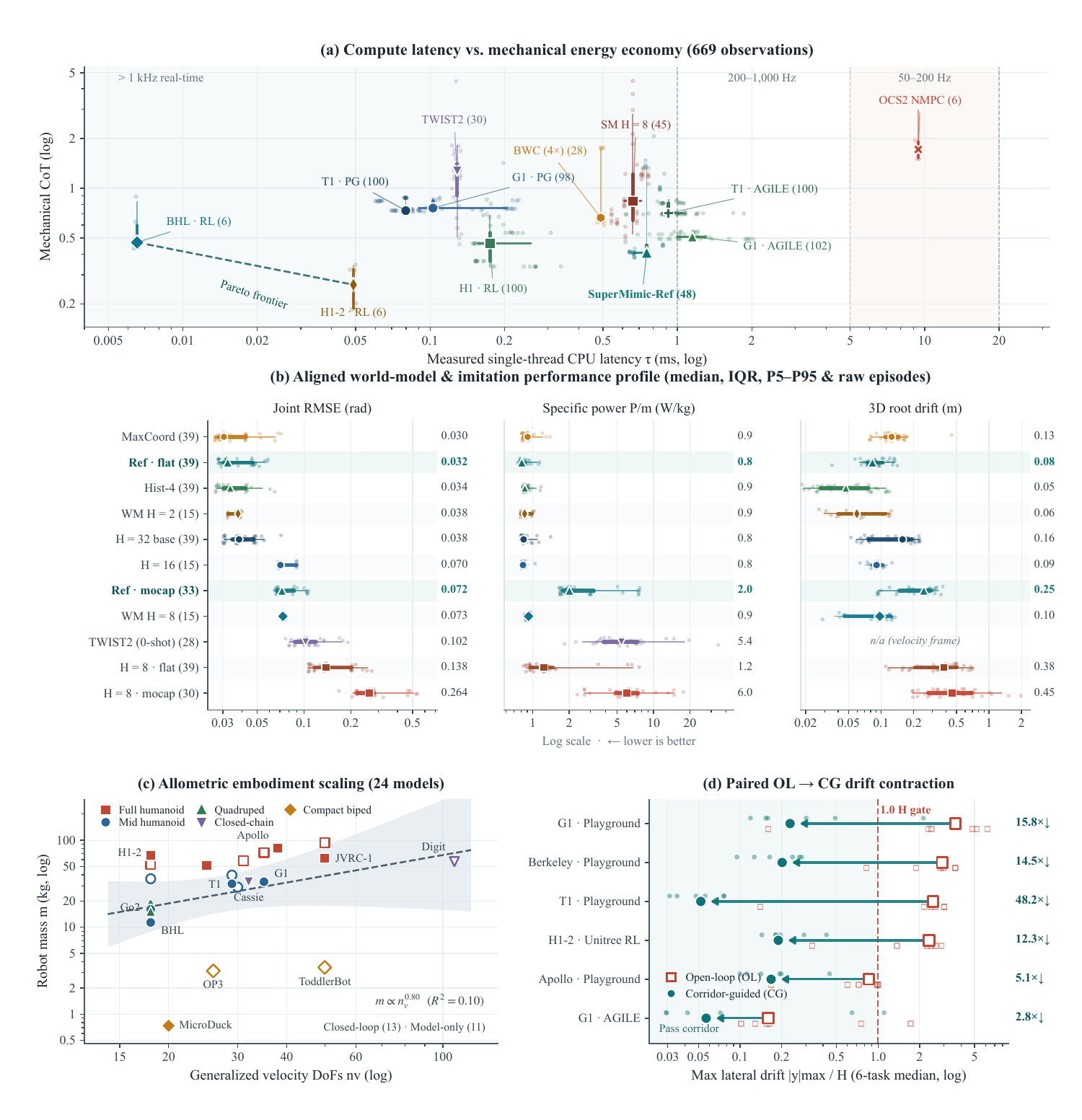}\caption{Controller and platform comparisons. (a) Measured time versus mechanical CoT for 669 observations. (b) Joint error, specific power and root drift for 11 tracking configurations. (c) Mass and generalized velocity dimension in 24 models. (d) Lateral excursion with and without heading feedback in 6 paired deployments.}\label{openmotion_design_atlas}\end{figure}
Across 669 observations in \hyperref[openmotion_design_atlas]{Figure 16}(a), controller call latency spans over 3 orders of magnitude, from 0.0065 ms for BHL to a 9.43 ms median solve time for 80 Hz centroidal NMPC. Because 16.7 ms is the nominal cycle budget of 60 Hz whole-body NMPC without a measured solve time, \hyperref[openmotion_design_atlas]{Figure 16}(a) omits it from measured call timings. The plotted timing bands mark upper-bound update rates permitted by controller calls alone, before state estimation, communication and actuator overhead.

Across 11 tracking configurations in \hyperref[openmotion_design_atlas]{Figure 16}(b), the nominal walk exposes a trade-off between local joint error and global root drift. \textbf{OpenMotion-SuperMimic-Ref} (4-step history with uniform sampling across fresh seeds) achieves 0.032 rad median joint RMSE and 0.08 m drift, whereas the single-factor 4-step history ablation under return-weighted sampling records 0.034 rad and 0.05 m. Choosing strictly by joint accuracy therefore selects a different policy from choosing by global trajectory fidelity.

Across the 24 models in \hyperref[openmotion_design_atlas]{Figure 16}(c), including 22 catalog models plus BHL and JVRC1, the generalized velocity dimension $n_v$ explains little of the variation in log mass ($R^2=0.10$). We therefore report computation time and impulse response separately for each tested configuration. Completing \hyperref[openmotion_design_atlas]{Figure 16}, panel (d) explains \hyperref[m1_heldout_test50_matrix]{Table 6}'s guidance gains across all 6 tasks: CG cut T1's cross-task median excursion from $2.51H$ to $0.05H$ and G1 AGILE's from $0.16H$ to $0.06H$. Only T1 moved from above to below the $1.0H$ corridor threshold at the median, consistent with its larger gain in completion rate.

\Needspace{4\baselineskip}\subsubsection{Practitioner decision guide}
\hyperref[practitioner_decision_matrix]{Table 9} translates these cross-paradigm patterns into a diagnostic matrix linking each observed symptom to the next controlled comparison. The matrix organizes troubleshooting into 3 branches: isolating outer steering from balance on matched seeds, separating solver latency or support-geometry limits in optimization controllers, and tuning training budget or prediction horizon in learned policies.

\begin{table}[tb]\centering\caption{Choosing a comparison from the observed behavior of a controller. Each row points to a corresponding simulation result.}\label{practitioner_decision_matrix}\scriptsize\setlength{\tabcolsep}{1.0mm}\renewcommand{\arraystretch}{1.18}\begin{tabular}{>{\raggedright\arraybackslash}p{31.837mm}>{\raggedright\arraybackslash}p{42.024mm}>{\raggedright\arraybackslash}p{43.935mm}>{\raggedright\arraybackslash}p{38.204mm}}\toprule {\scriptsize\textbf{Observed issue}} & {\scriptsize\textbf{Comparison}} & {\scriptsize\textbf{Signal to inspect}} & {\scriptsize\textbf{Evidence}} \\ \midrule
Upright, off course & OL vs. CG at fixed weights & Peak lateral excursion and pass count & T1 flat, \hyperref[m1_heldout_test50_matrix]{Table 6} \\
Fast but inaccurate & G1 policies on flat ground & Speed RMSE and progress & Tables 6 and 7 \\
Difficulty on stairs & Flat and stairs with guidance & Task completion by terrain & Apollo and T1, \hyperref[m1_heldout_test50_matrix]{Table 6} \\
Loss of balance & Matched lateral impulses & Survivors and peak torque & G1 NMPC, \hyperref[same_body_g1_intersection]{Table 7} \\
Limited training budget & Terrain and sensing at fixed budget & Survival and planar error & PPO, \hyperref[rl_recipe_study]{Figure 11} \\
Tracking error & Policy and model horizons & Joint RMSE and root drift & \hyperref[supermimic_5axis_study]{Figure 12} \\
A new motion & Reuse settings and retrain & Completion per clip & \hyperref[multimotion_quadruped]{Figure 13} \\
Runtime limits & Measure controller calls & Time per call and CoT & \hyperref[openmotion_design_atlas]{Figure 16} \\
\bottomrule\end{tabular}\end{table}
Practitioners can apply this same workflow to any new controller by logging native behavior, varying one declared loop component at a time and re-scoring on matched initial states.

\FloatBarrier
\Needspace{7\baselineskip}\section{Discussion and conclusions}
\Needspace{5\baselineskip}\subsection{What a deployment comparison measures}
The 4,500 trials in \hyperref[m1_heldout_test50_matrix]{Table 6} compare complete deployments, each consisting of a robot, a policy and a rule for generating commands. Changing only the command rule allowed the same T1 policy to stay within the corridor on level ground, while its difficulty on stairs persisted. On G1, the ranking of two walking policies reversed on rough terrain, and the predictive controller with lower peak torque during level walking produced the higher peak under a lateral push. Both comparisons favor measuring performance under the terrain and disturbances expected in the intended application.

\Needspace{5\baselineskip}\subsection{Scope and open problems}
The common benchmark covers 8 simulated bipeds with learned walking policies, drawn from a catalog of 34 robot platforms. Bringing analytical and predictive walkers onto the same terrain suite under matched sensing and tuning budgets \protect\hyperlink{ref7}{[7]} is an immediate next step. For motion tracking, we reused training settings across clips and learned separate weights for each motion, leaving the evaluation of a single policy on multiple motions \protect\hyperlink{ref11}{[11]} \protect\hyperlink{ref23}{[23]} \protect\hyperlink{ref26}{[26]} and unseen robot morphologies \protect\hyperlink{ref27}{[27]} \protect\hyperlink{ref81}{[81]} for future work. On hardware, recording sensing delays, actuator response and contact timing alongside the simulated trajectory could help locate the first divergence between predicted and measured motion.

\Needspace{5\baselineskip}\subsection{Conclusion}
OpenMotion lets researchers describe a controller once, check its requirements against a robot model and compare its behavior with that of other controllers on a shared task. The same framework supports training studies that identify which settings can be reused, as demonstrated by the G1 tracking configuration across 6 motions. Researchers can extend these comparisons by contributing a robot description, a controller adapter or a task with explicit success criteria.

\textbf{Code and data availability.} We provide the core library, catalogs, examples, training configurations and the materials for \hyperref[m1_heldout_test50_matrix]{Table 6} in the public OpenMotion repository (revision \href{https://github.com/Philip-Niu/OpenMotion/tree/853d2d307b67aa27ba9dd75b546838d315933781}{853d2d3}). The included script recomputes completion rates and Wilson intervals from 90 task summaries covering 4,500 trials. Rerunning the simulations requires separate access to robot models, policy weights and the corresponding simulation environments.

\textbf{Acknowledgment.} We used generative AI to assist with manuscript editing and conceptual illustrations.

\FloatBarrier
\FloatBarrier\appendix
\Needspace{5\baselineskip}\section{Robot platforms in OpenMotion-Zoo}
\hyperref[catalog_34_robots_table]{Table 10} catalogs all 34 legged platforms in OpenMotion-Zoo, covering 22 compiled MuJoCo models (19 actuated and 3 passive with $n_u = 0$, mass 0.74 to 94.00 kg, $n_v = 18$ to 107) and 12 historical references. In \hyperref[openmotion_design_atlas]{Figure 16}(c), these 22 compiled Zoo models join the 2 additional Section 4 evaluation bodies outside the compiled Zoo set (BHL and JVRC1) to form the 24-model scaling cohort.

\Needspace{12\baselineskip}
\begingroup\scriptsize\setlength{\tabcolsep}{0.9mm}\renewcommand{\arraystretch}{1.13}\begin{longtable}{>{\raggedleft\arraybackslash}p{5.555mm}>{\raggedright\arraybackslash}p{27.171mm}>{\raggedright\arraybackslash}p{25.36mm}>{\centering\arraybackslash}p{12.68mm}>{\centering\arraybackslash}p{7.97mm}>{\raggedleft\arraybackslash}p{11.11mm}>{\centering\arraybackslash}p{17.873mm}>{\raggedleft\arraybackslash}p{9.661mm}>{\centering\arraybackslash}p{13.525mm}>{\centering\arraybackslash}p{15.095mm}}\caption{Complete 34-embodiment OpenMotion-Zoo specification table (22 executable MuJoCo simulation models and 12 historical or literature reference platforms), reporting mass, generalized coordinates ($n_q / n_v / n_u$: positions, velocities and actuated joints), timestep and license.}\label{catalog_34_robots_table}\\\toprule {\scriptsize\textbf{\#}} & {\scriptsize\textbf{Embodiment}} & {\scriptsize\textbf{Vendor / lab}} & {\scriptsize\textbf{Kind}} & {\scriptsize\textbf{Year}} & {\scriptsize\textbf{Mass (kg)}} & {\scriptsize\textbf{nq / nv / nu}} & {\scriptsize\textbf{dt (ms)}} & {\scriptsize\textbf{License}} & {\scriptsize\textbf{Availability}} \\ \midrule\endfirsthead\toprule {\scriptsize\textbf{\#}} & {\scriptsize\textbf{Embodiment}} & {\scriptsize\textbf{Vendor / lab}} & {\scriptsize\textbf{Kind}} & {\scriptsize\textbf{Year}} & {\scriptsize\textbf{Mass (kg)}} & {\scriptsize\textbf{nq / nv / nu}} & {\scriptsize\textbf{dt (ms)}} & {\scriptsize\textbf{License}} & {\scriptsize\textbf{Availability}} \\ \midrule\endhead\bottomrule\endfoot
1 & MicroDuck & Pollen Robotics & Biped & -- & 0.74 & 21 / 20 / 14 & 2.00 & Apache-2.0 & Simulation \\
2 & Booster T1 & Booster Robotics & Humanoid & 2024 & 31.61 & 30 / 29 / 23 & 2.00 & Apache-2.0 & Simulation \\
3 & Fourier N1 & Fourier Intelligence & Humanoid & -- & 39.73 & 30 / 29 / 23 & 2.00 & Apache-2.0 & Simulation \\
4 & Adam Lite & PNDbotics & Humanoid & -- & 58.19 & 32 / 31 / 25 & 2.00 & MIT & Simulation \\
5 & ROBOTIS OP3 & ROBOTIS & Humanoid & -- & 3.15 & 27 / 26 / 20 & 2.00 & Apache-2.0 & Simulation \\
6 & ToddlerBot 2XC & Stanford Robotics & Humanoid & -- & 3.45 & 51 / 50 / 30 & 2.00 & MIT & Simulation \\
7 & Unitree G1 & Unitree Robotics & Humanoid & 2024 & 33.34 & 36 / 35 / 29 & 2.00 & BSD-3 & Simulation \\
8 & Unitree H1 & Unitree Robotics & Humanoid & 2023 & 51.44 & 26 / 25 / 19 & 2.00 & BSD-3 & Simulation \\
9 & Unitree H1-2 & Unitree Robotics & Humanoid & -- & 67.37 & 19 / 18 / 12 & 2.00 & BSD-3 & Simulation \\
10 & Unitree H2 & Unitree Robotics & Humanoid & 2025 & 72.08 & 36 / 35 / 0 & 2.00 & Unspecified & Simulation \\
11 & Unitree R1 & Unitree Robotics & Humanoid & 2025 & 28.93 & 31 / 30 / 0 & 2.00 & Unspecified & Simulation \\
12 & AgiBot X1 & AgiBot & Humanoid & -- & 36.06 & 19 / 18 / 12 & 1.00 & Unspecified & Simulation \\
13 & XBot-L / OpenLoong & RobotEra & Humanoid & -- & 52.71 & 19 / 18 / 12 & 1.00 & BSD-3 & Simulation \\
14 & Digit & Agility Robotics & Biped & -- & 56.78 & 114 / 107 / 65 & 2.00 & MIT & Simulation \\
15 & Apollo & Apptronik & Humanoid & -- & 80.90 & 39 / 38 / 32 & 5.00 & Apache-2.0 & Simulation \\
16 & Cassie & Agility Robotics & Biped & -- & 33.31 & 35 / 32 / 10 & 0.50 & MIT & Simulation \\
17 & Berkeley Humanoid & UC Berkeley & Humanoid & -- & 16.06 & 19 / 18 / 12 & 2.00 & BSD-3 & Simulation \\
18 & TALOS & PAL Robotics & Humanoid & -- & 94.00 & 51 / 50 / 32 & 1.00 & Apache-2.0 & Simulation \\
19 & BRUCE & Westwood Robotics & Humanoid & -- & -- & -- & -- & GPL-3.0+ & Reference \\
20 & ergoCub & IIT / INAIL & Humanoid & -- & -- & -- & -- & BSD-3 & Reference \\
21 & NAO & Aldebaran / URG Group & Humanoid & -- & -- & -- & -- & Unspecified & Reference \\
22 & Atlas & Boston Dynamics & Humanoid & -- & -- & -- & -- & Unspecified & Reference \\
23 & Unitree A1 & Unitree Robotics & Quadruped & -- & 12.45 & 19 / 18 / 12 & 2.00 & BSD-3 & Simulation \\
24 & Unitree Go1 & Unitree Robotics & Quadruped & -- & 12.74 & 19 / 18 / 12 & 2.00 & BSD-3 & Simulation \\
25 & Unitree Go2 & Unitree Robotics & Quadruped & 2023 & 15.21 & 19 / 18 / 12 & 2.00 & BSD-3 & Simulation \\
26 & Unitree AS2 & Unitree Robotics & Quadruped & -- & 17.64 & 19 / 18 / 0 & 2.00 & Unspecified & Simulation \\
27 & Spot & Boston Dynamics & Quadruped & -- & -- & -- & -- & BSD-3 & Reference \\
28 & WABOT-1 & Waseda University & Humanoid & 1973 & -- & -- & -- & Unspecified & Reference \\
29 & Honda P2 & Honda & Humanoid & 1996 & -- & -- & -- & Unspecified & Reference \\
30 & ASIMO & Honda & Humanoid & 2000 & -- & -- & -- & Unspecified & Reference \\
31 & HRP-2 Promet & AIST / Kawada & Humanoid & 2002 & -- & -- & -- & Unspecified & Reference \\
32 & HRP-4C & AIST & Humanoid & 2009 & -- & -- & -- & Unspecified & Reference \\
33 & HRP-4 & AIST / Kawada & Humanoid & 2010 & -- & -- & -- & Unspecified & Reference \\
34 & DRC-HUBO & KAIST & Humanoid & 2015 & -- & -- & -- & Unspecified & Reference \\
\end{longtable}\endgroup
\FloatBarrier
\Needspace{5\baselineskip}\section{Control methods and components in OpenMotion-Zoo}
Complementing \hyperref[algorithm_evolution]{Figure 2}, \hyperref[catalog_55_algorithms_table]{Table 11} indexes all 55 control algorithms, planners, trajectory optimizers, learning methods and retargeting components in OpenMotion-Zoo across the 4 control families of Section 2 (\hyperref[families]{Table 1}).

\Needspace{12\baselineskip}
\begingroup\scriptsize\setlength{\tabcolsep}{0.9mm}\renewcommand{\arraystretch}{1.12}\begin{longtable}{>{\raggedleft\arraybackslash}p{5.756mm}>{\raggedright\arraybackslash}p{39.414mm}>{\centering\arraybackslash}p{8.258mm}>{\raggedright\arraybackslash}p{22.522mm}>{\centering\arraybackslash}p{17.267mm}>{\centering\arraybackslash}p{13.138mm}>{\raggedright\arraybackslash}p{45.045mm}}\caption{Complete 55-method OpenMotion control taxonomy (19 optimization / WBC, 13 classical templates, 13 reinforcement learning, 10 imitation \& retargeting). Asterisk (*) marks component-level ZMP preview control not wrapped as a standalone walking controller. Full external stacks executed via OpenMotion adapters (BWC, OCS2, Playground, AGILE, Unitree RL, TWIST2, SuperMimic) appear in Tables 6–7 and \hyperref[multigen_tradeoffs]{Figure 10}.}\label{catalog_55_algorithms_table}\\\toprule {\scriptsize\textbf{\#}} & {\scriptsize\textbf{Method name}} & {\scriptsize\textbf{Year}} & {\scriptsize\textbf{Control family}} & {\scriptsize\textbf{Level}} & {\scriptsize\textbf{Coverage}} & {\scriptsize\textbf{Core control mechanism}} \\ \midrule\endfirsthead\toprule {\scriptsize\textbf{\#}} & {\scriptsize\textbf{Method name}} & {\scriptsize\textbf{Year}} & {\scriptsize\textbf{Control family}} & {\scriptsize\textbf{Level}} & {\scriptsize\textbf{Coverage}} & {\scriptsize\textbf{Core control mechanism}} \\ \midrule\endhead\bottomrule\endfoot
1 & Zero-Moment Point & 1970 & Classical template & Planner & Taxonomy & Support-polygon zero tipping moment criterion \\
2 & Linear Inverted Pendulum Mode & 1991 & Classical template & Planner & Taxonomy & Constant-height linear CoM dynamics model \\
3 & ZMP Preview Control & 2003 & Classical template & Controller & Verified* & Finite-horizon LQ preview tracking of ZMP \\
4 & Capture Point & 2006 & Classical template & Planner & Taxonomy & Instantaneous stopping footstep point \\
5 & Divergent Component of Motion & 2011 & Classical template & Planner & Taxonomy & Unstable eigenmode of CoM dynamics \\
6 & Spring-Loaded Inverted Pendulum & 1989 & Classical template & Planner & Taxonomy & Compliant spring-mass running template \\
7 & Raibert Foot Placement & 1986 & Classical template & Controller & Taxonomy & Symmetry-based velocity foot placement \\
8 & Central Pattern Generator Locomotion & 2008 & Classical template & Controller & Taxonomy & Coupled nonlinear oscillator gait timing \\
9 & Virtual Model Control & 2001 & Classical template & Controller & Taxonomy & Virtual spring-damper task force mapping \\
10 & Centroidal Momentum Dynamics & 2013 & Classical template & Planner & Taxonomy & Aggregate linear and angular momentum map \\
11 & Operational Space Control & 1987 & Optimization / WBC & Controller & Taxonomy & Task-space decoupled torque dynamics \\
12 & Whole-Body QP Control & 2016 & Optimization / WBC & Optimizer & Taxonomy & Contact-consistent quadratic program WBC \\
13 & Task-Space Inverse Dynamics & -- & Optimization / WBC & Controller & Taxonomy & Inverse-dynamics acceleration and force QP \\
14 & Contact-Invariant Optimization & 2012 & Optimization / WBC & Optimizer & Taxonomy & Joint motion and contact discovery TO \\
15 & Direct Trajectory Optimization through Contact & 2014 & Optimization / WBC & Optimizer & Taxonomy & Complementarity-constrained collocation \\
16 & Crocoddyl / Feasibility-Driven DDP & 2019 & Optimization / WBC & Optimizer & Taxonomy & Feasibility-driven DDP with Pinocchio \\
17 & OCS2 Gauss-Newton DDP/SQP & -- & Optimization / WBC & Optimizer & Taxonomy & Real-time Gauss-Newton SQP/DDP toolbox \\
18 & Convex MPC for Dynamic Locomotion & 2018 & Optimization / WBC & Controller & Taxonomy & Linearized SRBD convex QP ground forces \\
19 & Perceptive Nonlinear MPC & 2022 & Optimization / WBC & Full system & Taxonomy & Elevation-map footholds inside NMPC \\
20 & Whole-Body Impulse Control plus MPC & 2019 & Optimization / WBC & Full system & Taxonomy & Convex MPC paired with whole-body impulse \\
21 & Whole-Body MPPI & 2024 & Optimization / WBC & Controller & Taxonomy & GPU sampling-based path-integral control \\
22 & MuJoCo Whole-Body iLQR MPC & 2025 & Optimization / WBC & Controller & Taxonomy & Interactive derivative-based MuJoCo MPC \\
23 & Rapid Locomotion via Massively Parallel PPO & 2021 & Reward-driven RL & Learning method & Taxonomy & Massively parallel GPU PPO locomotion \\
24 & Rapid Motor Adaptation & 2021 & Reward-driven RL & Learning method & Taxonomy & Privileged encoder and online adaptation \\
25 & DreamWaQ & 2023 & Reward-driven RL & Learning method & Taxonomy & Context-aided asymmetric estimator VAE \\
26 & Walk These Ways & 2022 & Reward-driven RL & Learning method & Taxonomy & Multi-gait behavior-conditioned policy \\
27 & Extreme Parkour & 2023 & Reward-driven RL & Full system & Taxonomy & Depth-conditioned agile parkour RL \\
28 & ANYmal Parkour & 2023 & Reward-driven RL & Full system & Taxonomy & Perceptive locomotion and obstacle climbing \\
29 & Humanoid-Gym Sim-to-Real Locomotion & 2024 & Reward-driven RL & Full system & Taxonomy & Zero-shot humanoid sim-to-real PPO stack \\
30 & ASAP Dynamics Alignment & 2025 & Reward-driven RL & Learning method & Taxonomy & Residual delta-action real-world alignment \\
31 & Lipschitz-Constrained Humanoid Policies & 2024 & Reward-driven RL & Learning method & Taxonomy & Spectral-norm smooth action regularization \\
32 & DeepMimic & 2018 & Imitation / retarget & Learning method & Taxonomy & Phase-indexed reference tracking PPO \\
33 & Adversarial Motion Priors & 2021 & Imitation / retarget & Learning method & Taxonomy & Adversarial style prior from motion clips \\
34 & Adversarial Skill Embeddings & 2022 & Imitation / retarget & Learning method & Taxonomy & Reusable latent skill embeddings via AMP \\
35 & Perpetual Humanoid Control & 2023 & Imitation / retarget & Full system & Taxonomy & Progressive fail-safe whole-body tracker \\
36 & PULSE Universal Humanoid Controller & 2023 & Imitation / retarget & Learning method & Taxonomy & Distilled universal humanoid latent motor \\
37 & H2O Human-to-Humanoid Teleoperation & 2024 & Imitation / retarget & Full system & Taxonomy & RGB teleoperation sim-to-real tracker \\
38 & OmniH2O & 2024 & Imitation / retarget & Full system & Taxonomy & Universal autonomy and teleop interface \\
39 & General Motion Retargeting & 2025 & Imitation / retarget & Retargeting & Taxonomy & Cross-morphology kinematic retargeting \\
40 & ProtoMotions & -- & Imitation / retarget & Full system & Taxonomy & Modular GPU motion-learning suite \\
41 & Adversarial Locomotion and Motion Imitation & 2025 & Imitation / retarget & Full system & Taxonomy & Combined locomotion and upper-body imitation \\
42 & Time-Varying LQR Trajectory Stabilization & 2018 & Classical template & Controller & Taxonomy & Riccati feedback around nominal trajectory \\
43 & MPC-Net & 2019 & Optimization / WBC & Learning method & Taxonomy & Policy distillation of optimal control laws \\
44 & Residual Reinforcement Learning & 2024 & Reward-driven RL & Learning method & Taxonomy & Learned correction over nominal controller \\
45 & Dynamics Domain Randomization & 2020 & Reward-driven RL & Learning method & Taxonomy & Physical parameter perturbation in training \\
46 & Passive Dynamic Walking & 1990 & Classical template & Locomotion law & Taxonomy & Gravity-driven unactuated gait cycle \\
47 & Hybrid Zero Dynamics & 2003 & Classical template & Locomotion law & Taxonomy & Impact-invariant virtual constraint manifold \\
48 & CLF-QP Biped Control & 2014 & Optimization / WBC & Controller & Taxonomy & Lyapunov stability constrained torque QP \\
49 & Differential Dynamic Programming & 1966 & Optimization / WBC & Core solver & Taxonomy & Second-order Bellman backup trajectory opt \\
50 & Iterative Linear Quadratic Regulator & 2005 & Optimization / WBC & Core solver & Taxonomy & Gauss-Newton first-order dynamics DDP \\
51 & Sequential Linear Quadratic Optimal Control & 2016 & Optimization / WBC & Core solver & Taxonomy & Continuous-time sequential LQ optimization \\
52 & Cross-Entropy Method MPC & 2004 & Optimization / WBC & Core solver & Verified & Iterative elite-sample trajectory search \\
53 & Model Predictive Path Integral Control & 2015 & Optimization / WBC & Core solver & Verified & Exponentially weighted stochastic rollouts \\
54 & Proximal Policy Optimization & 2017 & Reward-driven RL & Core solver & Taxonomy & Clipped surrogate on-policy gradient opt \\
55 & Soft Actor-Critic for Legged Locomotion & 2018 & Reward-driven RL & Core solver & Taxonomy & Maximum-entropy off-policy actor-critic \\
\end{longtable}\endgroup
\Needspace{8\baselineskip}\phantomsection\addcontentsline{toc}{section}{References}\section*{References}
\par\begingroup\footnotesize\linespread{0.97}\selectfont\raggedright\setlength{\parskip}{0.65pt}\hypertarget{ref1}{}[1] E. Todorov, T. Erez, and Y. Tassa. MuJoCo: A physics engine for model-based control. IEEE/RSJ International Conference on Intelligent Robots and Systems, 2012. \url{https://doi.org/10.1109/IROS.2012.6386109}\par\endgroup
\par\begingroup\footnotesize\linespread{0.97}\selectfont\raggedright\setlength{\parskip}{0.65pt}\hypertarget{ref2}{}[2] C. Sferrazza, D.-M. Huang, X. Lin, Y. Lee, and P. Abbeel. HumanoidBench: Simulated Humanoid Benchmark for Whole-Body Locomotion and Manipulation. 2024. \url{https://arxiv.org/abs/2403.10506}\par\endgroup
\par\begingroup\footnotesize\linespread{0.97}\selectfont\raggedright\setlength{\parskip}{0.65pt}\hypertarget{ref3}{}[3] K. Zakka et al. MuJoCo Playground. 2025. \url{https://arxiv.org/abs/2502.08844}\par\endgroup
\par\begingroup\footnotesize\linespread{0.97}\selectfont\raggedright\setlength{\parskip}{0.65pt}\hypertarget{ref4}{}[4] F. Al-Hafez, D. Tateo, O. Kaidanov, A. Bhatt, A. Zelik, Z. Luo, and J. Peters. LocoMuJoCo: A Comprehensive Imitation Learning Benchmark for Whole-Body Control. 2026. \url{https://arxiv.org/abs/2611.26293}\par\endgroup
\par\begingroup\footnotesize\linespread{0.97}\selectfont\raggedright\setlength{\parskip}{0.65pt}\hypertarget{ref5}{}[5] StarVLA Community. StarVLA: A Lego-like Codebase for Vision-Language-Action Model Developing. 2026. \url{https://arxiv.org/abs/2604.05014}\par\endgroup
\par\begingroup\footnotesize\linespread{0.97}\selectfont\raggedright\setlength{\parskip}{0.65pt}\hypertarget{ref6}{}[6] Y. Wang et al. OpenWAM: An Open, Modular Exploration Towards Systematic World-Action Model Pretraining. 2026. \url{https://arxiv.org/abs/2609.07398}\par\endgroup
\par\begingroup\footnotesize\linespread{0.97}\selectfont\raggedright\setlength{\parskip}{0.65pt}\hypertarget{ref7}{}[7] P. Henderson, R. Islam, P. Bachman, J. Pineau, D. Precup, and D. Meger. Deep Reinforcement Learning that Matters. AAAI, 2018. \url{https://arxiv.org/abs/1709.06560}\par\endgroup
\par\begingroup\footnotesize\linespread{0.97}\selectfont\raggedright\setlength{\parskip}{0.65pt}\hypertarget{ref8}{}[8] N. Rudin, D. Hoeller, P. Reist, and M. Hutter. Learning to Walk in Minutes Using Massively Parallel Deep Reinforcement Learning. Conference on Robot Learning, 2022. \url{https://proceedings.mlr.press/v164/rudin22a.html}\par\endgroup
\par\begingroup\footnotesize\linespread{0.97}\selectfont\raggedright\setlength{\parskip}{0.65pt}\hypertarget{ref9}{}[9] H. Yu et al. OpenWAM: An Open Framework for Composable World-Action Models. 2026. \url{https://arxiv.org/abs/2610.07922}\par\endgroup
\par\begingroup\footnotesize\linespread{0.97}\selectfont\raggedright\setlength{\parskip}{0.65pt}\hypertarget{ref10}{}[10] XPolicyLab Community et al. XPolicyLab: A Unified Standard and Open Ecosystem for Robot Policy Evaluation and Deployment. 2026. \url{https://arxiv.org/abs/2608.09892}\par\endgroup
\par\begingroup\footnotesize\linespread{0.97}\selectfont\raggedright\setlength{\parskip}{0.65pt}\hypertarget{ref11}{}[11] Q. Liao, Y. Shao, J. Long, K. Zakka, R. Horowitz, P. Abbeel, and K. Sreenath. SuperMimic: Scaling Humanoid Whole-Body Control with One Differentiable World Model. 2026. \url{https://arxiv.org/abs/2610.28480}\par\endgroup
\par\begingroup\footnotesize\linespread{0.97}\selectfont\raggedright\setlength{\parskip}{0.65pt}\hypertarget{ref12}{}[12] X. B. Peng, P. Abbeel, S. Levine, and M. van de Panne. DeepMimic: Example-Guided Deep Reinforcement Learning of Physics-Based Character Skills. ACM Transactions on Graphics, 2018. \url{https://doi.org/10.1145/3197517.3201311}\par\endgroup
\par\begingroup\footnotesize\linespread{0.97}\selectfont\raggedright\setlength{\parskip}{0.65pt}\hypertarget{ref13}{}[13] X. B. Peng, Z. Ma, P. Abbeel, S. Levine, and A. Kanazawa. AMP: Adversarial Motion Priors for Stylized Physics-Based Character Control. 2021. \url{https://arxiv.org/abs/2104.02180}\par\endgroup
\par\begingroup\footnotesize\linespread{0.97}\selectfont\raggedright\setlength{\parskip}{0.65pt}\hypertarget{ref14}{}[14] OCS2 contributors. Optimal Control for Switched Systems. Software, 2026. \url{https://github.com/leggedrobotics/ocs2}\par\endgroup
\par\begingroup\footnotesize\linespread{0.97}\selectfont\raggedright\setlength{\parskip}{0.65pt}\hypertarget{ref15}{}[15] Taylor Howell, Nimrod Gileadi, Saran Tunyasuvunakool, Kevin Zakka, Tom Erez, and Yuval Tassa. Predictive Sampling: Real-time Behaviour Synthesis with MuJoCo. arXiv:2212.00541, 2022. \url{https://arxiv.org/abs/2212.00541}\par\endgroup
\par\begingroup\footnotesize\linespread{0.97}\selectfont\raggedright\setlength{\parskip}{0.65pt}\hypertarget{ref16}{}[16] Viktor Makoviychuk et al. Isaac Gym: High Performance GPU-Based Physics Simulation For Robot Learning. 2021. \url{https://arxiv.org/abs/2108.10470}\par\endgroup
\par\begingroup\footnotesize\linespread{0.97}\selectfont\raggedright\setlength{\parskip}{0.65pt}\hypertarget{ref17}{}[17] C. Daniel Freeman et al. Brax -- A Differentiable Physics Engine for Large Scale Rigid Body Simulation. 2021. \url{https://arxiv.org/abs/2106.13281}\par\endgroup
\par\begingroup\footnotesize\linespread{0.97}\selectfont\raggedright\setlength{\parskip}{0.65pt}\hypertarget{ref18}{}[18] Kevin Zakka et al. mjlab: A Lightweight Framework for GPU-Accelerated Robot Learning. 2026. \url{https://arxiv.org/abs/2601.22074}\par\endgroup
\par\begingroup\footnotesize\linespread{0.97}\selectfont\raggedright\setlength{\parskip}{0.65pt}\hypertarget{ref19}{}[19] Ashish Kumar et al. RMA: Rapid Motor Adaptation for Legged Robots. 2021. \url{https://arxiv.org/abs/2107.04034}\par\endgroup
\par\begingroup\footnotesize\linespread{0.97}\selectfont\raggedright\setlength{\parskip}{0.65pt}\hypertarget{ref20}{}[20] Xue Bin Peng et al. ASE: Large-Scale Reusable Adversarial Skill Embeddings for Physically Simulated Characters. 2022. \url{https://arxiv.org/abs/2205.01906}\par\endgroup
\par\begingroup\footnotesize\linespread{0.97}\selectfont\raggedright\setlength{\parskip}{0.65pt}\hypertarget{ref21}{}[21] Zhengyi Luo et al. Perpetual Humanoid Control for Real-time Simulated Avatars. 2023. \url{https://arxiv.org/abs/2305.06456}\par\endgroup
\par\begingroup\footnotesize\linespread{0.97}\selectfont\raggedright\setlength{\parskip}{0.65pt}\hypertarget{ref22}{}[22] Qiayuan Liao et al. BeyondMimic: From Motion Tracking to Versatile Humanoid Control via Guided Diffusion. 2025. \url{https://arxiv.org/abs/2508.08241}\par\endgroup
\par\begingroup\footnotesize\linespread{0.97}\selectfont\raggedright\setlength{\parskip}{0.65pt}\hypertarget{ref23}{}[23] Tairan He et al. HOVER: Versatile Neural Whole-Body Controller for Humanoid Robots. 2024. \url{https://arxiv.org/abs/2410.21229}\par\endgroup
\par\begingroup\footnotesize\linespread{0.97}\selectfont\raggedright\setlength{\parskip}{0.65pt}\hypertarget{ref24}{}[24] Tairan He et al. Learning Human-to-Humanoid Real-Time Whole-Body Teleoperation. 2024. \url{https://arxiv.org/abs/2403.04436}\par\endgroup
\par\begingroup\footnotesize\linespread{0.97}\selectfont\raggedright\setlength{\parskip}{0.65pt}\hypertarget{ref25}{}[25] Tairan He et al. OmniH2O: Universal and Dexterous Human-to-Humanoid Whole-Body Teleoperation and Learning. 2024. \url{https://arxiv.org/abs/2406.08858}\par\endgroup
\par\begingroup\footnotesize\linespread{0.97}\selectfont\raggedright\setlength{\parskip}{0.65pt}\hypertarget{ref26}{}[26] Zhengyi Luo et al. SONIC: Supersizing Motion Tracking for Natural Humanoid Whole-Body Control. 2025. \url{https://arxiv.org/abs/2511.07820}\par\endgroup
\par\begingroup\footnotesize\linespread{0.97}\selectfont\raggedright\setlength{\parskip}{0.65pt}\hypertarget{ref27}{}[27] Jia Li et al. MimicAll: Structured Embodiment Conditioning for Cross-Humanoid Whole-Body Motion Tracking. 2026. \url{https://arxiv.org/abs/2610.33508}\par\endgroup
\par\begingroup\footnotesize\linespread{0.97}\selectfont\raggedright\setlength{\parskip}{0.65pt}\hypertarget{ref28}{}[28] Chen Tessler et al. METATRON: A Promptable Whole-Body Execution Layer for Humanoids. 2026. \url{https://arxiv.org/abs/2610.38027}\par\endgroup
\par\begingroup\footnotesize\linespread{0.97}\selectfont\raggedright\setlength{\parskip}{0.65pt}\hypertarget{ref29}{}[29] Yuanhang Zhang et al. FALCON: Learning Force-Adaptive Humanoid Loco-Manipulation. 2025. \url{https://arxiv.org/abs/2505.06776}\par\endgroup
\par\begingroup\footnotesize\linespread{0.97}\selectfont\raggedright\setlength{\parskip}{0.65pt}\hypertarget{ref30}{}[30] Nicklas Hansen et al. TD-MPC2: Scalable, Robust World Models for Continuous Control. 2023. \url{https://arxiv.org/abs/2310.16828}\par\endgroup
\par\begingroup\footnotesize\linespread{0.97}\selectfont\raggedright\setlength{\parskip}{0.65pt}\hypertarget{ref31}{}[31] Danijar Hafner et al. Mastering Diverse Domains through World Models. 2023. \url{https://arxiv.org/abs/2301.04104}\par\endgroup
\par\begingroup\footnotesize\linespread{0.97}\selectfont\raggedright\setlength{\parskip}{0.65pt}\hypertarget{ref32}{}[32] Carlos Mastalli et al. Crocoddyl: An Efficient and Versatile Framework for Multi-Contact Optimal Control. 2019. \url{https://arxiv.org/abs/1909.04947}\par\endgroup
\par\begingroup\footnotesize\linespread{0.97}\selectfont\raggedright\setlength{\parskip}{0.65pt}\hypertarget{ref33}{}[33] Farbod Farshidian et al. Sequential Linear Quadratic Optimal Control for Nonlinear Switched Systems. 2016. \url{https://arxiv.org/abs/1609.02198}\par\endgroup
\par\begingroup\footnotesize\linespread{0.97}\selectfont\raggedright\setlength{\parskip}{0.65pt}\hypertarget{ref34}{}[34] Xuxin Cheng et al. Extreme Parkour with Legged Robots. 2023. \url{https://arxiv.org/abs/2309.14341}\par\endgroup
\par\begingroup\footnotesize\linespread{0.97}\selectfont\raggedright\setlength{\parskip}{0.65pt}\hypertarget{ref35}{}[35] David Hoeller et al. ANYmal Parkour: Learning Agile Navigation for Quadrupedal Robots. 2023. \url{https://arxiv.org/abs/2306.14874}\par\endgroup
\par\begingroup\footnotesize\linespread{0.97}\selectfont\raggedright\setlength{\parskip}{0.65pt}\hypertarget{ref36}{}[36] Gabriel B Margolis and Pulkit Agrawal. Walk These Ways: Tuning Robot Control for Generalization with Multiplicity of Behavior. 2022. \url{https://arxiv.org/abs/2212.03238}\par\endgroup
\par\begingroup\footnotesize\linespread{0.97}\selectfont\raggedright\setlength{\parskip}{0.65pt}\hypertarget{ref37}{}[37] Chen Tessler et al. MaskedMimic: Unified Physics-Based Character Control Through Masked Motion Inpainting. 2024. \url{https://arxiv.org/abs/2409.14393}\par\endgroup
\par\begingroup\footnotesize\linespread{0.97}\selectfont\raggedright\setlength{\parskip}{0.65pt}\hypertarget{ref38}{}[38] Xinyang Gu et al. Humanoid-Gym: Reinforcement Learning for Humanoid Robot with Zero-Shot Sim2Real Transfer. 2024. \url{https://arxiv.org/abs/2404.05695}\par\endgroup
\par\begingroup\footnotesize\linespread{0.97}\selectfont\raggedright\setlength{\parskip}{0.65pt}\hypertarget{ref39}{}[39] I Made Aswin Nahrendra et al. DreamWaQ: Learning Robust Quadrupedal Locomotion With Implicit Terrain Imagination via Deep Reinforcement Learning. 2023. \url{https://arxiv.org/abs/2301.10602}\par\endgroup
\par\begingroup\footnotesize\linespread{0.97}\selectfont\raggedright\setlength{\parskip}{0.65pt}\hypertarget{ref40}{}[40] Joao Pedro Araujo et al. Retargeting Matters: General Motion Retargeting for Humanoid Motion Tracking. 2025. \url{https://arxiv.org/abs/2510.02252}\par\endgroup
\par\begingroup\footnotesize\linespread{0.97}\selectfont\raggedright\setlength{\parskip}{0.65pt}\hypertarget{ref41}{}[41] Zhengyi Luo et al. Universal Humanoid Motion Representations for Physics-Based Control. 2023. \url{https://arxiv.org/abs/2310.04582}\par\endgroup
\par\begingroup\footnotesize\linespread{0.97}\selectfont\raggedright\setlength{\parskip}{0.65pt}\hypertarget{ref42}{}[42] J. Schulman et al. Proximal Policy Optimization Algorithms. 2017. \url{https://arxiv.org/abs/1707.06347}\par\endgroup
\par\begingroup\footnotesize\linespread{0.97}\selectfont\raggedright\setlength{\parskip}{0.65pt}\hypertarget{ref43}{}[43] T. Haarnoja et al. Soft Actor-Critic: Off-Policy Maximum Entropy Deep Reinforcement Learning with a Stochastic Actor. 2018. \url{https://arxiv.org/abs/1801.01290}\par\endgroup
\par\begingroup\footnotesize\linespread{0.97}\selectfont\raggedright\setlength{\parskip}{0.65pt}\hypertarget{ref44}{}[44] G. Williams et al. Model Predictive Path Integral Control using Covariance Variable Importance Sampling. 2015. \url{https://arxiv.org/abs/1509.01149}\par\endgroup
\par\begingroup\footnotesize\linespread{0.97}\selectfont\raggedright\setlength{\parskip}{0.65pt}\hypertarget{ref45}{}[45] D. Kim et al. Highly Dynamic Quadruped Locomotion via Whole-Body Impulse Control and Model Predictive Control. 2019. \url{https://arxiv.org/abs/1909.06586}\par\endgroup
\par\begingroup\footnotesize\linespread{0.97}\selectfont\raggedright\setlength{\parskip}{0.65pt}\hypertarget{ref46}{}[46] J. Carius et al. MPC-Net: A First Principles Guided Policy Search. 2019. \url{https://arxiv.org/abs/1909.05197}\par\endgroup
\par\begingroup\footnotesize\linespread{0.97}\selectfont\raggedright\setlength{\parskip}{0.65pt}\hypertarget{ref47}{}[47] R. Grandia et al. Perceptive Locomotion through Nonlinear Model Predictive Control. 2022. \url{https://arxiv.org/abs/2208.08373}\par\endgroup
\par\begingroup\footnotesize\linespread{0.97}\selectfont\raggedright\setlength{\parskip}{0.65pt}\hypertarget{ref48}{}[48] J. Alvarez-Padilla et al. Real-Time Whole-Body Control of Legged Robots with Model-Predictive Path Integral Control. 2024. \url{https://arxiv.org/abs/2409.10469}\par\endgroup
\par\begingroup\footnotesize\linespread{0.97}\selectfont\raggedright\setlength{\parskip}{0.65pt}\hypertarget{ref49}{}[49] Z. Chen et al. Learning Smooth Humanoid Locomotion through Lipschitz-Constrained Policies. 2024. \url{https://arxiv.org/abs/2410.11825}\par\endgroup
\par\begingroup\footnotesize\linespread{0.97}\selectfont\raggedright\setlength{\parskip}{0.65pt}\hypertarget{ref50}{}[50] J. Z. Zhang et al. Whole-Body Model-Predictive Control of Legged Robots with MuJoCo. 2025. \url{https://arxiv.org/abs/2503.04613}\par\endgroup
\par\begingroup\footnotesize\linespread{0.97}\selectfont\raggedright\setlength{\parskip}{0.65pt}\hypertarget{ref51}{}[51] M. Rahme et al. Dynamics and Domain Randomized Gait Modulation with Bezier Curves for Sim-to-Real Legged Locomotion. 2020. \url{https://arxiv.org/abs/2010.12070}\par\endgroup
\par\begingroup\footnotesize\linespread{0.97}\selectfont\raggedright\setlength{\parskip}{0.65pt}\hypertarget{ref52}{}[52] J. Y. Luo et al. Residual Policy Learning for Perceptive Quadruped Control Using Differentiable Simulation. 2024. \url{https://arxiv.org/abs/2410.03076}\par\endgroup
\par\begingroup\footnotesize\linespread{0.97}\selectfont\raggedright\setlength{\parskip}{0.65pt}\hypertarget{ref53}{}[53] T. He et al. ASAP: Aligning Simulation and Real-World Physics for Learning Agile Humanoid Whole-Body Skills. 2025. \url{https://arxiv.org/abs/2502.01143}\par\endgroup
\par\begingroup\footnotesize\linespread{0.97}\selectfont\raggedright\setlength{\parskip}{0.65pt}\hypertarget{ref54}{}[54] J. Shi et al. Adversarial Locomotion and Motion Imitation for Humanoid Policy Learning. 2025. \url{https://arxiv.org/abs/2504.14305}\par\endgroup
\par\begingroup\footnotesize\linespread{0.97}\selectfont\raggedright\setlength{\parskip}{0.65pt}\hypertarget{ref55}{}[55] Y. Ze et al. TWIST2: Scalable, Portable, and Holistic Humanoid Data Collection System. 2025. \url{https://arxiv.org/abs/2511.02832}\par\endgroup
\par\begingroup\footnotesize\linespread{0.97}\selectfont\raggedright\setlength{\parskip}{0.65pt}\hypertarget{ref56}{}[56] T. McGeer. Passive Dynamic Walking. The International Journal of Robotics Research, 1990. \url{https://doi.org/10.1177/027836499000900206}\par\endgroup
\par\begingroup\footnotesize\linespread{0.97}\selectfont\raggedright\setlength{\parskip}{0.65pt}\hypertarget{ref57}{}[57] M. Vukobratovic et al. On the Stability of Biped Locomotion. IEEE Transactions on Biomedical Engineering, 1970. \url{https://doi.org/10.1109/TBME.1970.4502681}\par\endgroup
\par\begingroup\footnotesize\linespread{0.97}\selectfont\raggedright\setlength{\parskip}{0.65pt}\hypertarget{ref58}{}[58] S. Kajita and K. Tani. Study of dynamic biped locomotion on rugged terrain-derivation and application of the linear inverted pendulum mode. Proceedings. 1991 IEEE International Conference on Robotics and Automation. \url{https://doi.org/10.1109/ROBOT.1991.131811}\par\endgroup
\par\begingroup\footnotesize\linespread{0.97}\selectfont\raggedright\setlength{\parskip}{0.65pt}\hypertarget{ref59}{}[59] S. Kajita et al. Biped walking pattern generation by using preview control of zero-moment point. 2003 IEEE International Conference on Robotics and Automation (Cat. No.03CH37422). \url{https://doi.org/10.1109/ROBOT.2003.1241826}\par\endgroup
\par\begingroup\footnotesize\linespread{0.97}\selectfont\raggedright\setlength{\parskip}{0.65pt}\hypertarget{ref60}{}[60] J. Pratt et al. Capture Point: A Step toward Humanoid Push Recovery. 2006 6th IEEE-RAS International Conference on Humanoid Robots, 2006. \url{https://doi.org/10.1109/ICHR.2006.321385}\par\endgroup
\par\begingroup\footnotesize\linespread{0.97}\selectfont\raggedright\setlength{\parskip}{0.65pt}\hypertarget{ref61}{}[61] J. Englsberger et al. Bipedal walking control based on Capture Point dynamics. 2011 IEEE/RSJ International Conference on Intelligent Robots and Systems, 2011. \url{https://doi.org/10.1109/IROS.2011.6094435}\par\endgroup
\par\begingroup\footnotesize\linespread{0.97}\selectfont\raggedright\setlength{\parskip}{0.65pt}\hypertarget{ref62}{}[62] E. Westervelt et al. Hybrid zero dynamics of planar biped walkers. IEEE Transactions on Automatic Control, 2003. \url{https://doi.org/10.1109/TAC.2002.806653}\par\endgroup
\par\begingroup\footnotesize\linespread{0.97}\selectfont\raggedright\setlength{\parskip}{0.65pt}\hypertarget{ref63}{}[63] A. D. Ames et al. Rapidly Exponentially Stabilizing Control Lyapunov Functions and Hybrid Zero Dynamics. IEEE Transactions on Automatic Control, 2014. \url{https://doi.org/10.1109/TAC.2014.2299335}\par\endgroup
\par\begingroup\footnotesize\linespread{0.97}\selectfont\raggedright\setlength{\parskip}{0.65pt}\hypertarget{ref64}{}[64] J. Pratt et al. Virtual Model Control: An Intuitive Approach for Bipedal Locomotion. The International Journal of Robotics Research, 2001. \url{https://doi.org/10.1177/02783640122067309}\par\endgroup
\par\begingroup\footnotesize\linespread{0.97}\selectfont\raggedright\setlength{\parskip}{0.65pt}\hypertarget{ref65}{}[65] O. Khatib. A unified approach for motion and force control of robot manipulators: The operational space formulation. IEEE Journal on Robotics and Automation, 1987. \url{https://doi.org/10.1109/JRA.1987.1087068}\par\endgroup
\par\begingroup\footnotesize\linespread{0.97}\selectfont\raggedright\setlength{\parskip}{0.65pt}\hypertarget{ref66}{}[66] D. E. Orin et al. Centroidal dynamics of a humanoid robot. Autonomous Robots, 2013. \url{https://doi.org/10.1007/s10514-013-9341-4}\par\endgroup
\par\begingroup\footnotesize\linespread{0.97}\selectfont\raggedright\setlength{\parskip}{0.65pt}\hypertarget{ref67}{}[67] A. Herzog et al. Momentum control with hierarchical inverse dynamics on a torque-controlled humanoid. Autonomous Robots, 2015. \url{https://doi.org/10.1007/s10514-015-9476-6}\par\endgroup
\par\begingroup\footnotesize\linespread{0.97}\selectfont\raggedright\setlength{\parskip}{0.65pt}\hypertarget{ref68}{}[68] J. Di Carlo et al. Dynamic Locomotion in the MIT Cheetah 3 Through Convex Model-Predictive Control. 2018 IEEE/RSJ International Conference on Intelligent Robots and Systems (IROS), 2018. \url{https://doi.org/10.1109/IROS.2018.8594448}\par\endgroup
\par\begingroup\footnotesize\linespread{0.97}\selectfont\raggedright\setlength{\parskip}{0.65pt}\hypertarget{ref69}{}[69] E. Todorov and Weiwei Li. A generalized iterative LQG method for locally-optimal feedback control of constrained nonlinear stochastic systems. Proceedings of the 2005, American Control Conference, 2005.. \url{https://doi.org/10.1109/ACC.2005.1469949}\par\endgroup
\par\begingroup\footnotesize\linespread{0.97}\selectfont\raggedright\setlength{\parskip}{0.65pt}\hypertarget{ref70}{}[70] I. Mordatch et al. Discovery of complex behaviors through contact-invariant optimization. ACM Transactions on Graphics, 2012. \url{https://doi.org/10.1145/2185520.2185539}\par\endgroup
\par\begingroup\footnotesize\linespread{0.97}\selectfont\raggedright\setlength{\parskip}{0.65pt}\hypertarget{ref71}{}[71] M. Posa et al. A direct method for trajectory optimization of rigid bodies through contact. The International Journal of Robotics Research, 2013. \url{https://doi.org/10.1177/0278364913506757}\par\endgroup
\par\begingroup\footnotesize\linespread{0.97}\selectfont\raggedright\setlength{\parskip}{0.65pt}\hypertarget{ref72}{}[72] R. Blickhan. The spring-mass model for running and hopping. Journal of Biomechanics, 1989. \url{https://doi.org/10.1016/0021-9290(89)90224-8}\par\endgroup
\par\begingroup\footnotesize\linespread{0.97}\selectfont\raggedright\setlength{\parskip}{0.65pt}\hypertarget{ref73}{}[73] A. J. Ijspeert. Central pattern generators for locomotion control in animals and robots: A review. Neural Networks, 2008. \url{https://doi.org/10.1016/j.neunet.2008.03.014}\par\endgroup
\par\begingroup\footnotesize\linespread{0.97}\selectfont\raggedright\setlength{\parskip}{0.65pt}\hypertarget{ref74}{}[74] R. Y. Rubinstein and D. P. Kroese. The Cross-Entropy Method. Information Science and Statistics, 2004. \url{https://doi.org/10.1007/978-1-4757-4321-0}\par\endgroup
\par\begingroup\footnotesize\linespread{0.97}\selectfont\raggedright\setlength{\parskip}{0.65pt}\hypertarget{ref75}{}[75] D. MAYNE. A Second-order Gradient Method for Determining Optimal Trajectories of Non-linear Discrete-time Systems. International Journal of Control, 1966. \url{https://doi.org/10.1080/00207176608921369}\par\endgroup
\par\begingroup\footnotesize\linespread{0.97}\selectfont\raggedright\setlength{\parskip}{0.65pt}\hypertarget{ref76}{}[76] A. E. Bryson and Y. C. Ho. Applied Optimal Control. 2018. \url{https://doi.org/10.1201/9781315137667}\par\endgroup
\par\begingroup\footnotesize\linespread{0.97}\selectfont\raggedright\setlength{\parskip}{0.65pt}\hypertarget{ref77}{}[77] Andrea Del Prete, Nicolas Mansard, Oscar E. Ramos, Olivier Stasse, and Francesco Nori. Implementing Torque Control with High-Ratio Gear Boxes and without Joint-Torque Sensors. International Journal of Humanoid Robotics 13(1):1550044, 2016. \url{https://doi.org/10.1142/S0219843615500449}\par\endgroup
\par\begingroup\footnotesize\linespread{0.97}\selectfont\raggedright\setlength{\parskip}{0.65pt}\hypertarget{ref78}{}[78] Xue Bin Peng. MimicKit: A Reinforcement Learning Framework for Motion Imitation and Control. arXiv:2510.13794, 2025. \url{https://arxiv.org/abs/2510.13794}\par\endgroup
\par\begingroup\footnotesize\linespread{0.97}\selectfont\raggedright\setlength{\parskip}{0.65pt}\hypertarget{ref79}{}[79] ProtoMotions contributors. ProtoMotions: motion learning framework. Software, 2026. \url{https://github.com/NVlabs/ProtoMotions}\par\endgroup
\par\begingroup\footnotesize\linespread{0.97}\selectfont\raggedright\setlength{\parskip}{0.65pt}\hypertarget{ref80}{}[80] Mayank Mittal et al. Isaac Lab: A GPU-Accelerated Simulation Framework for Multi-Modal Robot Learning. arXiv:2511.04831, 2025. \url{https://arxiv.org/abs/2511.04831}\par\endgroup
\par\begingroup\footnotesize\linespread{0.97}\selectfont\raggedright\setlength{\parskip}{0.65pt}\hypertarget{ref81}{}[81] Lizhi Yang, Fengze Xie, Yuyang Wang, Lu Gan, Yisong Yue, and Aaron D. Ames. MorphMimic: Morphology-Conditioned World Model and Policy Sharing Across Humanoids. Technical report, 2026. \url{https://lzyang2000.github.io/morphmimic/static/morphmimic.pdf}\par\endgroup
\par\begingroup\footnotesize\linespread{0.97}\selectfont\raggedright\setlength{\parskip}{0.65pt}\hypertarget{ref82}{}[82] Greg Brockman et al. OpenAI Gym. 2016. \url{https://arxiv.org/abs/1606.01540}\par\endgroup
\par\begingroup\footnotesize\linespread{0.97}\selectfont\raggedright\setlength{\parskip}{0.65pt}\hypertarget{ref83}{}[83] Yuke Zhu et al. robosuite: A Modular Simulation Framework and Benchmark for Robot Learning. 2020. \url{https://arxiv.org/abs/2009.12293}\par\endgroup
\par\begingroup\footnotesize\linespread{0.97}\selectfont\raggedright\setlength{\parskip}{0.65pt}\hypertarget{ref84}{}[84] Tianhe Yu et al. Meta-World: A Benchmark and Evaluation for Multi-Task and Meta Reinforcement Learning. 2019. \url{https://arxiv.org/abs/1910.10897}\par\endgroup
\par\begingroup\footnotesize\linespread{0.97}\selectfont\raggedright\setlength{\parskip}{0.65pt}\hypertarget{ref85}{}[85] Justin Fu et al. D4RL: Datasets for Deep Data-Driven Reinforcement Learning. 2020. \url{https://arxiv.org/abs/2004.07219}\par\endgroup
\par\begingroup\footnotesize\linespread{0.97}\selectfont\raggedright\setlength{\parskip}{0.65pt}\hypertarget{ref86}{}[86] Lili Chen et al. Decision Transformer: Reinforcement Learning via Sequence Modeling. 2021. \url{https://arxiv.org/abs/2106.01345}\par\endgroup
\par\begingroup\footnotesize\linespread{0.97}\selectfont\raggedright\setlength{\parskip}{0.65pt}\hypertarget{ref87}{}[87] Cheng Chi et al. Diffusion Policy: Visuomotor Policy Learning via Action Diffusion. 2023. \url{https://arxiv.org/abs/2303.04137}\par\endgroup
\par\begingroup\footnotesize\linespread{0.97}\selectfont\raggedright\setlength{\parskip}{0.65pt}\hypertarget{ref88}{}[88] F. Al-Hafez, G. Zhao, J. Peters, and D. Tateo. LocoMuJoCo: A Comprehensive Imitation Learning Benchmark for Locomotion. 6th Robot Learning Workshop, NeurIPS, 2023. \url{https://arxiv.org/abs/2311.02496}\par\endgroup
\par\begingroup\footnotesize\linespread{0.97}\selectfont\raggedright\setlength{\parskip}{0.65pt}\hypertarget{ref89}{}[89] M. H. Raibert, M. A. Chepponis, and H. B. Brown. Experiments in Balance With a 3D One-Legged Hopping Machine. International Journal of Robotics Research, 3(2):75–92, 1984. \url{https://publications.ri.cmu.edu/experiments-in-balance-with-a-3d-one-legged-hopping-machine}\par\endgroup
\par\begingroup\footnotesize\linespread{0.97}\selectfont\raggedright\setlength{\parskip}{0.65pt}\hypertarget{ref90}{}[90] J. Englsberger, C. Ott, and A. Albu-Schäffer. Three-dimensional bipedal walking control using Divergent Component of Motion. IROS, 2013. doi:10.1109/IROS.2013.6696723. \url{https://elib.dlr.de/87255/}\par\endgroup
\par\begingroup\footnotesize\linespread{0.97}\selectfont\raggedright\setlength{\parskip}{0.65pt}\hypertarget{ref91}{}[91] Waseda University. A Quick Visit to a Project Research Institute: Humanoid Robotics Institute. Institutional history, 2025. \url{https://www.waseda.jp/inst/cro/news-en/2025/06/03/19639/}\par\endgroup
\par\begingroup\footnotesize\linespread{0.97}\selectfont\raggedright\setlength{\parskip}{0.65pt}\hypertarget{ref92}{}[92] Honda Motor Co. History of Robotics Development. Institutional history. Accessed December 1, 2026. \url{https://global.honda/en/ASIMO/history/}\par\endgroup
\par\begingroup\footnotesize\linespread{0.97}\selectfont\raggedright\setlength{\parskip}{0.65pt}\hypertarget{ref93}{}[93] AIST. Development of HRP-4, a Research and Development Platform for Working Humanoid Robots. Official research release, 2010. \url{https://www.aist.go.jp/aist_e/list/latest_research/2010/20101108/20101108.html}\par\endgroup
\par\begingroup\footnotesize\linespread{0.97}\selectfont\raggedright\setlength{\parskip}{0.65pt}\hypertarget{ref94}{}[94] DARPA. DARPA’s ATLAS Robot Unveiled. Official announcement, July 11, 2013. \url{https://www.darpa.mil/news/2013/atlas-robot-unveiled}\par\endgroup
\par\begingroup\footnotesize\linespread{0.97}\selectfont\raggedright\setlength{\parskip}{0.65pt}\hypertarget{ref95}{}[95] PAL Robotics. TALOS: the next step in humanoid robots from PAL Robotics. Official announcement, October 4, 2016. \url{https://pal-robotics.com/blog/talos-robot-new-humanoid-pal-robotics/}\par\endgroup
\par\begingroup\footnotesize\linespread{0.97}\selectfont\raggedright\setlength{\parskip}{0.65pt}\hypertarget{ref96}{}[96] Unitree Robotics. Unitree Robotics Biorobots at World Robotics Congress 2024. Official account, 2024. \url{https://www.unitree.com/news1/}\par\endgroup
\par\begingroup\footnotesize\linespread{0.97}\selectfont\raggedright\setlength{\parskip}{0.65pt}\hypertarget{ref97}{}[97] Booster Robotics. About Us: Company History. Official T1 development history. Accessed December 1, 2026. \url{https://www.booster.tech/about-us/?target=en}\par\endgroup
\par\begingroup\footnotesize\linespread{0.97}\selectfont\raggedright\setlength{\parskip}{0.65pt}\hypertarget{ref98}{}[98] H. Shi et al. ToddlerBot: Open-Source ML-Compatible Humanoid Platform for Loco-Manipulation. 2025. \url{https://arxiv.org/abs/2502.00893}\par\endgroup
\par\begingroup\footnotesize\linespread{0.97}\selectfont\raggedright\setlength{\parskip}{0.65pt}\hypertarget{ref99}{}[99] J.-P. Sleiman, F. Farshidian, M. V. Minniti, and M. Hutter. A Unified MPC Framework for Whole-Body Dynamic Locomotion and Manipulation. 2021. \url{https://arxiv.org/abs/2103.00946}\par\endgroup
\par\begingroup\footnotesize\linespread{0.97}\selectfont\raggedright\setlength{\parskip}{0.65pt}\hypertarget{ref100}{}[100] M. Y. Galliker, N. Csomay-Shanklin, R. Grandia, A. J. Taylor, F. Farshidian, M. Hutter, and A. D. Ames. Planar Bipedal Locomotion with Nonlinear Model Predictive Control: Online Gait Generation using Whole-Body Dynamics. 2022. \url{https://arxiv.org/abs/2203.07429}\par\endgroup
\par\begingroup\footnotesize\linespread{0.97}\selectfont\raggedright\setlength{\parskip}{0.65pt}\hypertarget{ref101}{}[101] M. Y. Galliker. Whole-body Humanoid MPC: Realtime Physics-Based Procedural Loco-Manipulation Planning and Control. Software, 2024. Evaluated source commit 6fb34bb. \url{https://github.com/manumerous/wb_humanoid_mpc}\par\endgroup
\par\begingroup\footnotesize\linespread{0.97}\selectfont\raggedright\setlength{\parskip}{0.65pt}\hypertarget{ref102}{}[102] P.-B. Wieber. Trajectory Free Linear Model Predictive Control for Stable Walking in the Presence of Strong Perturbations. IEEE-RAS International Conference on Humanoid Robots, pp. 137–142, 2006. \url{https://doi.org/10.1109/ICHR.2006.321375}\par\endgroup
\par\begingroup\footnotesize\linespread{0.97}\selectfont\raggedright\setlength{\parskip}{0.65pt}\hypertarget{ref103}{}[103] N. Scianca, M. Cognetti, D. De Simone, L. Lanari, and G. Oriolo. Intrinsically Stable MPC for Humanoid Gait Generation. IEEE-RAS International Conference on Humanoid Robots, pp. 601–606, 2016. \url{https://doi.org/10.1109/HUMANOIDS.2016.7803336}\par\endgroup
\par\begingroup\footnotesize\linespread{0.97}\selectfont\raggedright\setlength{\parskip}{0.65pt}\hypertarget{ref104}{}[104] T. Sugihara and T. Yamamoto. Foot-guided agile control of a biped robot through ZMP manipulation. IEEE/RSJ International Conference on Intelligent Robots and Systems, pp. 4546–4551, 2017. \url{https://doi.org/10.1109/IROS.2017.8206322}\par\endgroup
\par\begingroup\footnotesize\linespread{0.97}\selectfont\raggedright\setlength{\parskip}{0.65pt}\hypertarget{ref105}{}[105] H. Zhao, R. Cathomen, L. Gulich, W. Liu, E. A. Ongan, M. Lin, S. Jain, S. Pouya, and Y. Chang. AGILE: A Comprehensive Workflow for Humanoid Loco-Manipulation Learning. arXiv:2603.20147, 2026. \url{https://arxiv.org/abs/2603.20147}\par\endgroup
\par\begingroup\footnotesize\linespread{0.97}\selectfont\raggedright\setlength{\parskip}{0.65pt}\hypertarget{ref106}{}[106] S. Collins, A. Ruina, R. Tedrake, and M. Wisse. Efficient Bipedal Robots Based on Passive-Dynamic Walkers. Science, 307(5712):1082–1085, 2005. \url{https://doi.org/10.1126/science.1107799}\par\endgroup
\par\begingroup\footnotesize\linespread{0.97}\selectfont\raggedright\setlength{\parskip}{0.65pt}\hypertarget{ref107}{}[107] A. L. Hof, M. G. J. Gazendam, and W. E. Sinke. The condition for dynamic stability. Journal of Biomechanics, 38(1):1–8, 2005. \url{https://doi.org/10.1016/j.jbiomech.2004.03.025}\par\endgroup
\par\begingroup\footnotesize\linespread{0.97}\selectfont\raggedright\setlength{\parskip}{0.65pt}\hypertarget{ref108}{}[108] T. Koolen, T. de Boer, J. Rebula, A. Goswami, and J. E. Pratt. Capturability-based analysis and control of legged locomotion, Part 1: Theory and application to three simple gait models. International Journal of Robotics Research, 31(9):1094–1113, 2012. \url{https://doi.org/10.1177/0278364912452673}\par\endgroup
\par\begingroup\footnotesize\linespread{0.97}\selectfont\raggedright\setlength{\parskip}{0.65pt}\hypertarget{ref109}{}[109] J. E. Pratt, T. Koolen, T. de Boer, J. Rebula, S. Cotton, J. Carff, M. Johnson, and P. Neuhaus. Capturability-based analysis and control of legged locomotion, Part 2: Application to M2V2, a lower-body humanoid. International Journal of Robotics Research, 31(10):1117–1133, 2012. \url{https://doi.org/10.1177/0278364912452762}\par\endgroup
\par\begingroup\footnotesize\linespread{0.97}\selectfont\raggedright\setlength{\parskip}{0.65pt}\hypertarget{ref110}{}[110] S. Kajita, F. Kanehiro, K. Kaneko, K. Fujiwara, K. Harada, K. Yokoi, and H. Hirukawa. Resolved momentum control: humanoid motion planning based on the linear and angular momentum. IEEE/RSJ IROS, 2003. \url{https://doi.org/10.1109/IROS.2003.1248880}\par\endgroup
\par\begingroup\footnotesize\linespread{0.97}\selectfont\raggedright\setlength{\parskip}{0.65pt}\hypertarget{ref111}{}[111] T. Takenaka, T. Matsumoto, and T. Yoshiike. Real time motion generation and control for biped robot — 1st report: Walking gait pattern generation. IEEE/RSJ IROS, 2009. \url{https://doi.org/10.1109/IROS.2009.5354662}\par\endgroup
\par\begingroup\footnotesize\linespread{0.97}\selectfont\raggedright\setlength{\parskip}{0.65pt}\hypertarget{ref112}{}[112] B. Stephens and C. G. Atkeson. Push recovery by stepping for humanoid robots with force controlled joints. IEEE-RAS International Conference on Humanoid Robots, 2010. \url{https://doi.org/10.1109/ICHR.2010.5686869}\par\endgroup
\par\begingroup\footnotesize\linespread{0.97}\selectfont\raggedright\setlength{\parskip}{0.65pt}\hypertarget{ref113}{}[113] B. Stephens and C. G. Atkeson. Dynamic balance force control for compliant humanoid robots. IEEE/RSJ IROS, 2010. \url{https://doi.org/10.1109/IROS.2010.5648837}\par\endgroup
\par\begingroup\footnotesize\linespread{0.97}\selectfont\raggedright\setlength{\parskip}{0.65pt}\hypertarget{ref114}{}[114] B. Henze, M. A. Roa, and C. Ott. Passivity-based whole-body balancing for torque-controlled humanoid robots in multi-contact scenarios. International Journal of Robotics Research, 35(12):1522–1543, 2016. \url{https://doi.org/10.1177/0278364916653815}\par\endgroup
\par\begingroup\footnotesize\linespread{0.97}\selectfont\raggedright\setlength{\parskip}{0.65pt}\hypertarget{ref115}{}[115] J. W. Grizzle, G. Abba, and F. Plestan. Asymptotically stable walking for biped robots: analysis via systems with impulse effects. IEEE Transactions on Automatic Control, 46(1):51–64, 2001. \url{https://doi.org/10.1109/9.898695}\par\endgroup
\par\begingroup\footnotesize\linespread{0.97}\selectfont\raggedright\setlength{\parskip}{0.65pt}\hypertarget{ref116}{}[116] K. Sreenath, H.-W. Park, I. Poulakakis, and J. W. Grizzle. A compliant hybrid zero dynamics controller for stable, efficient and fast bipedal walking on MABEL. International Journal of Robotics Research, 30(9):1170–1193, 2011. \url{https://doi.org/10.1177/0278364910379882}\par\endgroup
\par\begingroup\footnotesize\linespread{0.97}\selectfont\raggedright\setlength{\parskip}{0.65pt}\hypertarget{ref117}{}[117] A. Hereid, C. M. Hubicki, E. A. Cousineau, and A. D. Ames. Dynamic humanoid locomotion: A scalable formulation for HZD gait optimization. IEEE Transactions on Robotics, 34(2):370–387, 2018. \url{https://doi.org/10.1109/TRO.2017.2783371}\par\endgroup
\par\begingroup\footnotesize\linespread{0.97}\selectfont\raggedright\setlength{\parskip}{0.65pt}\hypertarget{ref118}{}[118] J. Reher and A. D. Ames. Dynamic walking: Toward agile and efficient bipedal robots. Annual Review of Control, Robotics, and Autonomous Systems, 4:535–572, 2021. \url{https://doi.org/10.1146/annurev-control-071020-045021}\par\endgroup
\par\begingroup\footnotesize\linespread{0.97}\selectfont\raggedright\setlength{\parskip}{0.65pt}\hypertarget{ref119}{}[119] L. Sentis and O. Khatib. Synthesis of whole-body behaviors through hierarchical control of behavioral primitives. International Journal of Humanoid Robotics, 2(4):505–518, 2005. \url{https://doi.org/10.1142/S0219843605000594}\par\endgroup
\par\begingroup\footnotesize\linespread{0.97}\selectfont\raggedright\setlength{\parskip}{0.65pt}\hypertarget{ref120}{}[120] S.-H. Hyon, J. G. Hale, and G. Cheng. Full-body compliant human–humanoid interaction: Balancing in the presence of unknown external forces. IEEE Transactions on Robotics, 23(5):884–898, 2007. \url{https://doi.org/10.1109/TRO.2007.904896}\par\endgroup
\par\begingroup\footnotesize\linespread{0.97}\selectfont\raggedright\setlength{\parskip}{0.65pt}\hypertarget{ref121}{}[121] A. D. Ames, S. Coogan, M. Egerstedt, G. Notomista, K. Sreenath, and P. Tabuada. Control Barrier Functions: Theory and Applications. European Control Conference (ECC), 2019. \url{https://doi.org/10.23919/ECC.2019.8796030}\par\endgroup
\par\begingroup\footnotesize\linespread{0.97}\selectfont\raggedright\setlength{\parskip}{0.65pt}\hypertarget{ref122}{}[122] R. Featherstone. Rigid Body Dynamics Algorithms. Springer, 2008. \url{https://doi.org/10.1007/978-1-4899-7560-7}\par\endgroup
\par\begingroup\footnotesize\linespread{0.97}\selectfont\raggedright\setlength{\parskip}{0.65pt}\hypertarget{ref123}{}[123] S. Kajita, H. Hirukawa, K. Harada, and K. Yokoi. Introduction to Humanoid Robotics. Springer, 2014. \url{https://doi.org/10.1007/978-3-642-54536-8}\par\endgroup
\par\begingroup\footnotesize\linespread{0.97}\selectfont\raggedright\setlength{\parskip}{0.65pt}\hypertarget{ref124}{}[124] P.-B. Wieber, R. Tedrake, and S. Kuindersma. Modeling and Control of Legged Robots. In Springer Handbook of Robotics, pp. 1203–1234, 2016. \url{https://doi.org/10.1007/978-3-319-32552-1_48}\par\endgroup
\par\begingroup\footnotesize\linespread{0.97}\selectfont\raggedright\setlength{\parskip}{0.65pt}\hypertarget{ref125}{}[125] H. Dai, A. Valenzuela, and R. Tedrake. Whole-body motion planning with centroidal dynamics and full kinematics. IEEE-RAS International Conference on Humanoid Robots, 2014. \url{https://doi.org/10.1109/HUMANOIDS.2014.7041375}\par\endgroup
\par\begingroup\footnotesize\linespread{0.97}\selectfont\raggedright\setlength{\parskip}{0.65pt}\hypertarget{ref126}{}[126] A. W. Winkler, C. D. Bellicoso, M. Hutter, and J. Buchli. Gait and trajectory optimization for legged systems through phase-based end-effector parameterization. IEEE Robotics and Automation Letters, 3(3):1560–1567, 2018. \url{https://doi.org/10.1109/LRA.2018.2798285}\par\endgroup
\par\begingroup\footnotesize\linespread{0.97}\selectfont\raggedright\setlength{\parskip}{0.65pt}\hypertarget{ref127}{}[127] P. M. Wensing and D. E. Orin. Generation of dynamic humanoid behaviors through task-space control with conic optimization. IEEE ICRA, 2013. \url{https://doi.org/10.1109/ICRA.2013.6631034}\par\endgroup
\par\begingroup\footnotesize\linespread{0.97}\selectfont\raggedright\setlength{\parskip}{0.65pt}\hypertarget{ref128}{}[128] S. Kuindersma, R. Deits, M. Fallon, A. Valenzuela, H. Dai, F. Permenter, T. Koolen, P. Marion, and R. Tedrake. Optimization-based locomotion planning, estimation, and control design for the Atlas humanoid robot. Autonomous Robots, 40:429–455, 2016. \url{https://doi.org/10.1007/s10514-015-9479-3}\par\endgroup
\par\begingroup\footnotesize\linespread{0.97}\selectfont\raggedright\setlength{\parskip}{0.65pt}\hypertarget{ref129}{}[129] S. Feng, E. Whitman, X. Xinjilefu, and C. G. Atkeson. Optimization-based full body control for the DARPA Robotics Challenge. Journal of Field Robotics, 32(2):293–312, 2015. \url{https://doi.org/10.1002/rob.21559}\par\endgroup
\par\begingroup\footnotesize\linespread{0.97}\selectfont\raggedright\setlength{\parskip}{0.65pt}\hypertarget{ref130}{}[130] S. Caron, A. Kheddar, and O. Tempier. Stair climbing stabilization of the HRP-4 humanoid robot using whole-body admittance control. IEEE ICRA, 2019. \url{https://doi.org/10.1109/ICRA.2019.8794348}\par\endgroup
\par\begingroup\footnotesize\linespread{0.97}\selectfont\raggedright\setlength{\parskip}{0.65pt}\hypertarget{ref131}{}[131] G. Bledt, M. J. Powell, B. Katz, J. Di Carlo, P. M. Wensing, and S. Kim. MIT Cheetah 3: Design and control of a robust, dynamic quadruped robot. IEEE/RSJ IROS, 2018. \url{https://doi.org/10.1109/IROS.2018.8593885}\par\endgroup
\par\begingroup\footnotesize\linespread{0.97}\selectfont\raggedright\setlength{\parskip}{0.65pt}\hypertarget{ref132}{}[132] B. Katz, J. Di Carlo, and S. Kim. Mini Cheetah: A platform for pushing the limits of dynamic quadruped control. IEEE ICRA, 2019. \url{https://doi.org/10.1109/ICRA.2019.8793865}\par\endgroup
\par\begingroup\footnotesize\linespread{0.97}\selectfont\raggedright\setlength{\parskip}{0.65pt}\hypertarget{ref133}{}[133] M. Neunert, M. Stäuble, M. Giftthaler, C. D. Bellicoso, J. Carius, C. Gehring, M. Hutter, and J. Buchli. Whole-body nonlinear model predictive control through contacts for quadrupeds. IEEE Robotics and Automation Letters, 3(3):1458–1465, 2018. \url{https://doi.org/10.1109/LRA.2018.2800124}\par\endgroup
\par\begingroup\footnotesize\linespread{0.97}\selectfont\raggedright\setlength{\parskip}{0.65pt}\hypertarget{ref134}{}[134] F. Farshidian, E. Jelavić, A. Satapathy, M. Giftthaler, and J. Buchli. Real-time motion planning of legged robots: A model predictive control approach. IEEE-RAS Humanoids, 2017. \url{https://doi.org/10.1109/HUMANOIDS.2017.8246930}\par\endgroup
\par\begingroup\footnotesize\linespread{0.97}\selectfont\raggedright\setlength{\parskip}{0.65pt}\hypertarget{ref135}{}[135] Y. Tassa, T. Erez, and E. Todorov. Synthesis and stabilization of complex behaviors through online trajectory optimization. IEEE/RSJ IROS, 2012. \url{https://doi.org/10.1109/IROS.2012.6386025}\par\endgroup
\par\begingroup\footnotesize\linespread{0.97}\selectfont\raggedright\setlength{\parskip}{0.65pt}\hypertarget{ref136}{}[136] T. Apgar, P. Clary, K. Green, A. Fern, and J. W. Hurst. Fast online trajectory optimization for the bipedal robot Cassie. Robotics: Science and Systems (RSS), 2018. \url{https://doi.org/10.15607/RSS.2018.XIV.054}\par\endgroup
\par\begingroup\footnotesize\linespread{0.97}\selectfont\raggedright\setlength{\parskip}{0.65pt}\hypertarget{ref137}{}[137] E. Dantec, R. Budhiraja, A. Roig, T. Lembono, G. Saurel, O. Stasse, P. Fernbach, S. Tonneau, S. Vijayakumar, S. Calinon, M. Taïx, and N. Mansard. Whole body model predictive control with a memory of motion: Experiments on a torque-controlled Talos. IEEE ICRA, 2021. \url{https://doi.org/10.1109/ICRA48506.2021.9560742}\par\endgroup
\par\begingroup\footnotesize\linespread{0.97}\selectfont\raggedright\setlength{\parskip}{0.65pt}\hypertarget{ref138}{}[138] J. Carpentier, G. Saurel, G. Buondonno, J. Mirabel, F. Lamiraux, O. Stasse, and N. Mansard. The Pinocchio C++ library — A fast and flexible implementation of rigid body dynamics algorithms and their analytical derivatives. IEEE/SICE SII, 2019. \url{https://doi.org/10.1109/SII.2019.8700380}\par\endgroup
\par\begingroup\footnotesize\linespread{0.97}\selectfont\raggedright\setlength{\parskip}{0.65pt}\hypertarget{ref139}{}[139] A. Escande, N. Mansard, and P.-B. Wieber. Hierarchical quadratic programming: Fast online humanoid-robot motion generation. International Journal of Robotics Research, 33(7):1006–1028, 2014. \url{https://doi.org/10.1177/0278364914521306}\par\endgroup
\par\begingroup\footnotesize\linespread{0.97}\selectfont\raggedright\setlength{\parskip}{0.65pt}\hypertarget{ref140}{}[140] H. J. Ferreau, C. Kirches, A. Potschka, H. G. Bock, and M. Diehl. qpOASES: a parametric active-set algorithm for quadratic programming. Mathematical Programming Computation, 6(4):327–363, 2014. \url{https://doi.org/10.1007/s12532-014-0071-1}\par\endgroup
\par\begingroup\footnotesize\linespread{0.97}\selectfont\raggedright\setlength{\parskip}{0.65pt}\hypertarget{ref141}{}[141] B. Stellato, G. Banjac, P. Goulart, A. Bemporad, and S. Boyd. OSQP: an operator splitting solver for quadratic programs. Mathematical Programming Computation, 12(4):637–672, 2020. \url{https://doi.org/10.1007/s12532-020-00179-2}\par\endgroup
\par\begingroup\footnotesize\linespread{0.97}\selectfont\raggedright\setlength{\parskip}{0.65pt}\hypertarget{ref142}{}[142] P. M. Wensing, M. Posa, Y. Hu, A. Escande, N. Mansard, and A. Del Prete. Optimization-Based Control for Dynamic Legged Robots. IEEE Transactions on Robotics, 40:3943–3965, 2024. \url{https://arxiv.org/abs/2211.11644}\par\endgroup
\par\begingroup\footnotesize\linespread{0.97}\selectfont\raggedright\setlength{\parskip}{0.65pt}\hypertarget{ref143}{}[143] J. Schulman, S. Levine, P. Moritz, M. I. Jordan, and P. Abbeel. Trust Region Policy Optimization. ICML, 2015. \url{https://arxiv.org/abs/1502.05477}\par\endgroup
\par\begingroup\footnotesize\linespread{0.97}\selectfont\raggedright\setlength{\parskip}{0.65pt}\hypertarget{ref144}{}[144] J. Schulman, P. Moritz, S. Levine, M. Jordan, and P. Abbeel. High-Dimensional Continuous Control Using Generalized Advantage Estimation. ICLR, 2016. \url{https://arxiv.org/abs/1506.02438}\par\endgroup
\par\begingroup\footnotesize\linespread{0.97}\selectfont\raggedright\setlength{\parskip}{0.65pt}\hypertarget{ref145}{}[145] T. P. Lillicrap, J. J. Hunt, A. Pritzel, N. Heess, T. Erez, Y. Tassa, D. Silver, and D. Wierstra. Continuous control with deep reinforcement learning. ICLR, 2016. \url{https://arxiv.org/abs/1509.02971}\par\endgroup
\par\begingroup\footnotesize\linespread{0.97}\selectfont\raggedright\setlength{\parskip}{0.65pt}\hypertarget{ref146}{}[146] S. Fujimoto, H. van Hoof, and D. Meger. Addressing Function Approximation Error in Actor-Critic Methods. ICML, 2018. \url{https://arxiv.org/abs/1802.09477}\par\endgroup
\par\begingroup\footnotesize\linespread{0.97}\selectfont\raggedright\setlength{\parskip}{0.65pt}\hypertarget{ref147}{}[147] L. Pinto, M. Andrychowicz, P. Welinder, W. Zaremba, and P. Abbeel. Asymmetric Actor Critic for Image-Based Robot Learning. RSS, 2018. \url{https://arxiv.org/abs/1710.06542}\par\endgroup
\par\begingroup\footnotesize\linespread{0.97}\selectfont\raggedright\setlength{\parskip}{0.65pt}\hypertarget{ref148}{}[148] J. Tobin, R. Fong, A. Ray, J. Schneider, W. Zaremba, and P. Abbeel. Domain Randomization for Transferring Deep Neural Networks from Simulation to the Real World. IEEE/RSJ IROS, 2017. \url{https://arxiv.org/abs/1703.06907}\par\endgroup
\par\begingroup\footnotesize\linespread{0.97}\selectfont\raggedright\setlength{\parskip}{0.65pt}\hypertarget{ref149}{}[149] X. B. Peng, M. Andrychowicz, W. Zaremba, and P. Abbeel. Sim-to-Real Transfer of Robotic Control with Dynamics Randomization. IEEE ICRA, 2018. \url{https://arxiv.org/abs/1710.06537}\par\endgroup
\par\begingroup\footnotesize\linespread{0.97}\selectfont\raggedright\setlength{\parskip}{0.65pt}\hypertarget{ref150}{}[150] J. Tan, T. Zhang, E. Coumans, A. Iscen, Y. Bai, D. Hafner, S. Bohez, and V. Vanhoucke. Sim-to-Real: Learning Agile Locomotion for Quadruped Robots. RSS, 2018. \url{https://arxiv.org/abs/1804.10332}\par\endgroup
\par\begingroup\footnotesize\linespread{0.97}\selectfont\raggedright\setlength{\parskip}{0.65pt}\hypertarget{ref151}{}[151] Z. Xie, G. Berseth, P. Clary, J. Hurst, and M. van de Panne. Feedback Control for Cassie with Deep Reinforcement Learning. IEEE/RSJ IROS, 2018. \url{https://arxiv.org/abs/1803.05580}\par\endgroup
\par\begingroup\footnotesize\linespread{0.97}\selectfont\raggedright\setlength{\parskip}{0.65pt}\hypertarget{ref152}{}[152] Z. Xie, P. Clary, J. Dao, P. Morais, J. Hurst, and M. van de Panne. Learning Locomotion Skills for Cassie: Iterative Design and Sim-to-Real. CoRL, 2019. \url{https://arxiv.org/abs/1903.09537}\par\endgroup
\par\begingroup\footnotesize\linespread{0.97}\selectfont\raggedright\setlength{\parskip}{0.65pt}\hypertarget{ref153}{}[153] J. Hwangbo, J. Lee, A. Dosovitskiy, D. Bellicoso, V. Tsounis, V. Koltun, and M. Hutter. Learning agile and dynamic motor skills for legged robots. Science Robotics, 4(26), 2019. \url{https://arxiv.org/abs/1901.08652}\par\endgroup
\par\begingroup\footnotesize\linespread{0.97}\selectfont\raggedright\setlength{\parskip}{0.65pt}\hypertarget{ref154}{}[154] J. Lee, J. Hwangbo, L. Wellhausen, V. Koltun, and M. Hutter. Learning quadrupedal locomotion over challenging terrain. Science Robotics, 5(47), 2020. \url{https://arxiv.org/abs/2010.11251}\par\endgroup
\par\begingroup\footnotesize\linespread{0.97}\selectfont\raggedright\setlength{\parskip}{0.65pt}\hypertarget{ref155}{}[155] T. Miki, J. Lee, J. Hwangbo, L. Wellhausen, V. Koltun, and M. Hutter. Learning robust perceptive locomotion for quadrupedal robots in the wild. Science Robotics, 7(62), 2022. \url{https://arxiv.org/abs/2201.08117}\par\endgroup
\par\begingroup\footnotesize\linespread{0.97}\selectfont\raggedright\setlength{\parskip}{0.65pt}\hypertarget{ref156}{}[156] J. Siekmann, Y. Godse, A. Fern, and J. Hurst. Sim-to-Real Learning of All Common Bipedal Gaits via Periodic Reward Composition. IEEE ICRA, 2021. \url{https://arxiv.org/abs/2011.01387}\par\endgroup
\par\begingroup\footnotesize\linespread{0.97}\selectfont\raggedright\setlength{\parskip}{0.65pt}\hypertarget{ref157}{}[157] J. Siekmann, K. Green, J. Warila, A. Fern, and J. Hurst. Blind Bipedal Stair Traversal via Sim-to-Real Reinforcement Learning. RSS, 2021. \url{https://arxiv.org/abs/2105.08328}\par\endgroup
\par\begingroup\footnotesize\linespread{0.97}\selectfont\raggedright\setlength{\parskip}{0.65pt}\hypertarget{ref158}{}[158] Z. Li, X. Cheng, X. B. Peng, P. Abbeel, S. Levine, G. Berseth, and K. Sreenath. Reinforcement Learning for Robust Parameterized Locomotion Control of Bipedal Robots. IEEE ICRA, 2021. \url{https://arxiv.org/abs/2103.14295}\par\endgroup
\par\begingroup\footnotesize\linespread{0.97}\selectfont\raggedright\setlength{\parskip}{0.65pt}\hypertarget{ref159}{}[159] G. Ji, J. Mun, H. Kim, and J. Hwangbo. Concurrent Training of a Control Policy and a State Estimator for Dynamic and Robust Legged Locomotion. IEEE Robotics and Automation Letters, 7(2):4630–4637, 2022. \url{https://arxiv.org/abs/2202.05481}\par\endgroup
\par\begingroup\footnotesize\linespread{0.97}\selectfont\raggedright\setlength{\parskip}{0.65pt}\hypertarget{ref160}{}[160] A. Escontrela, X. B. Peng, W. Yu, T. Zhang, A. Iscen, K. Goldberg, and P. Abbeel. Adversarial Motion Priors Make Good Substitutes for Complex Reward Functions. IEEE/RSJ IROS, 2022. \url{https://arxiv.org/abs/2203.15103}\par\endgroup
\par\begingroup\footnotesize\linespread{0.97}\selectfont\raggedright\setlength{\parskip}{0.65pt}\hypertarget{ref161}{}[161] A. Agarwal, A. Kumar, J. Malik, and D. Pathak. Legged Locomotion in Challenging Terrains using Egocentric Vision. CoRL, 2022. \url{https://arxiv.org/abs/2211.07638}\par\endgroup
\par\begingroup\footnotesize\linespread{0.97}\selectfont\raggedright\setlength{\parskip}{0.65pt}\hypertarget{ref162}{}[162] N. Rudin, D. Hoeller, M. Bjelonic, and M. Hutter. Advanced Skills by Learning Locomotion and Local Navigation End-to-End. IEEE/RSJ IROS, 2022. \url{https://arxiv.org/abs/2209.12827}\par\endgroup
\par\begingroup\footnotesize\linespread{0.97}\selectfont\raggedright\setlength{\parskip}{0.65pt}\hypertarget{ref163}{}[163] Z. Fu, X. Cheng, and D. Pathak. Deep Whole-Body Control: Learning a Unified Policy for Manipulation and Locomotion. CoRL, 2022. \url{https://arxiv.org/abs/2210.10044}\par\endgroup
\par\begingroup\footnotesize\linespread{0.97}\selectfont\raggedright\setlength{\parskip}{0.65pt}\hypertarget{ref164}{}[164] Z. Zhuang, Z. Fu, J. Wang, C. Atkeson, S. Schwertfeger, C. Finn, and H. Zhao. Robot Parkour Learning. CoRL, 2023. \url{https://arxiv.org/abs/2309.05665}\par\endgroup
\par\begingroup\footnotesize\linespread{0.97}\selectfont\raggedright\setlength{\parskip}{0.65pt}\hypertarget{ref165}{}[165] T. Haarnoja, B. Moran, G. Lever, S. H. Huang, D. Tirumala, J. Humplik, M. Wulfmeier, S. Tunyasuvunakool, N. Y. Siegel, R. Hafner, M. Bloesch, K. Hartikainen, A. Byravan, L. Hasenclever, Y. Tassa, F. Sadeghi, N. Batchelor, F. Casarini, S. Saliceti, C. Game, N. Sreendra, K. Patel, M. Gwira, A. Huber, N. Hurley, F. Nori, R. Hadsell, and N. Heess. Learning agile soccer skills for a bipedal robot with deep reinforcement learning. Science Robotics, 9(89), 2024. \url{https://arxiv.org/abs/2304.13653}\par\endgroup
\par\begingroup\footnotesize\linespread{0.97}\selectfont\raggedright\setlength{\parskip}{0.65pt}\hypertarget{ref166}{}[166] I. Radosavovic, T. Xiao, B. Zhang, T. Darrell, J. Malik, and K. Sreenath. Real-World Humanoid Locomotion with Reinforcement Learning. Science Robotics, 9(89), 2024. \url{https://arxiv.org/abs/2303.03381}\par\endgroup
\par\begingroup\footnotesize\linespread{0.97}\selectfont\raggedright\setlength{\parskip}{0.65pt}\hypertarget{ref167}{}[167] I. Radosavovic, B. Zhang, B. Shi, J. Rajasegaran, S. Kamat, T. Darrell, K. Sreenath, and J. Malik. Humanoid Locomotion as Next Token Prediction. NeurIPS, 2024. \url{https://arxiv.org/abs/2402.19469}\par\endgroup
\par\begingroup\footnotesize\linespread{0.97}\selectfont\raggedright\setlength{\parskip}{0.65pt}\hypertarget{ref168}{}[168] I. Radosavovic, S. Kamat, T. Darrell, and J. Malik. Learning Humanoid Locomotion over Challenging Terrain. arXiv:2410.03654, 2024. \url{https://arxiv.org/abs/2410.03654}\par\endgroup
\par\begingroup\footnotesize\linespread{0.97}\selectfont\raggedright\setlength{\parskip}{0.65pt}\hypertarget{ref169}{}[169] B. van Marum, A. Shrestha, H. Duan, P. Dugar, J. Dao, and A. Fern. Revisiting Reward Design and Evaluation for Robust Humanoid Standing and Walking. IEEE/RSJ IROS, 2024. \url{https://arxiv.org/abs/2404.19173}\par\endgroup
\par\begingroup\footnotesize\linespread{0.97}\selectfont\raggedright\setlength{\parskip}{0.65pt}\hypertarget{ref170}{}[170] P. Wu, A. Escontrela, D. Hafner, K. Goldberg, and P. Abbeel. DayDreamer: World Models for Physical Robot Learning. CoRL, 2022. \url{https://arxiv.org/abs/2206.14176}\par\endgroup
\par\begingroup\footnotesize\linespread{0.97}\selectfont\raggedright\setlength{\parskip}{0.65pt}\hypertarget{ref171}{}[171] J. Long, Z. Wang, Q. Li, J. Gao, L. Cao, and J. Pang. Hybrid Internal Model: Learning Agile Legged Locomotion with Simulated Robot Response. ICLR, 2024. \url{https://arxiv.org/abs/2312.11460}\par\endgroup
\par\begingroup\footnotesize\linespread{0.97}\selectfont\raggedright\setlength{\parskip}{0.65pt}\hypertarget{ref172}{}[172] X. Gu, Y.-J. Wang, X. Zhu, C. Shi, Y. Guo, Y. Liu, and J. Chen. Advancing Humanoid Locomotion: Mastering Challenging Terrains with Denoising World Model Learning. RSS, 2024. \url{https://arxiv.org/abs/2408.14472}\par\endgroup
\par\begingroup\footnotesize\linespread{0.97}\selectfont\raggedright\setlength{\parskip}{0.65pt}\hypertarget{ref173}{}[173] M. Loper, N. Mahmood, J. Romero, G. Pons-Moll, and M. J. Black. SMPL: A Skinned Multi-Person Linear Model. ACM Transactions on Graphics, 34(6):248, 2015. \url{https://doi.org/10.1145/2816795.2818013}\par\endgroup
\par\begingroup\footnotesize\linespread{0.97}\selectfont\raggedright\setlength{\parskip}{0.65pt}\hypertarget{ref174}{}[174] N. Mahmood, N. Ghorbani, N. F. Troje, G. Pons-Moll, and M. J. Black. AMASS: Archive of Motion Capture as Surface Shapes. IEEE/CVF ICCV, 2019. \url{https://arxiv.org/abs/1904.03278}\par\endgroup
\par\begingroup\footnotesize\linespread{0.97}\selectfont\raggedright\setlength{\parskip}{0.65pt}\hypertarget{ref175}{}[175] Y. Yuan and K. Kitani. Residual Force Control for Agile Human Behavior Imitation and Extended Motion Synthesis. NeurIPS, 2020. \url{https://arxiv.org/abs/2006.07364}\par\endgroup
\par\begingroup\footnotesize\linespread{0.97}\selectfont\raggedright\setlength{\parskip}{0.65pt}\hypertarget{ref176}{}[176] L. Fussell, K. Bergamin, and D. Holden. SuperTrack: Motion Tracking for Physically Simulated Characters using Supervised Learning. ACM Transactions on Graphics, 40(6):197, 2021. \url{https://doi.org/10.1145/3478513.3480539}\par\endgroup
\par\begingroup\footnotesize\linespread{0.97}\selectfont\raggedright\setlength{\parskip}{0.65pt}\hypertarget{ref177}{}[177] J. Won, D. Gopinath, and J. Hodgins. Physics-Based Character Controllers Using Conditional VAEs. ACM SIGGRAPH, 2022. \url{https://doi.org/10.1145/3528223.3530067}\par\endgroup
\par\begingroup\footnotesize\linespread{0.97}\selectfont\raggedright\setlength{\parskip}{0.65pt}\hypertarget{ref178}{}[178] H. Yao, Z. Song, B. Chen, and L. Liu. ControlVAE: Model-Based Learning of Generative Controllers for Physics-Based Characters. ACM Transactions on Graphics, 41(6):183, 2022. \url{https://arxiv.org/abs/2210.06063}\par\endgroup
\par\begingroup\footnotesize\linespread{0.97}\selectfont\raggedright\setlength{\parskip}{0.65pt}\hypertarget{ref179}{}[179] C. Tessler, Y. Kasten, Y. Guo, S. Mannor, G. Chechik, and X. B. Peng. CALM: Conditional Adversarial Latent Models for Directable Virtual Characters. ACM SIGGRAPH, 2023. \url{https://arxiv.org/abs/2305.02195}\par\endgroup
\par\begingroup\footnotesize\linespread{0.97}\selectfont\raggedright\setlength{\parskip}{0.65pt}\hypertarget{ref180}{}[180] X. Cheng, Y. Ji, J. Chen, R. Yang, G. Yang, and X. Wang. Expressive Whole-Body Control for Humanoid Robots. RSS, 2024. \url{https://arxiv.org/abs/2402.16796}\par\endgroup
\par\begingroup\footnotesize\linespread{0.97}\selectfont\raggedright\setlength{\parskip}{0.65pt}\hypertarget{ref181}{}[181] Z. Fu, Q. Zhao, Q. Wu, G. Wetzstein, and C. Finn. HumanPlus: Humanoid Shadowing and Imitation from Humans. CoRL, 2024. \url{https://arxiv.org/abs/2406.10454}\par\endgroup
\par\begingroup\footnotesize\linespread{0.97}\selectfont\raggedright\setlength{\parskip}{0.65pt}\hypertarget{ref182}{}[182] M. Ji, X. Peng, F. Liu, J. Li, G. Yang, X. Cheng, and X. Wang. ExBody2: Advanced Expressive Humanoid Whole-Body Control. arXiv:2412.13196, 2024. \url{https://arxiv.org/abs/2412.13196}\par\endgroup
\par\begingroup\footnotesize\linespread{0.97}\selectfont\raggedright\setlength{\parskip}{0.65pt}\hypertarget{ref183}{}[183] C. Lu, X. Cheng, J. Li, S. Yang, M. Ji, C. Yuan, G. Yang, S. Yi, and X. Wang. Mobile-TeleVision: Predictive Motion Priors for Humanoid Whole-Body Control. arXiv:2412.07773, 2024. \url{https://arxiv.org/abs/2412.07773}\par\endgroup
\par\begingroup\footnotesize\linespread{0.97}\selectfont\raggedright\setlength{\parskip}{0.65pt}\hypertarget{ref184}{}[184] Q. Ben, F. Jia, J. Zeng, J. Dong, D. Lin, and J. Pang. HOMIE: Humanoid Loco-Manipulation with Isomorphic Exoskeleton Cockpit. RSS, 2025. \url{https://arxiv.org/abs/2502.13013}\par\endgroup
\par\begingroup\footnotesize\linespread{0.97}\selectfont\raggedright\setlength{\parskip}{0.65pt}\hypertarget{ref185}{}[185] X. He, R. Dong, Z. Chen, and S. Gupta. Learning Getting-Up Policies for Real-World Humanoid Robots. RSS, 2025. \url{https://arxiv.org/abs/2502.12152}\par\endgroup
\par\begingroup\footnotesize\linespread{0.97}\selectfont\raggedright\setlength{\parskip}{0.65pt}\hypertarget{ref186}{}[186] Y. Ze, Z. Chen, J. P. Araújo, Z.-a. Cao, X. B. Peng, J. Wu, and C. K. Liu. TWIST: Teleoperated Whole-Body Imitation System. arXiv:2505.02833, 2025. \url{https://arxiv.org/abs/2505.02833}\par\endgroup
\par\begingroup\footnotesize\linespread{0.97}\selectfont\raggedright\setlength{\parskip}{0.65pt}\hypertarget{ref187}{}[187] J. Li, X. Cheng, T. Huang, S. Yang, R.-Z. Qiu, and X. Wang. AMO: Adaptive Motion Optimization for Hyper-Dexterous Humanoid Whole-Body Control. RSS, 2025. \url{https://arxiv.org/abs/2505.03738}\par\endgroup
\par\begingroup\footnotesize\linespread{0.97}\selectfont\raggedright\setlength{\parskip}{0.65pt}\hypertarget{ref188}{}[188] T. Zhang, B. Zheng, R. Nai, Y. Hu, Y.-J. Wang, G. Chen, F. Lin, J. Li, C. Hong, K. Sreenath, and Y. Gao. HuB: Learning Extreme Humanoid Balance. arXiv:2505.07294, 2025. \url{https://arxiv.org/abs/2505.07294}\par\endgroup
\par\begingroup\footnotesize\linespread{0.97}\selectfont\raggedright\setlength{\parskip}{0.65pt}\hypertarget{ref189}{}[189] Y. Li, Y. Lin, J. Cui, T. Liu, W. Liang, Y. Zhu, and S. Huang. CLONE: Closed-Loop Whole-Body Humanoid Teleoperation for Long-Horizon Tasks. arXiv:2506.08931, 2025. \url{https://arxiv.org/abs/2506.08931}\par\endgroup
\par\begingroup\footnotesize\linespread{0.97}\selectfont\raggedright\setlength{\parskip}{0.65pt}\hypertarget{ref190}{}[190] W. Xie, J. Han, J. Zheng, H. Li, X. Liu, J. Shi, W. Zhang, C. Bai, and X. Li. KungfuBot: Physics-Based Humanoid Whole-Body Control for Learning Highly-Dynamic Skills. arXiv:2506.12851, 2025. \url{https://arxiv.org/abs/2506.12851}\par\endgroup
\par\begingroup\footnotesize\linespread{0.97}\selectfont\raggedright\setlength{\parskip}{0.65pt}\hypertarget{ref191}{}[191] Z. Chen, M. Ji, X. Cheng, X. Peng, X. B. Peng, and X. Wang. GMT: General Motion Tracking for Humanoid Whole-Body Control. arXiv:2506.14770, 2025. \url{https://arxiv.org/abs/2506.14770}\par\endgroup
\par\begingroup\footnotesize\linespread{0.97}\selectfont\raggedright\setlength{\parskip}{0.65pt}\hypertarget{ref192}{}[192] J. Hwangbo, J. Lee, and M. Hutter. Per-Contact Iteration Method for Solving Contact Dynamics. IEEE Robotics and Automation Letters, 3(2):895–902, 2018. \url{https://doi.org/10.1109/LRA.2018.2792536}\par\endgroup
\par\begingroup\footnotesize\linespread{0.97}\selectfont\raggedright\setlength{\parskip}{0.65pt}\hypertarget{ref193}{}[193] Y. Tassa, Y. Doron, A. Muldal, T. Erez, Y. Li, D. de Las Casas, D. Budden, A. Abdolmaleki, J. Merel, A. Lefrancq, T. Lillicrap, and M. Riedmiller. DeepMind Control Suite. arXiv:1801.00690, 2018. \url{https://arxiv.org/abs/1801.00690}\par\endgroup
\par\begingroup\footnotesize\linespread{0.97}\selectfont\raggedright\setlength{\parskip}{0.65pt}\hypertarget{ref194}{}[194] S. Tunyasuvunakool, A. Muldal, Y. Doron, S. Liu, S. Bohez, J. Merel, T. Erez, T. Lillicrap, N. Heess, and Y. Tassa. dm\_control: Software and tasks for continuous control. Software Impacts, 6:100022, 2020. \url{https://arxiv.org/abs/2006.12983}\par\endgroup
\par\begingroup\footnotesize\linespread{0.97}\selectfont\raggedright\setlength{\parskip}{0.65pt}\hypertarget{ref195}{}[195] M. Towers, A. Kwiatkowski, J. Terry, J. U. Balis, G. De Cola, T. Deleu, M. Goulão, A. Kallinteris, M. Krimmel, A. KG, R. Perez-Vicente, A. Pierré, S. Schulhoff, J. J. Tai, H. Tan, and O. G. Younis. Gymnasium: A Standard Interface for Reinforcement Learning Environments. arXiv:2407.17032, 2024. \url{https://arxiv.org/abs/2407.17032}\par\endgroup
\par\begingroup\footnotesize\linespread{0.97}\selectfont\raggedright\setlength{\parskip}{0.65pt}\hypertarget{ref196}{}[196] J. Xu, V. Makoviychuk, Y. Narang, F. Ramos, W. Matusik, A. Garg, and M. Macklin. Accelerated Policy Learning with Parallel Differentiable Simulation. ICLR, 2022. \url{https://arxiv.org/abs/2204.07137}\par\endgroup
\par\begingroup\footnotesize\linespread{0.97}\selectfont\raggedright\setlength{\parskip}{0.65pt}\hypertarget{ref197}{}[197] Genesis Authors. Genesis: A Generative and Universal Physics Engine for Robotics and Beyond. Software, 2024. \url{https://github.com/Genesis-Embodied-AI/genesis-world}\par\endgroup
\par\begingroup\footnotesize\linespread{0.97}\selectfont\raggedright\setlength{\parskip}{0.65pt}\hypertarget{ref198}{}[198] N. D. Ratliff, J. Issac, D. Kappler, S. Birchfield, and D. Fox. Riemannian Motion Policies. arXiv:1801.02854, 2018. \url{https://arxiv.org/abs/1801.02854}\par\endgroup
\par\begingroup\footnotesize\linespread{0.97}\selectfont\raggedright\setlength{\parskip}{0.65pt}\hypertarget{ref199}{}[199] R. Agarwal, M. Schwarzer, P. S. Castro, A. C. Courville, and M. G. Bellemare. Deep Reinforcement Learning at the Edge of the Statistical Precipice. NeurIPS, 2021. \url{https://arxiv.org/abs/2108.13264}\par\endgroup
\par\begingroup\footnotesize\linespread{0.97}\selectfont\raggedright\setlength{\parskip}{0.65pt}\hypertarget{ref200}{}[200] A. Patterson, S. Neumann, M. White, and A. White. Empirical Design in Reinforcement Learning. Journal of Machine Learning Research, 25(318):1–63, 2024. \url{https://arxiv.org/abs/2304.01315}\par\endgroup
\par\begingroup\footnotesize\linespread{0.97}\selectfont\raggedright\setlength{\parskip}{0.65pt}\hypertarget{ref201}{}[201] A. Brohan et al. RT-2: Vision-Language-Action Models Transfer Web Knowledge to Robotic Control. CoRL, 2023. \url{https://arxiv.org/abs/2307.15818}\par\endgroup
\par\begingroup\footnotesize\linespread{0.97}\selectfont\raggedright\setlength{\parskip}{0.65pt}\hypertarget{ref202}{}[202] Open X-Embodiment Collaboration. Open X-Embodiment: Robotic Learning Datasets and RT-X Models. IEEE ICRA, 2024. \url{https://arxiv.org/abs/2310.08864}\par\endgroup
\par\begingroup\footnotesize\linespread{0.97}\selectfont\raggedright\setlength{\parskip}{0.65pt}\hypertarget{ref203}{}[203] Octo Model Team. Octo: An Open-Source Generalist Robot Policy. RSS, 2024. \url{https://arxiv.org/abs/2405.12213}\par\endgroup
\par\begingroup\footnotesize\linespread{0.97}\selectfont\raggedright\setlength{\parskip}{0.65pt}\hypertarget{ref204}{}[204] M. J. Kim, K. Pertsch, S. Karamcheti, T. Xiao, A. Balakrishna, S. Nair, R. Rafailov, E. Foster, G. Lam, P. Sanketi, Q. Vuong, T. Kollar, B. Burchfiel, R. Tedrake, D. Sadigh, S. Levine, P. Liang, and C. Finn. OpenVLA: An Open-Source Vision-Language-Action Model. CoRL, 2024. \url{https://arxiv.org/abs/2406.09246}\par\endgroup
\par\begingroup\footnotesize\linespread{0.97}\selectfont\raggedright\setlength{\parskip}{0.65pt}\hypertarget{ref205}{}[205] K. Black, N. Brown, D. Driess, A. Esmail, M. Equi, C. Finn, N. Fusai, L. Groom, K. Hausman, B. Ichter, S. Jakubczak, T. Jones, L. Ke, S. Levine, A. Li-Bell, M. Mothukuri, S. Nair, K. Pertsch, L. X. Shi, J. Tanner, Q. Vuong, A. Walling, H. Wang, and U. Zhilinsky. π0: A Vision-Language-Action Flow Model for General Robot Control. arXiv:2410.24164, 2024. \url{https://arxiv.org/abs/2410.24164}\par\endgroup
\par\begingroup\footnotesize\linespread{0.97}\selectfont\raggedright\setlength{\parskip}{0.65pt}\hypertarget{ref206}{}[206] NVIDIA Research, J. Bjorck, F. Castañeda, N. Cherniadev, X. Da, R. Ding, L. Fan, Y. Fang, D. Fox, F. Hu, S. Huang, J. Jang, Z. Jiang, J. Kautz, K. Kundalia, L. Lao, Z. Li, Z. Lin, K. Lin, G. Liu, E. Llontop, L. Magne, A. Mandlekar, A. Narayan, S. Nasiriany, S. Reed, Y. L. Tan, G. Wang, Z. Wang, J. Wang, Q. Wang, J. Xiang, Y. Xie, Y. Xu, Z. Xu, S. Ye, Z. Yu, A. Zhang, H. Zhang, Y. Zhao, R. Zheng, and Y. Zhu. GR00T N1: An Open Foundation Model for Generalist Humanoid Robots. arXiv:2503.14734, 2025. \url{https://arxiv.org/abs/2503.14734}\par\endgroup
\par\begingroup\footnotesize\linespread{0.97}\selectfont\raggedright\setlength{\parskip}{0.65pt}\hypertarget{ref207}{}[207] Z. Gu, J. Li, W. Shen, W. Yu, Z. Xie, S. McCrory, X. Cheng, A. Shamsah, R. Griffin, C. K. Liu, A. Kheddar, X. B. Peng, Y. Zhu, G. Shi, Q. Nguyen, G. Cheng, H. Gao, and Y. Zhao. Humanoid Locomotion and Manipulation: Current Progress and Challenges in Control, Planning, and Learning. IEEE/ASME Transactions on Mechatronics, 2025. \url{https://arxiv.org/abs/2501.02116}\par\endgroup
\par\begingroup\footnotesize\linespread{0.97}\selectfont\raggedright\setlength{\parskip}{0.65pt}\hypertarget{ref208}{}[208] Y. Sakagami, R. Watanabe, C. Aoyama, S. Matsunaga, N. Higaki, and K. Fujimura. The intelligent ASIMO: System overview and integration. IEEE/RSJ IROS, 2002. \url{https://doi.org/10.1109/IRDS.2002.1041641}\par\endgroup
\par\begingroup\footnotesize\linespread{0.97}\selectfont\raggedright\setlength{\parskip}{0.65pt}\hypertarget{ref209}{}[209] K. Kaneko, F. Kanehiro, S. Kajita, H. Hirukawa, T. Kawasaki, M. Hirata, K. Akachi, and T. Isozumi. Humanoid robot HRP-2. IEEE ICRA, 2004. \url{https://doi.org/10.1109/ROBOT.2004.1307969}\par\endgroup
\par\begingroup\footnotesize\linespread{0.97}\selectfont\raggedright\setlength{\parskip}{0.65pt}\hypertarget{ref210}{}[210] N. A. Radford et al. Valkyrie: NASA's First Bipedal Humanoid Robot. Journal of Field Robotics, 32(3):397–419, 2015. \url{https://doi.org/10.1002/rob.21560}\par\endgroup
\par\begingroup\footnotesize\linespread{0.97}\selectfont\raggedright\setlength{\parskip}{0.65pt}\hypertarget{ref211}{}[211] I. Ha, Y. Tamura, H. Asama, J. Han, and D. W. Hong. Development of open humanoid platform DARwIn-OP. Advanced Robotics, 27(3):223–232, 2013. \url{https://doi.org/10.1080/01691864.2012.754079}\par\endgroup
\par\begingroup\footnotesize\linespread{0.97}\selectfont\raggedright\setlength{\parskip}{0.65pt}\hypertarget{ref212}{}[212] M. Lapeyre, P. Rouanet, J. Grizou, S. Nguyen, F. Depraetre, A. Le Falher, and P.-Y. Oudeyer. Poppy: Open-source 3D printed robot for experiments in developmental robotics. ICDL-EpiRob, 2014. \url{https://inria.hal.science/hal-01096338}\par\endgroup
\par\begingroup\footnotesize\linespread{0.97}\selectfont\raggedright\setlength{\parskip}{0.65pt}\hypertarget{ref213}{}[213] G. Ficht, P. Allgeuer, H. Farazi, and S. Behnke. NimbRo-OP2: Grown-up 3D printed open humanoid platform for research. IEEE-RAS Humanoids, 2017. \url{https://doi.org/10.1109/HUMANOIDS.2017.8246944}\par\endgroup
\par\begingroup\footnotesize\linespread{0.97}\selectfont\raggedright\setlength{\parskip}{0.65pt}\hypertarget{ref214}{}[214] Q. Liao, B. Zhang, X. Huang, X. Huang, Z. Li, and K. Sreenath. Berkeley Humanoid: A Research Platform for Learning-based Control. arXiv:2407.21781, 2024. \url{https://arxiv.org/abs/2407.21781}\par\endgroup
\par\begingroup\footnotesize\linespread{0.97}\selectfont\raggedright\setlength{\parskip}{0.65pt}\hypertarget{ref215}{}[215] Y. Chi, Q. Liao, J. Long, X. Huang, S. Shao, B. Nikolic, Z. Li, and K. Sreenath. Berkeley Humanoid Lite: An Open-source, Accessible, and Customizable 3D-printed Humanoid Robot. arXiv:2504.17249, 2025. \url{https://arxiv.org/abs/2504.17249}\par\endgroup
\par\begingroup\footnotesize\linespread{0.97}\selectfont\raggedright\setlength{\parskip}{0.65pt}\hypertarget{ref216}{}[216] Oregon State University Dynamic Robotics Laboratory. Cassie MuJoCo Simulation Package. Open-source software, 2017. \url{https://github.com/osudrl/cassie-mujoco-sim}\par\endgroup
\par\begingroup\footnotesize\linespread{0.97}\selectfont\raggedright\setlength{\parskip}{0.65pt}\hypertarget{ref217}{}[217] Unitree Robotics. Unitree SDK2 for Humanoid Robots (H1 and G1). Open-source SDK, 2024. \url{https://github.com/unitreerobotics/unitree_sdk2}\par\endgroup
\par\begingroup\footnotesize\linespread{0.97}\selectfont\raggedright\setlength{\parskip}{0.65pt}\hypertarget{ref218}{}[218] Booster Robotics. Booster Robotics SDK (T1 Platform). Open-source SDK, 2024. \url{https://github.com/BoosterRobotics/booster_robotics_sdk}\par\endgroup
\par\begingroup\footnotesize\linespread{0.97}\selectfont\raggedright\setlength{\parskip}{0.65pt}\hypertarget{ref219}{}[219] Fourier Intelligence. Fourier N1 Deployment Assets (Wiki-GRx-Deploy). Open-source repository, 2025. \url{https://github.com/FFTAI/Wiki-GRx-Deploy/tree/FourierN1}\par\endgroup
\par\begingroup\footnotesize\linespread{0.97}\selectfont\raggedright\setlength{\parskip}{0.65pt}\hypertarget{ref220}{}[220] A. Pirrone and Open Duck Community. Open Duck Mini v2: Open-Source Bipedal Robot. Open-source hardware and software, 2025. \url{https://github.com/apirrone/Open_Duck_Mini/tree/v2}\par\endgroup
\par\begingroup\footnotesize\linespread{0.97}\selectfont\raggedright\setlength{\parskip}{0.65pt}\hypertarget{ref221}{}[221] Pollen Robotics and Hugging Face. MicroDuck Open-Source Bipedal Platform. Open-source repository, 2026. \url{https://github.com/pollen-robotics/microduck}\par\endgroup
\par\begingroup\footnotesize\linespread{0.97}\selectfont\raggedright\setlength{\parskip}{0.65pt}\hypertarget{ref222}{}[222] K-Scale Labs. K-Bot Open-Source Humanoid Robot. Open-source hardware, 2024. \url{https://github.com/kscalelabs/kbot}\par\endgroup
\par\begingroup\footnotesize\linespread{0.97}\selectfont\raggedright\setlength{\parskip}{0.65pt}\hypertarget{ref223}{}[223] RoboParty. RP1 Full-Stack Open-Source Humanoid Hardware. Open-source hardware, 2026. \url{https://github.com/Roboparty/RP1_hardware}\par\endgroup
\par\begingroup\footnotesize\linespread{0.97}\selectfont\raggedright\setlength{\parskip}{0.65pt}\hypertarget{ref224}{}[224] LimX Dynamics. TRON 1 Low-Level SDK and Humanoid Descriptions. Open-source SDK, 2024. \url{https://github.com/limxdynamics/limxsdk-lowlevel}\par\endgroup
\par\begingroup\footnotesize\linespread{0.97}\selectfont\raggedright\setlength{\parskip}{0.65pt}\hypertarget{ref225}{}[225] PNDbotics. Adam Humanoid Public Deployment Stack. Open-source repository, 2024. \url{https://github.com/pndbotics/pnd_adam_deploy_public}\par\endgroup
\par\begingroup\footnotesize\linespread{0.97}\selectfont\raggedright\setlength{\parskip}{0.65pt}\hypertarget{ref226}{}[226] Apptronik. Apptronik Unveils Apollo Humanoid Robot. Official platform release, 2023. \url{https://apptronik.com/news-collection/apptronik-unveils-apollo}\par\endgroup
\end{document}